\documentclass[letterpaper]{article} 
\usepackage{aaai2027}  
\usepackage[hyphens]{url}  
\usepackage{graphicx}
\graphicspath{{figures/}} 
\usepackage{natbib}  
\usepackage{caption} 
\usepackage{booktabs}
\usepackage{amsfonts}       
\usepackage{xcolor}         
\usepackage{amsmath}
\usepackage{amssymb}
\usepackage{mathtools}
\usepackage{amsthm}
\usepackage{colortbl}

\theoremstyle{plain}
\newtheorem{theorem}{Theorem}
\newtheorem{proposition}[theorem]{Proposition}
\newtheorem{lemma}[theorem]{Lemma}
\newtheorem{corollary}[theorem]{Corollary}
\theoremstyle{definition}

\theoremstyle{remark}

\usepackage{subcaption}
\usepackage{enumitem}
\usepackage{multirow}
\usepackage{makecell}
\usepackage{pifont}
\usepackage{comment}
\usepackage{needspace}

\title{RoBlock: Wide and Deep Scaling of Recommender Systems via \\ Embedding Collapse Mitigation}
\author {
    Guoming Li\textsuperscript{\rm 1,\rm 2,\rm 5},
    Jian Yang\textsuperscript{\rm 3}, 
    Junwei Pan\textsuperscript{\rm 2}, 
    Shangyu Zhang\textsuperscript{\rm 2}, 
    Yi Yang\textsuperscript{\rm 2}, 
    Chao Zhou\textsuperscript{\rm 2}, 
    Shudong Huang\textsuperscript{\rm 2}, 
    Haijie Gu\textsuperscript{\rm 2}, 
    Yifei Zhang\textsuperscript{\rm 4}, 
    Menglin Yang\textsuperscript{\rm 1}\corresponding
}
\affiliations {
    \textsuperscript{\rm 1}The Hong Kong University of Science and Technology (Guangzhou) 
    \textsuperscript{\rm 2}Tencent Inc. 
    \textsuperscript{\rm 3}Renmin University of China\\
    \textsuperscript{\rm 4}Northwestern Polytechnical University
    \textsuperscript{\rm 5}The Hong Kong Polytechnic University\\
    paskardli@outlook.com, yangjian0227@ruc.edu.cn, \{jonaspan, vitosyzhang, luciusyang, derekczhou, ericdhuang, jerrickgu\}@tencent.com, yifei.zhang@nwpu.edu.cn, menglinyang@hkust-gz.edu.cn
}

\begin{document}

\maketitle

\begin{abstract}
Modern industrial recommender systems rely on scaling model capacity to improve performance, yet their effectiveness is fundamentally limited by \textit{embedding rank collapse}, where embedding matrices lose representational capacity as models grow. 
Existing solutions focus mainly on width-wise scaling via \textit{multi-embedding}, which parallelizes multiple embedding tables and has shown success in alleviating collapse. 
However, these methods configure only the initial embedding layer and fail to address \textit{depth-wise} embedding collapse, which intensifies with increasing model depth and restricts benefits of deeper architectures. 
We propose \textbf{RoBlock}, a stackable building block that delivers dimensionally-robust embeddings by mitigating collapse across width and depth. 
RoBlock integrates three key components: (1) \textbf{spectrum rebalancing} through rank-1 update normalization to restore the spectrum distribution of embeddings, (2) an \textbf{embedding decoupler} guided by the Hilbert–Schmidt Independence Criterion (HSIC) to extract independent components while preserving spectrum robustness, and (3) \textbf{embedding regeneration} via a field-wise multi-head router to regenerate non-collapsed embedding sets, achieving benefits of multi-embedding within each block. 
Theoretical analysis establishes sufficient conditions under which RoBlock mitigates both width- and depth-wise collapse, and extensive experiments confirm that RoBlock consistently alleviates embedding collapse across layers and delivers significant gains with notable efficiency, and that the gains amplify as model width and depth scale.
\end{abstract}

\begin{links}
    \link{Code}{https://github.com/vasile-paskardlgm/RoBlock}
\end{links}

\section{Introduction}\label{sec-intro}

Recommender systems are a core real-world application of machine learning, aiming to predict user–item interactions from large-scale multi-field categorical data~\cite{multi-field-categorical-data}. 
They are now indispensable in daily life, powering applications in e-commerce, social media, etc. 
Researchers have advanced deep learning–based recommenders that flexibly capture feature representations, leading to successful deployment in a wide range of real-world scenarios.

Inspired by the success of large foundation models~\cite{foundation-model-clip,foundation-model-gpt4,foundation-model-latentdiffusion,foundation-model-sam}, scaling up model size has become a natural direction for recommender systems as well~\cite{scaling-law-rec-1-wukong,scaling-law-rec-2,scaling-law-rec-3,scaling-law-rec-4}. 
Yet, counterintuitively, the embedding layers, which are arguably the most performance-critical component of recommendation models~\cite{dcnv2+crossnet,xdeepfm+cin}, are still configured with very small dimensions (e.g., 10 in open benchmarks~\cite{benchmark-bars,benchmark-fuxictr}). 
A key obstacle is the recently identified phenomenon of embedding rank collapse~\cite{embedding-collapse-1-multiembedding,embedding-collapse-2,embedding-collapse-3}, which originates from feature interactions and forces embeddings to lie in low-rank subspaces. 
As a result, simply increasing embedding size yields diminishing or even negative returns.

\begin{figure*}[!t]
\centering
    \subfloat[DHEN.]{
    \label{fig:dhen}
    \includegraphics[width=.475\linewidth]{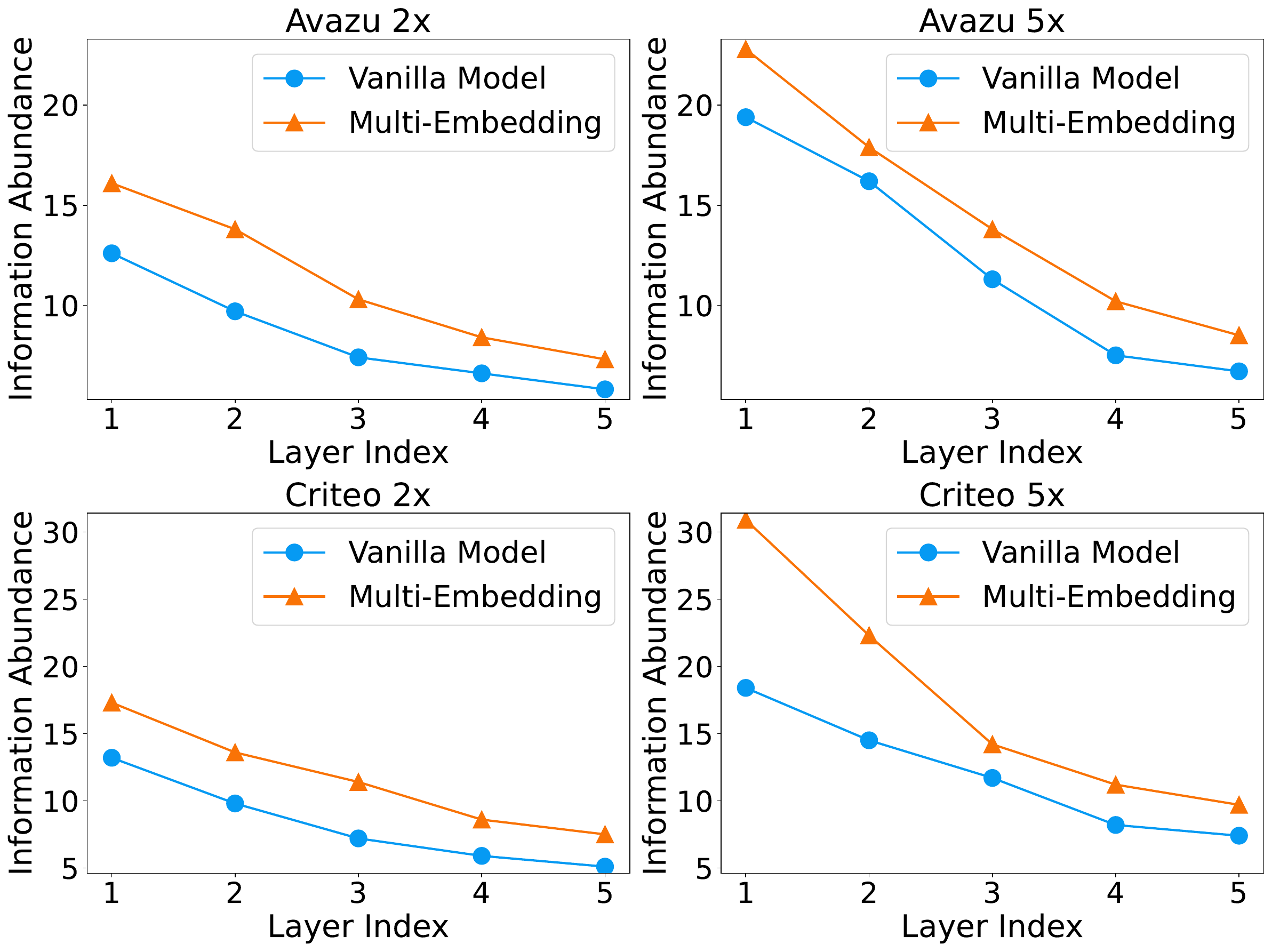}
    }
    \subfloat[Wukong.]{
    \label{fig:wukong}
    \includegraphics[width=.475\linewidth]{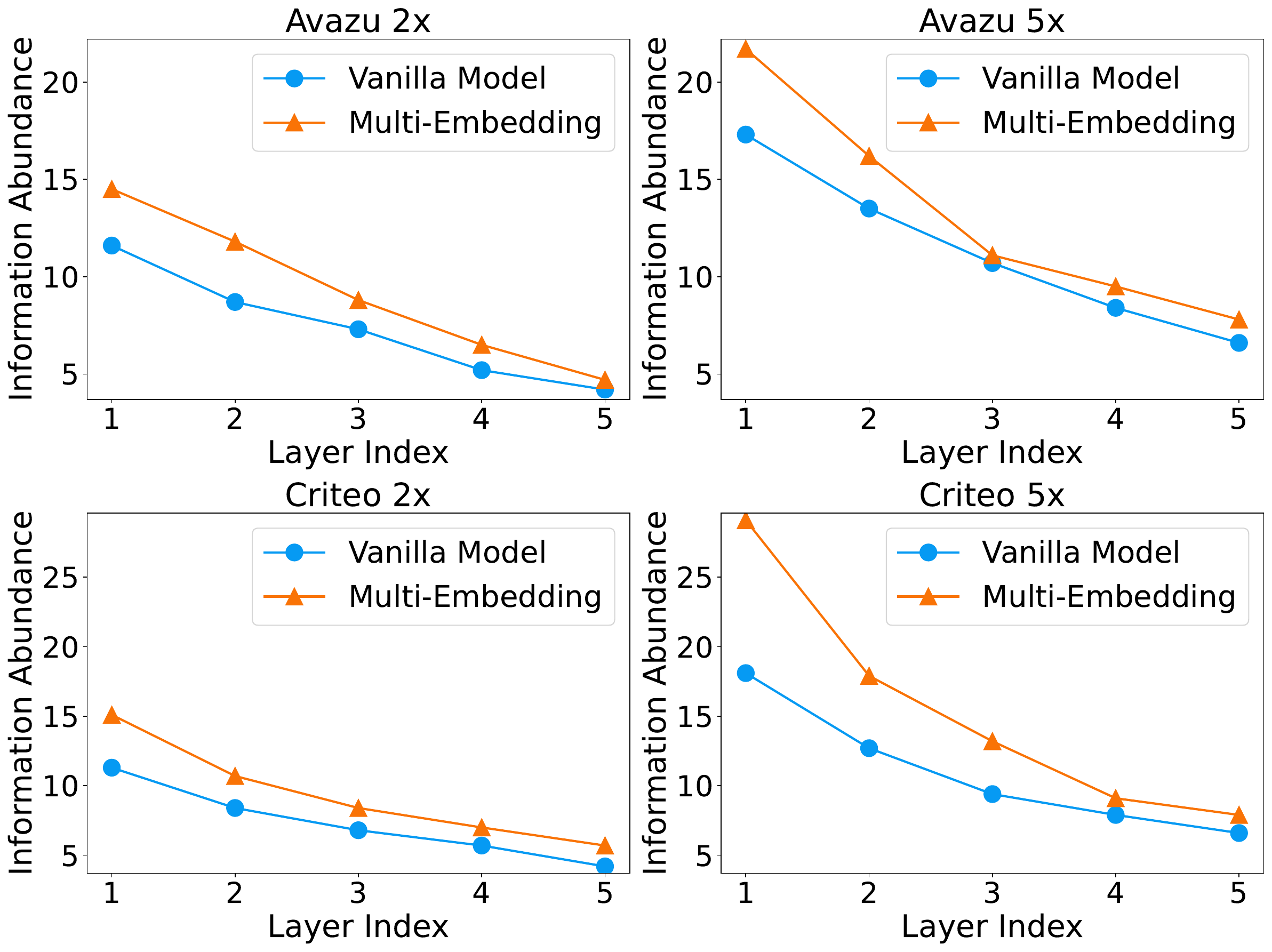}
    }
    \caption{Layer-wise Information Abundance under embedding size scaling ($2\times$ and $5\times$ the base embedding size). Results of \textit{RankMixer} are provided in Appendix~\ref{app:parame-scaling}. Collapse re-emerges at deeper layers even with multi-embedding applied.} 
    \label{fig:dhen-wukong-collapse}
\end{figure*}

To address this issue, the \textit{multi-embedding} paradigm~\cite{embedding-collapse-1-multiembedding} has emerged as a promising direction. 
By parallelizing multiple embedding layers, multi-embedding increases the effective embedding size and alleviates embedding collapse, yielding strong empirical gains across diverse models~\cite{embedding-collapse-useME-2,embedding-collapse-useME-3}. 
However, multi-embedding primarily expands model \textit{width}, alleviating collapse in the initial embedding layer. 
As a result, prior works typically adopt ``shallow'' architectures, where a multi-embedding layer is simply followed by a feature interaction layer and output projection. 
In contrast, modern recommenders increasingly rely on stacking multiple layers, a paradigm we refer to as the \textit{depth-wise} scaling regime. 
Our experiments on representative depth-wise recommenders, including DHEN~\cite{dhen}, Wukong~\cite{scaling-law-rec-1-wukong} and RankMixer~\cite{rankmixer}, reveal that the collapse persists across layers even with multi-embedding applied (see Figure~\ref{fig:dhen-wukong-collapse} and Appendix~\ref{app:parame-scaling}), showing that embedding collapse in deep models remains underexplored.

In this paper we propose \textbf{RoBlock}, a stackable building block that mitigates embedding collapse across width and depth, enabling recommendation models to achieve dimensionally-robust scaling. 
Each RoBlock begins with \textbf{rank-1 update normalization}~\cite{power-iteration} to rebalance the embedding spectrum. 
Although rank-1 update, as a form of \textit{power method}~\cite{power-method}, are commonly used to refine representations in \textit{self-supervised} settings~\cite{power-iteration-app-1,power-iteration-app-2}, RoBlock adapts them as an \textbf{embedding regularizer} for \textit{supervised} training, restoring robust spectrum and strengthening representation capacity.

RoBlock then applies an \textbf{embedding decoupler} that extracts independent components, serving as a layer-wise analogue of multi-embedding. 
We enforce independence via the Hilbert–Schmidt Independence Criterion~\cite{hsic-1,hsic-2}, which promotes statistically independent components while preserving spectrum robustness.

Finally, a \textbf{field-wise multi-head router} regenerates expressive embedding sets optimized for the feature interaction. 
After interaction, the aggregated outputs form the input to the next RoBlock, yielding a scalable architecture that maintains non-collapsed, high-capacity representations.

Our theoretical analysis shows that RoBlock preserves embedding spectrum and effectively mitigates collapse at every layer. 
Experiments on industrial-scale datasets further confirm that RoBlock consistently mitigates collapse and delivers substantial performance gains over strong baselines with competitive efficiency, with benefits that grow as model width and depth scale. 
Together, these results position RoBlock as a principled paradigm for scalable recommenders. 
Our contributions are summarized as:

\begin{itemize}[leftmargin=15pt,parsep=1pt,itemsep=1pt,topsep=1pt]
    \item We propose RoBlock, a modular building block that mitigates embedding collapse in large-scale recommenders, enabling scalable models with robust embeddings.
    \item We characterize sufficient conditions for spectrum robustness and rank preservation of RoBlock, providing insight into its efficacy in recommender settings.
    \item We conduct extensive evaluations on industrial benchmarks, demonstrating consistent performance gains and scalability improvements in real-world scenarios.
\end{itemize}

\begin{figure*}[t]
\centering
    \includegraphics[width=.95\linewidth]{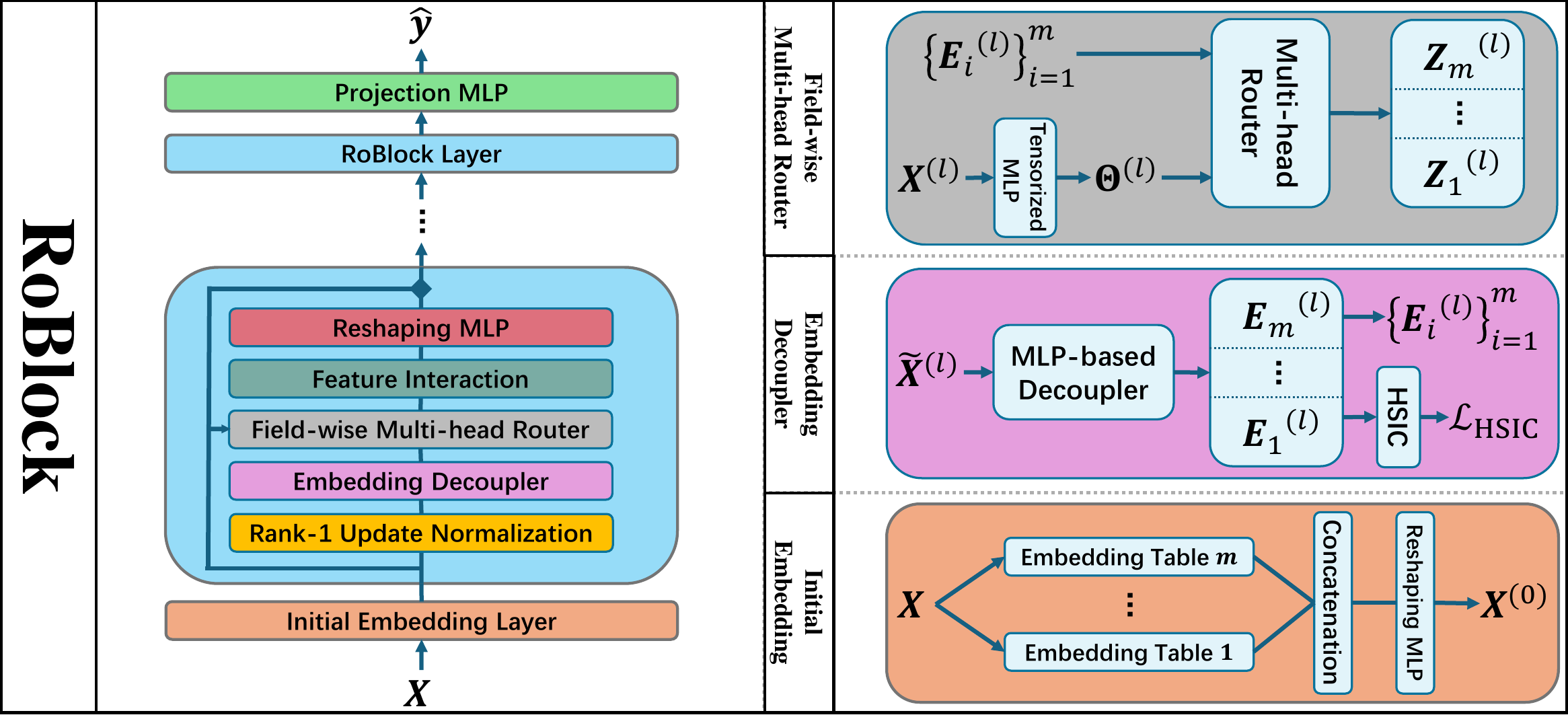}
    \caption{Overview of the RoBlock, with the internal structure of a single layer highlighted in blue.}
    \label{fig:roblock-arc}
\end{figure*}

\section{Embedding Collapse: From Width to Depth}\label{sec-preliminaries}

Recommendation models aim to predict a user action based on features drawn from multiple fields. 
Formally, consider \(n\) fields, where the \(i\)-th field is denoted as \(\mathcal{X}_i\), and define the joint feature space as \(\mathcal{X}=\mathcal{X}_1\times\mathcal{X}_2\times\dots\times\mathcal{X}_n\). 
Let \(\mathcal{Y}\) denote the prediction space; the goal of a recommendation model is then to learn a mapping from \(\mathcal{X}\) to \(\mathcal{Y}\). 
Most mainstream recommendation models~\cite{fm,deepfm,dhen,dcnv2+crossnet,xdeepfm+cin,scaling-law-rec-1-wukong,nfm,embedding-collapse-useME-1} rely on two key components: \textit{(\romannumeral1) \textbf{embedding layers}}, which encode raw features $X \in \mathcal{X}$ into an embedding matrix \(E\in\mathbb{R}^{n\times d}\), with \(d\) denoting the embedding size, and \textit{(\romannumeral2) \textbf{feature interaction modules}}, which model cross-field interactions on \(E\). 
The resulting interaction outputs can then be fed into prediction modules, such as MLPs, for downstream tasks.

\paragraph{Embedding Collapse and Multi-Embedding.}

Dimensional collapse refers to models degenerating into trivial solutions that map all inputs to the same constant~\cite{dimension-collapse}, which can be quantified via the spectrum of learned representations~\cite{dimension-collapse-svd}. 
In recommendation models, a related problem termed \textit{embedding collapse} has recently been identified: the embedding matrix becomes approximately low-rank with several near-zero singular values~\cite{embedding-collapse-1-multiembedding,embedding-collapse-2,embedding-collapse-3}. 
To quantify this effect, ~\cite{embedding-collapse-1-multiembedding} proposed the metric \textit{Information Abundance} (IA), which serves as a robust indicator of collapse severity. 
Specifically, given the singular values \(\{\sigma_j\}_{j=1}^{\min(n, d)}\) of the embedding \(E \in \mathbb{R}^{n\times d}\), the Information Abundance of \(E\) is defined as
\[
\operatorname{IA}(E) = \frac{\sum_{i=1}^{\min(n, d)} |\sigma_i|}{\max_i |\sigma_i|} \in \lbrack 1 , \min(n, d) \rbrack,
\]

Among recent remedies for embedding collapse, the \textit{multi-embedding} mechanism has gained notable traction~\cite{embedding-collapse-1-multiembedding}. 
By parallelizing multiple embedding layers \(\{E_i\}_{i=1}^m\), multi-embedding effectively enlarges the embedding space. 
This enlargement alleviates embedding collapse with an amplified IA, yielding consistent performance gains across diverse recommendation tasks~\cite{embedding-collapse-useME-1,embedding-collapse-useME-2,embedding-collapse-useME-3,embedding-collapse-useME-4}. 
However, vanilla multi-embedding is confined to the initial embedding stage, mapping raw features \(X\) into embedding \(E\) and expanding model capacity only in \textit{width}. 
As a result, its use is largely restricted to ``shallow'' architectures, leaving its potential for deep recommendation models underexplored.

\paragraph{Scalable Recommenders and Depth-wise Embedding Collapse.}

Inspired by the success of large foundation models, scaling up model capacity has emerged as a central direction for modern recommenders, with increasing focus on deeper architectures. 
Representative state-of-the-art proposals, such as DHEN~\cite{dhen}, Wukong~\cite{scaling-law-rec-1-wukong}, and RankMixer~\cite{rankmixer}, have demonstrated the promise of large-scale recommendation models.

However, those deep recommendation models can still suffer from embedding collapse, and vanilla multi-embedding provides only limited relief. 
Specifically, collapse occurs in two forms: \textit{width-wise} and \textit{depth-wise}. 
While multi-embedding effectively mitigates width-wise collapse, it is largely ineffective against depth-wise collapse. 
We empirically validate this phenomenon on DHEN, Wukong and RankMixer using the Criteo~\cite{criteo} and Avazu~\cite{avazu} datasets, comparing vanilla and multi-embedding variants. 
As shown in Figure~\ref{fig:dhen-wukong-collapse} (see Appendix~\ref{app:parame-scaling} for RankMixer's results), while multi-embedding consistently increases IA across layers compared to the vanilla models, IA in deeper layers still declines sharply. 
This indicates that embeddings in deeper layers continue to collapse similarly to the vanilla models, suggesting that multi-embedding offers only a limited remedy for depth-wise collapse. 
This depth-wise collapse limits the usable representation capacity of deep recommenders, motivating approaches to mitigate both width-wise and depth-wise embedding collapse.

\section{Proposed Method: RoBlock}\label{sec-method}

This section introduces our \textbf{RoBlock}, a modular architecture designed to maintain stable, high-capacity embeddings as models scale. 
Figure~\ref{fig:roblock-arc} provides an overview of RoBlock, and the following subsections detail each of its core components.

\subsection{Parallelized Initial Embedding Layer}\label{sec-method:initial}

Let \(X^{\text{raw}}\) be the multi-field raw features, \(n\) the number of fields, and \(d\) the embedding dimension. 
Following the standard multi-embedding approach~\cite{embedding-collapse-1-multiembedding}, we first apply \(m\) embedding layers to transform \(X^{\text{raw}}\) into \(\{E_i^{(0)}\}_{i=1}^m\), each of shape \(n\times k\). Here, \(k\) is the \textit{base size}, corresponding to the common dimension in recommendation models. 
For simplicity, we use \(m = \lceil d/k \rceil \) to ensure sufficient capacity, but both \(m\) and \(k\) can be chosen flexibly. 
The outputs of the \(m\) embedding tables are concatenated and reshaped through a MLP \(f^{(0)}\) to form the initial high-dimensional embedding:
\begin{equation}\label{eq:initialembedding}
X^{(0)} = f^{(0)}([E_1^{(0)}, E_2^{(0)}, \dots, E_m^{(0)}]) \in \mathbb{R}^{n\times d}\ .
\end{equation}
This \(X^{(0)}\) serves as the input to the first RoBlock. 
In the remainder of this section, we focus on a generic \(l+1\)-th RoBlock, which maps \(X^{(l)}\) to \(X^{(l+1)}\).

\subsection{Embedding Spectrum Regularization}\label{sec-method:rank1update}

Given the embedding matrix \(X^{(l)}\), RoBlock first applies \textit{rank-1 update normalization}~\cite{power-iteration}, an algorithm motivated by power method~\cite{numerical-analysis}. 
Initialized with a random vector \(v^{(0)} \sim \mathcal{N}(0,I)\), where \(I\) is \(d\)-dimensional identity matrix, rank-1 update normalization with \(t\) iterations refines \(X^{(l)}\) as:
\begin{align}\label{eq:rank1update}
&\tilde{X}^{(l)} = X^{(l)} - \frac{X^{(l)}v^{(t)}v^{(t)\top}}{\|v^{(t)}\|_2^2}\ ; \\
&v^{(j)} = (X^{(l)})^\top X^{(l)}v^{(j-1)}\quad \text{for}\quad j=1,\dots,t.
\end{align}
The iterative steps produce an embedding \(\tilde{X}^{(l)}\) with a re-balanced spectrum, a property validated by many prior studies~\cite{power-iteration-app-1,power-iteration-app-3}. 
Thus, \(\tilde{X}^{(l)}\) exhibits increased information abundance compared to \(X^{(l)}\) (see the Section ``Theoretical Analysis'' for more discussions), providing a higher-quality input for subsequent processing. 
Notably, unlike its typical use in \textit{self-supervised} settings, we employ this step as a regularizer for \textit{supervised} training, effectively serving as a training-time augmentation that stabilizes learning and enhances overall performance. 
Complexity analysis of this step is detailed in Appendix~\ref{app:complexity-rank1}.

\subsection{Embedding Component Decoupling}\label{sec-method:decoupler}

Given the enhanced embedding \(\tilde{X}^{(l)}\), RoBlock employs an \textbf{embedding decoupler} composed of \(m\) parallel MLPs to decompose \(\tilde{X}^{(l)}\) into a set of independent, low-dimensional components \(\{E_i^{(l)}\}_{i=1}^m\). 
Each \(E_i^{(l)}\) has shape \(n\times k\), matching the dimensionality of the embedding tables in the initial embedding layer. 
To promote independence among the components, we employ the \textit{Hilbert–Schmidt Independence Criterion}~\cite{hsic-1,hsic-2} as an auxiliary loss:
\begin{equation}\label{eq:HSICloss}
\mathcal{L}_{\text{H}}^{(l)} = \frac{2}{m^2-m} \sum_{p < q} \frac{1}{(n-1)^2} \operatorname{tr}\Big(K_p^{(l)} H L_q^{(l)} H \Big)\ ,
\end{equation}
where \(H = I - \frac{1}{n}\boldsymbol{1}\boldsymbol{1}^\top\), and \(K_p^{(l)}\), \(L_q^{(l)}\) are linear kernels computed from \(E_p^{(l)}\) and \(E_q^{(l)}\). 
The HSIC has been widely used to quantify feature independence in a variety of machine learning settings~\cite{hsic-app-1,hsic-app-2}. 
In this paper, we repurpose HSIC as a regularizer to enforce independence among decoupled components by reducing the dependence between the \( m \) embeddings of each field, which is applied across all \( n \) fields in \(\{E_i^{(l)}\}_{i=1}^m\). 
This produces a \textbf{layer-wise analogue} to the multi-embedding mechanism at the initial embedding layer, but generalized across depth.

Furthermore, the resulting \(\{E_i^{(l)}\}_{i=1}^m\) exhibit \textit{spectrum (dimensional) robustness} when concatenated (see ``Theoretical Analysis''), showing that the decoupler extracts independent components in a rank-preserving manner, ensuring the concatenated embeddings retain high informational capacity.

\subsection{Adaptive Embedding Regeneration}\label{sec-method:fieldgating-interaction}

To generate expressive and interaction-ready representations, RoBlock employs a \textbf{field-wise multi-head router} that regenerates embedding sets in a mixture-of-experts (MoE) fashion. 
A tensorized MLP \(g^{(l)}\) maps the input \(X^{(l)}\) to a weight tensor \(\Theta^{(l)} \in \mathbb{R}^{n\times m\times m}\), which determines how the independent components \(\{E_i^{(l)}\}_{i=1}^m\) are combined. 
The regenerated embeddings \(\{Z_i^{(l)}\}_{i=1}^m\), serving as the inputs towards the feature interaction modules, are computed as
\begin{align}\label{eq:multirouter}
&Z_i^{(l)} = \sum_{j=1}^{m}\operatorname{diag}(\Theta^{(l)}_{:ji}) E_j^{(l)}\ ;\quad
&\Theta^{(l)} = g^{(l)}(X^{(l)}).
\end{align}
Unlike~\cite{feagen}, which introduces generative interaction mechanisms for shallow recommenders, RoBlock focuses on \textbf{regenerating optimized embeddings} to provide adaptive and expressive inputs for interaction modules in deep recommenders. 
Our ``Theoretical Analysis'' section further shows that this regeneration maintains non-collapsed spectra across layers and mitigates depth-wise collapse.

The regenerated embeddings are processed by a set of interaction operators \(\{I_i^{(l)}(\cdot)\}_{i=1}^m\), whose outputs are concatenated and transformed by an MLP \(f^{(l)}\) to restore the \(n\times d\) shape for the next layer. 
In addition, RoBlock might be further extended by incorporating heterogeneous interaction~\cite{dhen,embedding-collapse-useME-3}, which combines classical interaction functions into ensembles to enable more expressive downstream modeling.
\begin{equation}\label{eq:interactionnext}
X^{(l+1)} = X^{(l)} + f^{(l)}(\text{Concat}_{i=1}^m I_i^{(l)}(Z_i^{(l)}))\ .
\end{equation}

\subsection{Training Objective}\label{sec-method:optimization}

Let \(L\) denote the number of RoBlock layers. We aggregate outputs from all layers via simple averaging and pass the result through a projection MLP \(h\) to produce the final prediction, capturing multi-level feature interactions while stabilizing training. 
Following standard practice in recommendation benchmarks~\cite{benchmark-bars,benchmark-fuxictr}, we adopt binary cross-entropy as the base loss and further incorporate HSIC regularization with trade-off \(\beta\), yielding the overall training objective (for a batch of size $B$):
\begin{equation}\label{eq:loss}
\mathcal{L} = \frac{1}{B}\sum_{b=1}^{B}\left(\mathcal{L}_{\text{BCE}}\Big(y_b, h\big(\frac{1}{L}\sum_{l=1}^{L} X^{(l)}_b\big)\Big) + \beta \sum_{l=1}^{L} \mathcal{L}_{\text{H},b}^{(l)}\right). \notag
\end{equation}

\section{Theoretical Analysis}\label{sec-theory}

We provide a theoretical examination of RoBlock, focusing on how its modules maintain embedding spectrum and prevent collapse as the network depth increases.

\subsection{Spectrum Re-balancing via Rank-1 Update}\label{sec-theory-rank1update}

RoBlock applies rank-1 update normalization to the input, yielding an enhanced embedding with a rebalanced spectrum. 
This is formally captured by the proposition below:

\begin{proposition}\label{prop:rank1update}
Let \(\tilde{X}\) denote the enhanced embedding obtained via Equation~\ref{eq:rank1update} at the \(t\)-th iteration, starting from a random vector \(v^{(0)} \sim \mathcal{N}(0,I)\). 
Then \(\mathbb{E}_{v^{(0)}\sim \mathcal{N}(0,I)} (\tilde{X})=U \tilde{\Sigma} V^{\top}\) exhibits a rebalanced spectrum, where \(\sigma_1 \geq \sigma_2 \geq \cdots \geq \sigma_{d}\) denote the ordered singular values of \(X\), \(\tilde{\Sigma} = \operatorname{diag}\big[(1-\lambda_1(t))\sigma_1, (1-\lambda_2(t))\sigma_2, \cdots, (1-\lambda_{d}(t))\sigma_{d}\big]\), \(\lambda_i(t)=\mathbb{E}_{y\sim\mathcal{N}(0;I)}\big(\frac{\left(y_{i} \sigma_{i}^{2t}\right)^{2}}{ \sum_{l=1}^{d}\left(y_{l} \sigma_{l}^{2t}\right)^{2}})\), and \(y = V^{\top}v^{(0)}\). 
Since \(0\leq 1-\lambda_1(t) \leq 1-\lambda_2(t) \leq \cdots \leq 1-\lambda_{d}(t)\leq 1\) for \(\sigma_1 \geq \sigma_2 \geq \cdots \geq \sigma_{d}\), so the \((1-\lambda_i)\) gets smaller or larger as $\sigma_i$ gets larger or smaller, respectively.
\end{proposition}

\begin{figure}[t]
\centering
    \includegraphics[width=.95\linewidth]{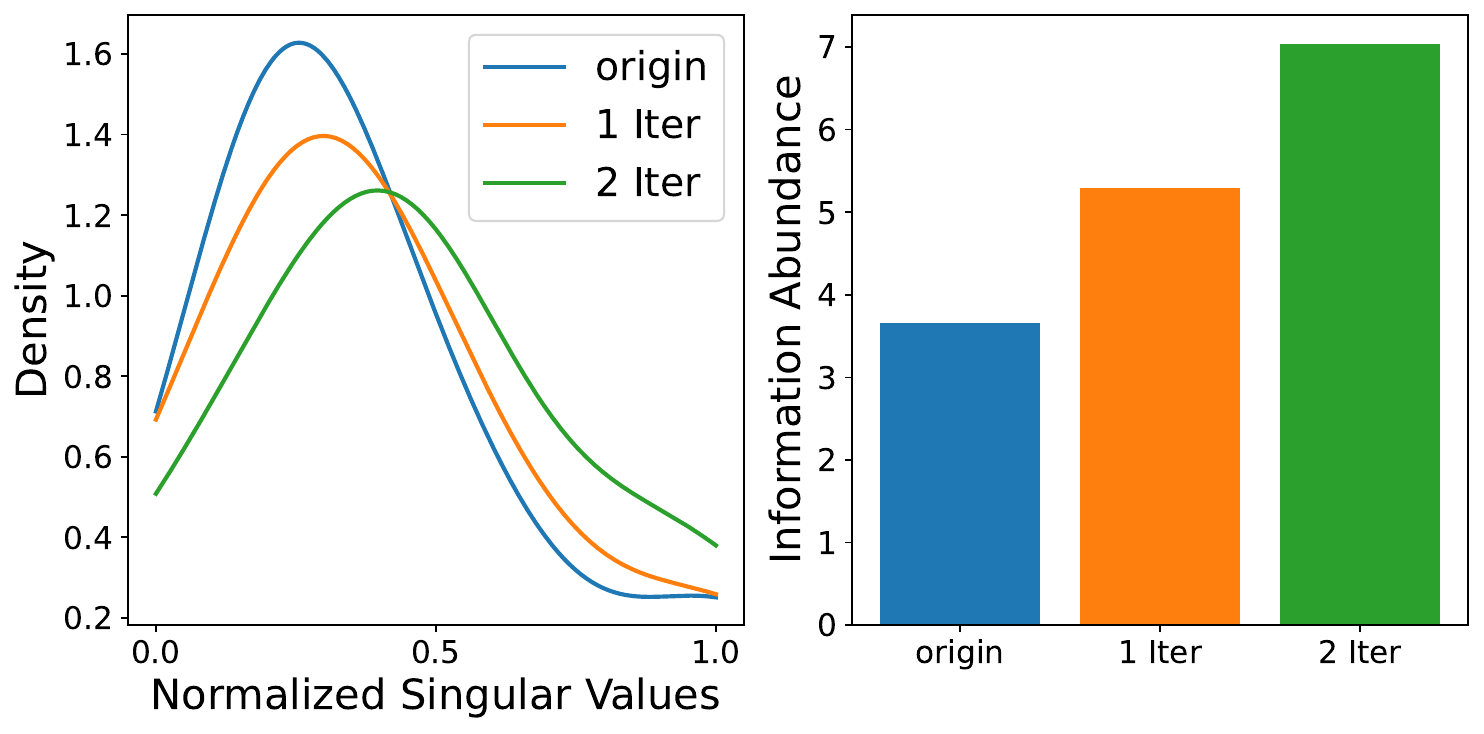}
    \caption{Effect of rank-1 update normalization on the singular value distribution and the information abundance.}
    \label{fig:rank1update}
\end{figure}

The proof is provided in Appendix~\ref{app:prop:rank1update}. 
Proposition~\ref{prop:rank1update} shows that applying rank-1 update to \(X\) reduces large singular values while amplifying smaller ones in the resulting \(\tilde{X}\). 
Consequently, the spectrum of \(\tilde{X}\) becomes more balanced, thus leading to an increase in information abundance.

To illustrate this effect, Figure~\ref{fig:rank1update} presents a numerical example using a low-rank random matrix with \(n=10{,}000\) and \(d=10\), where rank-1 updates are applied for one and two iterations. 
The plots show the distribution of singular values (\textbf{normalized by the maximum}) together with the corresponding information abundance. 
With each iteration, the density of large singular values (\(\lambda\in\lbrack0.5,1\rbrack\)) increases, while that of smaller ones (\(\lambda\in\lbrack0,0.5\rbrack\)) decreases. 
This density shift indicates a more balanced spectrum—by contrast, the original matrix exhibits a high density of small singular values, reflecting rank collapse—further confirming that rank-1 update effectively enhances the embedding quality.

\subsection{Dimensional Robustness of Embedding Decoupler}\label{sec-theory-rankrobustdecoupler}

RoBlock employs the embedding decoupler to generate a set of \(m\) embeddings, regularized via the HSIC. 
These embeddings, beyond the mutual independence enforced by HSIC~\cite{hsic-1,hsic-2}, also exhibit crucial \textit{spectrum (dimensional) robustness}, as formally stated below:

\begin{proposition}\label{prop:rankrobustdecoupler}
Let \(E_i = E_i(\tilde{X})\), for \(i = 1, \dots, m\), denote the embeddings generated by the decoupler and regularized using HSIC, and let the concatenated embedding be
\(
E(\tilde{X}) = \lbrack\,E_1(\tilde{X}),\dots,E_m(\tilde{X})\rbrack .
\) 
Under exact HSIC regularization, \(E^{\top}_pE_q=0\) for all \(p\neq q\), and hence
\(
\operatorname{rank}(E(\tilde{X})) = \sum_{i=1}^m \operatorname{rank}(E_i(\tilde{X})).
\)
Under perturbation or approximate HSIC regularization, write 
\(
\Sigma_{\mathrm{blk}} = \operatorname{blkdiag}(E^{\top}_1E_1,\dots,E_m^{\top}E_m),
\) 
and let \(\Sigma = \Sigma_{\mathrm{blk}} + \Delta\), where \(\Delta\) denotes the perturbation. 
If \(\Sigma_{\mathrm{blk}}\) has \(r\) eigenvalues bounded below by \(\gamma > 0\) and \(\|\Delta\|_2 < \gamma\), then \(\Sigma\) retains at least \(r\) eigenvalues greater than \(\gamma - \|\Delta\|_2 > 0\). 
Hence, the numerical rank of \(\Sigma\) is preserved up to the spectral norm of the perturbation \(\Delta\), implying that \(\Sigma_{\mathrm{blk}}\) and, consequently, \(E(\tilde{X})\) maintains robustness of its spectrum.
\end{proposition}

The proof is provided in Appendix~\ref{app:prop:rankrobustdecoupler}. 
Proposition~\ref{prop:rankrobustdecoupler} establishes that, for centered components with exact linear-HSIC orthogonality, the concatenated embedding achieves provable rank additivity. 
In practical settings with approximate HSIC minimization, bounded cross-component Gram terms in \(\Sigma_{\mathrm{blk}}\) guarantee that the rank remains stable. 
Hence, the decoupled components capture complementary linear subspaces and preserve robustness of the embedding spectrum.

\begin{table*}[!t]
\centering
\begin{tabular}{cccccc|cccc}
\hline
\multicolumn{2}{c}{\multirow{2}{*}{Model}} & \multicolumn{4}{c|}{Avazu}                                    & \multicolumn{4}{c}{Criteo}                                    \\ \cline{3-10} 
\multicolumn{2}{c}{}                       & base                     & 2$\times$ & 5$\times$ & 10$\times$ & base                     & 2$\times$ & 5$\times$ & 10$\times$ \\ \hline
\multirow{2}{*}{DNN}            & SE       & \multirow{2}{*}{0.78921} & 0.78920   & 0.78914   & 0.78896    & \multirow{2}{*}{0.81092} & 0.81073   & 0.81061   & 0.81048    \\
                                & ME       &                          & 0.78957   & 0.78982   & 0.79004    &                          & 0.81125   & 0.81149   & 0.81168    \\ \hline
\multirow{2}{*}{Crossnet}       & SE       & \multirow{2}{*}{0.79010} & 0.79004   & 0.79002   & 0.78982    & \multirow{2}{*}{0.81161} & 0.81163   & 0.81152   & 0.81124    \\
                                & ME       &                          & 0.79038   & 0.79061   & 0.79086    &                          & 0.81190   & 0.81222   & 0.81245    \\ \hline
\multirow{2}{*}{CIN}            & SE       & \multirow{2}{*}{0.79211} & 0.79207   & 0.79212   & 0.79192    & \multirow{2}{*}{0.81171} & 0.81168   & 0.81170   & 0.81145    \\
                                & ME       &                          & 0.79237   & 0.79264   & 0.79290    &                          & 0.81199   & 0.81225   & 0.81248    \\ \hline
\multirow{2}{*}{xDeepFM}        & SE       & \multirow{2}{*}{0.79342} & 0.79335   & 0.79330   & 0.79302    & \multirow{2}{*}{0.81348} & 0.81340   & 0.81333   & 0.81297    \\
                                & ME       &                          & 0.79368   & 0.79396   & 0.79420    &                          & 0.81366   & 0.81392   & 0.81420    \\ \hline
\multirow{2}{*}{DCNv2}          & SE       & \multirow{2}{*}{0.79403} & 0.79404   & 0.79413   & 0.79405    & \multirow{2}{*}{0.81314} & 0.81304   & 0.81299   & 0.81275    \\
                                & ME       &                          & 0.79417   & 0.79436   & 0.79452    &                          & 0.81336   & 0.81362   & 0.81395    \\ \hline
\rowcolor{lightgray!29} \multicolumn{2}{c}{\textbf{RoBlock(Ours)}} & \textbf{0.79492}         & \textbf{0.79543}  & \textbf{0.79650} & \textbf{0.79682} & \textbf{0.81382}         & \textbf{0.81401}  & \textbf{0.81424} & \textbf{0.81463} \\ \hline
\end{tabular}
\caption{Test AUC of \textit{``shallow''} models (higher is better). Bold values indicate the best performance among vanilla single embedding (SE) and multi-embedding (ME) settings. Complete results can be found in Appendix~\ref{app:exp-results}.}
\label{table-shallow-criteo}
\end{table*}

\subsection{Collapse Mitigation via Embedding Regeneration}\label{sec-theory-fieldgatinginteraction}

Previous research has shown that feature interaction modules are a major contributor to embedding collapse, a phenomenon known as \textit{interaction collapse}~\cite{embedding-collapse-1-multiembedding}. 
We demonstrate that this collapse can be substantially reduced by regenerating the embeddings fed into the interaction modules, as formalized below:

\begin{proposition}\label{prop:fieldgatinginteraction}
Let \(\theta_{j,i}>0\) be the per-row weights generated by an MLP-parameterized field-wise gating mechanism, and let \(D_i=\operatorname{diag}(\theta_{1,i},\dots,\theta_{n,i})\in\mathbb{R}^{n\times n}\). 
Define the gated embedding \(Z \;=\; \sum_{i=1}^m D_i E_i\), and let \(q\in{\arg\max}_i \operatorname{rank}(E_i)\) and \(r=\operatorname{rank}(E_q)\). 
Assuming the routed components satisfy the non-cancellation condition \(\|\Sigma_{i\neq q}D_i E_i\|_2<\sigma_r\), we have
\begin{equation}\label{eq:boundofZ}
\max_i \operatorname{rank}(E_i) \;\le\; \operatorname{rank}(Z) \;\le\; \min\Big(k, \sum_{i=1}^m \operatorname{rank}(E_i)\Big).\notag
\end{equation}
Consequently, \(Z\) preserves the rank of the highest-rank component and provides a non-collapsed input to the feature interaction module.
\end{proposition}
Proof is provided in Appendix~\ref{app:prop:fieldgatinginteraction}. 
Proposition~\ref{prop:fieldgatinginteraction} shows that, under the non-cancellation condition, the field-wise router preserves the rank of the highest-rank component. 
This property is crucial for mitigating the interaction collapse recently identified in~\cite{embedding-collapse-1-multiembedding}, where the degeneration of interaction modules is attributed to the collapse of their input representations. 
In contrast, the gated embedding \(Z\) prevents destructive cancellation among routed embeddings, ensuring that downstream interaction modules operate on non-collapsed features. 
Corollaries in Appendix~\ref{app:prop:fieldgatinginteraction} further characterize when this property is preserved by different interaction operators, thereby ensuring informative feature propagation in subsequent RoBlock blocks.

\section{Experiments}\label{sec-exps}

In this section, we aim to address these research questions: 
{\bf RQ1:} Does RoBlock outperform existing baselines on industrial-scale benchmarks? 
{\bf RQ2:} How effectively does RoBlock mitigate embedding collapse? 
{\bf RQ3:} How does RoBlock behave under width and depth scaling? 
{\bf RQ4:} What is the computational efficiency of RoBlock?

\subsection{Setup}\label{sec-exps-setup}
Experiments are conducted on industrial-scale benchmarks, Criteo~\cite{criteo} and Avazu~\cite{avazu}, using the standardized FuxiCTR pipeline~\cite{benchmark-fuxictr} . 
Model quality is measured by AUC. 
Baselines fall into two groups: \textbf{(\romannumeral1)} \textit{shallow models} that follow conventional ``embedding–interaction'' paradigm, and \textbf{(\romannumeral2)} \textit{deep models} that stack multiple such blocks. 
The shallow group includes DNN, CrossNet~\cite{dcnv2+crossnet}, CIN~\cite{xdeepfm+cin}, xDeepFM~\cite{xdeepfm+cin}, and DCNv2~\cite{dcnv2+crossnet}, each evaluated in both vanilla and multi-embedding forms. 
The deep group includes state-of-the-art methods: DHEN~\cite{dhen}, Wukong~\cite{scaling-law-rec-1-wukong}, and RankMixer~\cite{rankmixer}, using their multi-embedding variants. 
Models are trained with embedding sizes scaled by 2×, 3×, 5×, and 10× relative to base size. 
Full details are provided in Appendices~\ref{app:exp-dataset} and~\ref{app:exp-settings}.

\begin{table*}[t]
\centering
\begin{tabular}{cccccc|cccc}
\hline
\multirow{2}{*}{Model}                         & \multirow{2}{*}{\#layers} & \multicolumn{4}{c|}{Criteo}                                               & \multicolumn{4}{c}{Avazu}                                                 \\ \cline{3-10} 
                                               &                           & base             & 2$\times$        & 5$\times$        & 10$\times$       & base             & 2$\times$        & 5$\times$        & 10$\times$       \\ \hline
\multirow{2}{*}{DHEN}                          & 2                         & 0.81345          & 0.81358          & 0.81387          & 0.81420          & 0.79394          & 0.79409          & 0.79439          & 0.79461          \\
                                               & 5                         & 0.81364          & 0.81378          & 0.81405          & 0.81434          & 0.79412          & 0.79428          & 0.79455          & 0.79478          \\ \hline
\multirow{2}{*}{Wukong}                        & 2                         & 0.81331          & 0.81342          & 0.81363          & 0.81368          & 0.79371          & 0.79382          & 0.79398          & 0.79410          \\
                                               & 5                         & 0.81347          & 0.81363          & 0.81380          & 0.81385          & 0.79386          & 0.79398          & 0.79418          & 0.79429          \\ \hline
\multirow{2}{*}{RankMixer}                          & 2                         & 0.81340          & 0.81371          & 0.81382          & 0.81412          & 0.79406         & 0.79437          & 0.79468          & 0.79491          \\
                                               & 5                         & 0.81377          & 0.81354          & 0.81401          & 0.81436          & 0.79433          & 0.79457          & 0.79499          & 0.79486          \\ \hline
\rowcolor{lightgray!29}                           & 2                          & \textbf{0.81386} & \textbf{0.81407}  & \textbf{0.81428} & \textbf{0.81469} & \textbf{0.79498} & \textbf{0.79547}  & \textbf{0.79654} & \textbf{0.79687} \\
\rowcolor{lightgray!29}
\multirow{-2}{*}{\textbf{RoBlock(Ours)}}
                           & 5                          & \textbf{0.81407} & \textbf{0.81426}  & \textbf{0.81448} & \textbf{0.81480} & \textbf{0.79521} & \textbf{0.79566}  & \textbf{0.79673} & \textbf{0.79702} \\ \hline
\end{tabular}
\caption{Test AUC of \textit{``deep''} models across varying depths. Additional depths and standard deviations are reported for DHEN, Wukong, and RoBlock in Appendix~\ref{app:exp-results}.}
\label{table-deep-main}
\end{table*}

\subsection{RQ1: Evaluating RoBlock Against Baselines}\label{sec-exps-main}

{\bf Comparison with Shallow Models.} For a fair comparison with shallow models, we set RoBlock’s depth to 1, reducing it to the standard ``embedding–interaction'' paradigm. 
As shown in Table~\ref{table-shallow-criteo}, this single-layer RoBlock consistently outperforms all shallow baselines, achieving \textbf{up to a 0.0023 AUC gain}—already considered \textbf{substantial in industrial CTR prediction}~\cite{DIN}—with the margin increasing as the embedding size grows. 
Notably, even in regimes where shallow models benefit from multi-embedding~\cite{embedding-collapse-1-multiembedding}, RoBlock yields significantly larger improvements, indicating a more effective use of multi-embedding capacity. 
This behavior aligns with the prior theoretical analysis, which highlights that RoBlock’s dimensional robustness and collapse-mitigation mechanisms preserve the usable multi-embedding signal in the first layer, thus leading to stronger overall performance.

{\bf Comparison with Deep Models.} As shown in the Table~\ref{table-deep-main}, RoBlock achieves higher performance gains than deep models, and these gains amplify as both embedding size and network depth increase. 
This shows that RoBlock harnesses the benefits of both width and depth more effectively, underscoring its strength as a scalable recommendation paradigm.

\begin{figure}[!t]
    \centering
    \subfloat[Criteo 5x.]{
        \includegraphics[width=.47\linewidth]{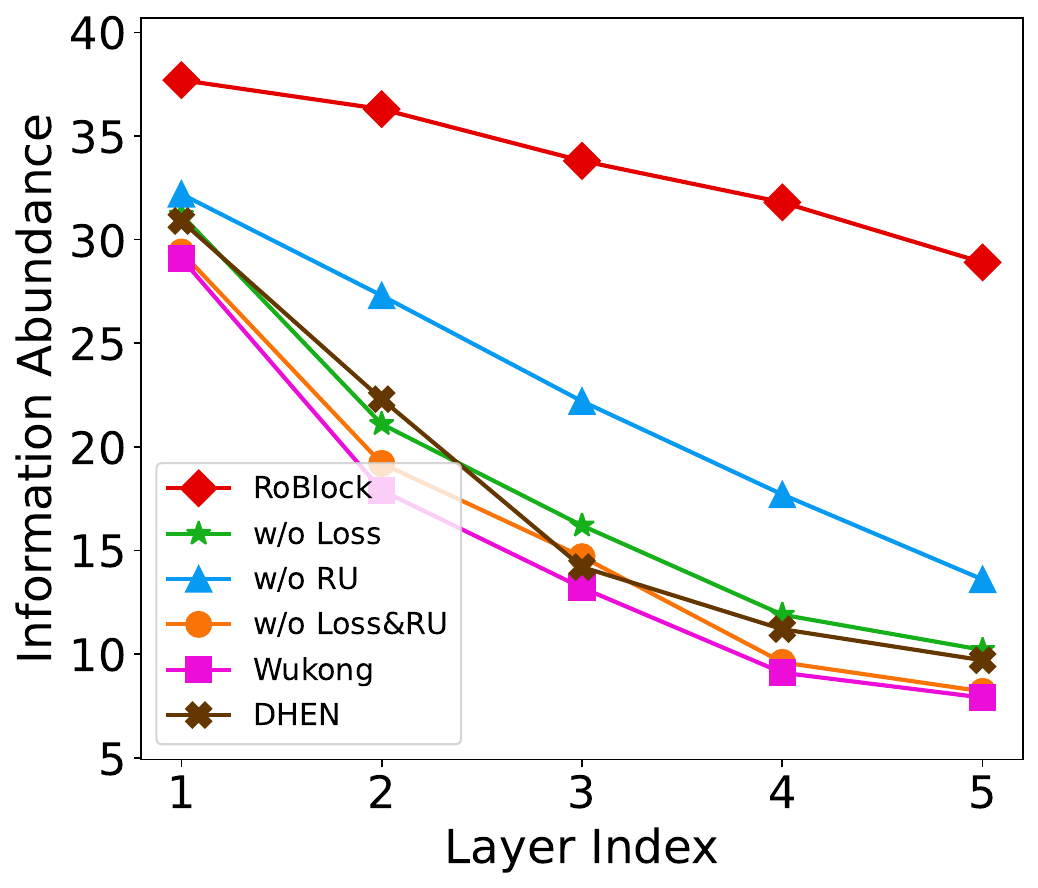}
    } 
    \subfloat[Avazu 5x.]{
        \includegraphics[width=.46\linewidth]{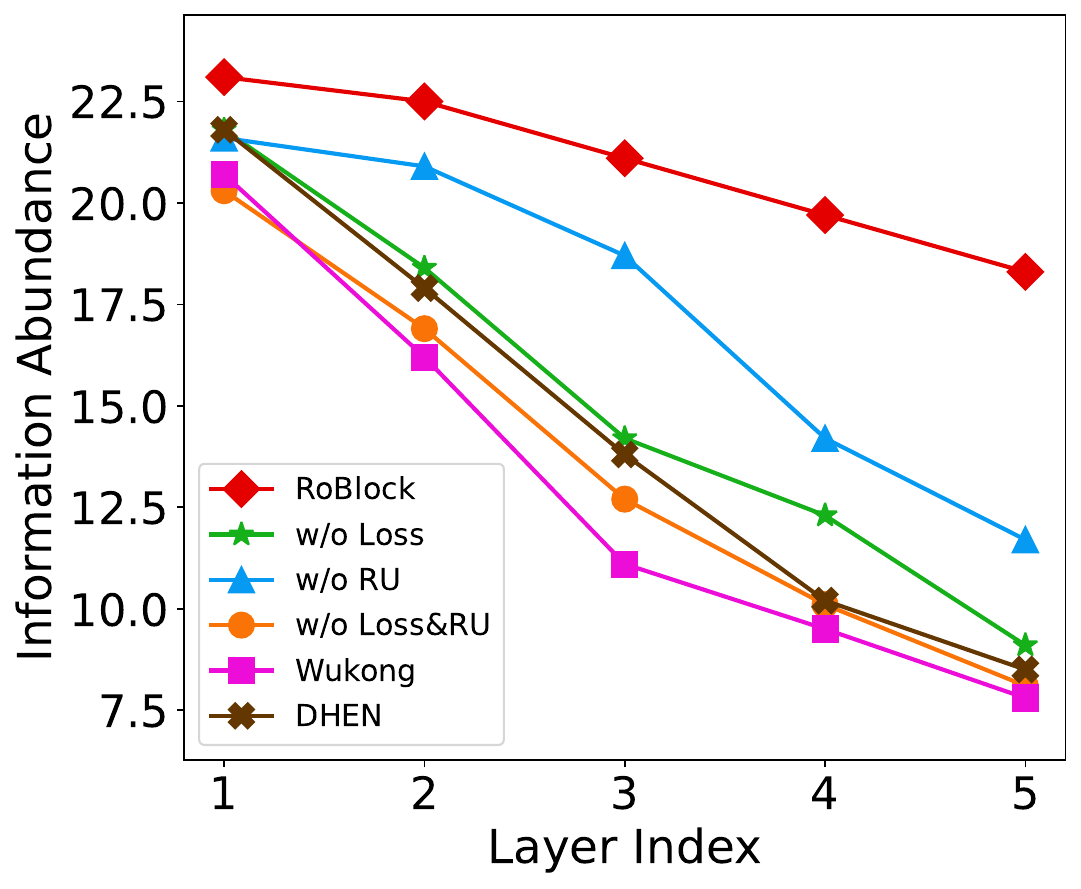}
    }
    \caption{Comparison of layer-wise Information Abundance. Full results are given in Appendix~\ref{app:exp-results}; a comparison with \textit{RankMixer} is provided in Appendix~\ref{app:parame-scaling}.}
    \label{fig:IA-layer}
\end{figure}

\subsection{RQ2: Mitigating Layer-wise Embedding Collapse}\label{sec-exps-collapse}

\begin{figure}[!t]
    \centering
    \includegraphics[width=.9\linewidth]{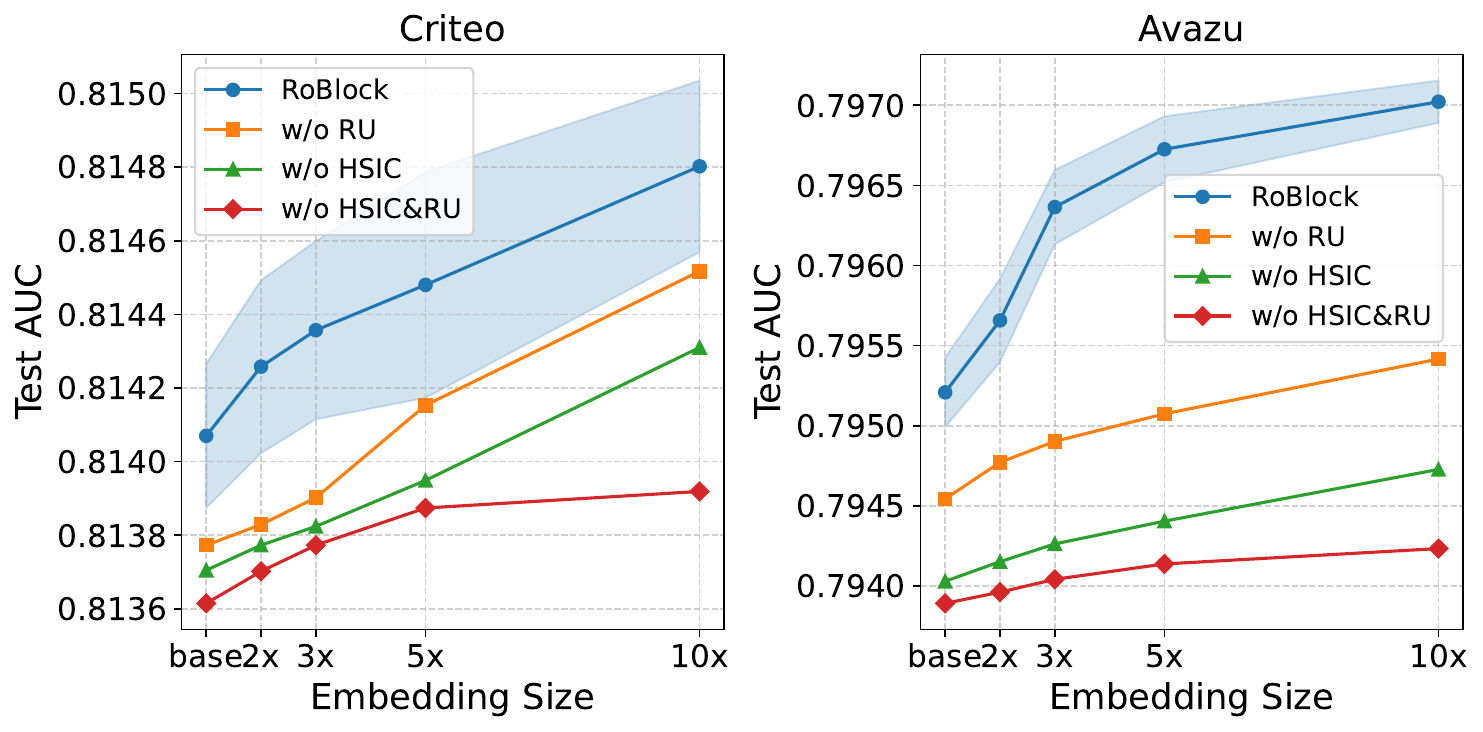}
    \caption{Test AUC across different RoBlock variants.}
    \label{fig:ia-collapse-auc}
\end{figure}

{\bf Modular Contribution.} To evaluate RoBlock’s collapse-mitigation capability and its effect on model performance, we conduct ablations on its two key components: rank-1 update normalization (RU) and HSIC regularization. 
In Figures~\ref{fig:IA-layer} and~\ref{fig:ia-collapse-auc}, we report both test AUC and layer-wise IA, and include DHEN and Wukong for comparison. 
The results demonstrate that integrating both modules substantially improves RoBlock’s IA values: without these modules (``w/o HSIC\&RU''), RoBlock’s IA slightly lags behind the baselines; adding each module incrementally improves IA, and the full design (denoted ``RoBlock'') achieves a significant gain, clearly surpassing all baselines. 
Notably, RoBlock maintains consistently high IA across all layers, while other models exhibit embedding collapse as early as the second, third, or fourth layer, highlighting the effectiveness of our anti-collapse design. 
Moreover, this increase in IA results in improved model performance, as shown in Figure~\ref{fig:ia-collapse-auc}, empirically validating the strong connection between mitigating embedding collapse and enhancing predictive performance.

\begin{figure}[!t]
    \centering
    \subfloat[IA on Criteo.]{
        \label{fig:ia-criteo-loss-main}
        \includegraphics[width=.46\linewidth]{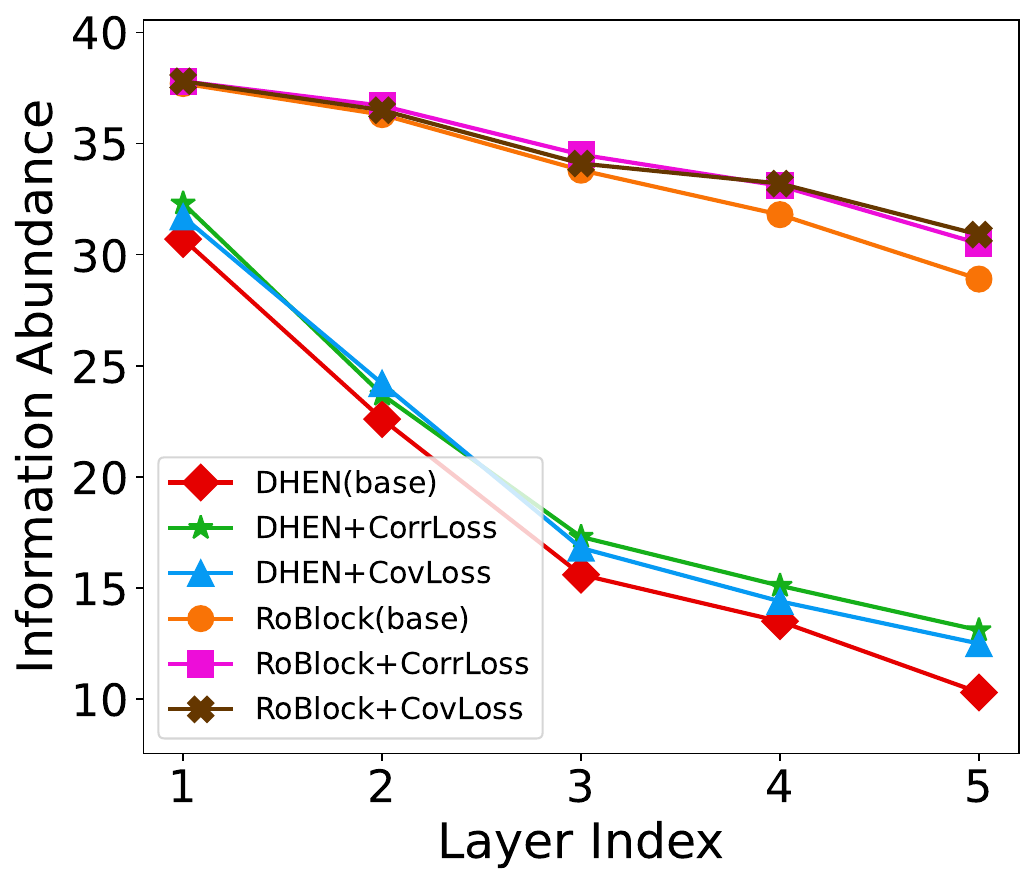}
    }
    \subfloat[Test AUC on Criteo.]{
        \label{fig:auc-criteo-loss-main}
        \includegraphics[width=.46\linewidth]{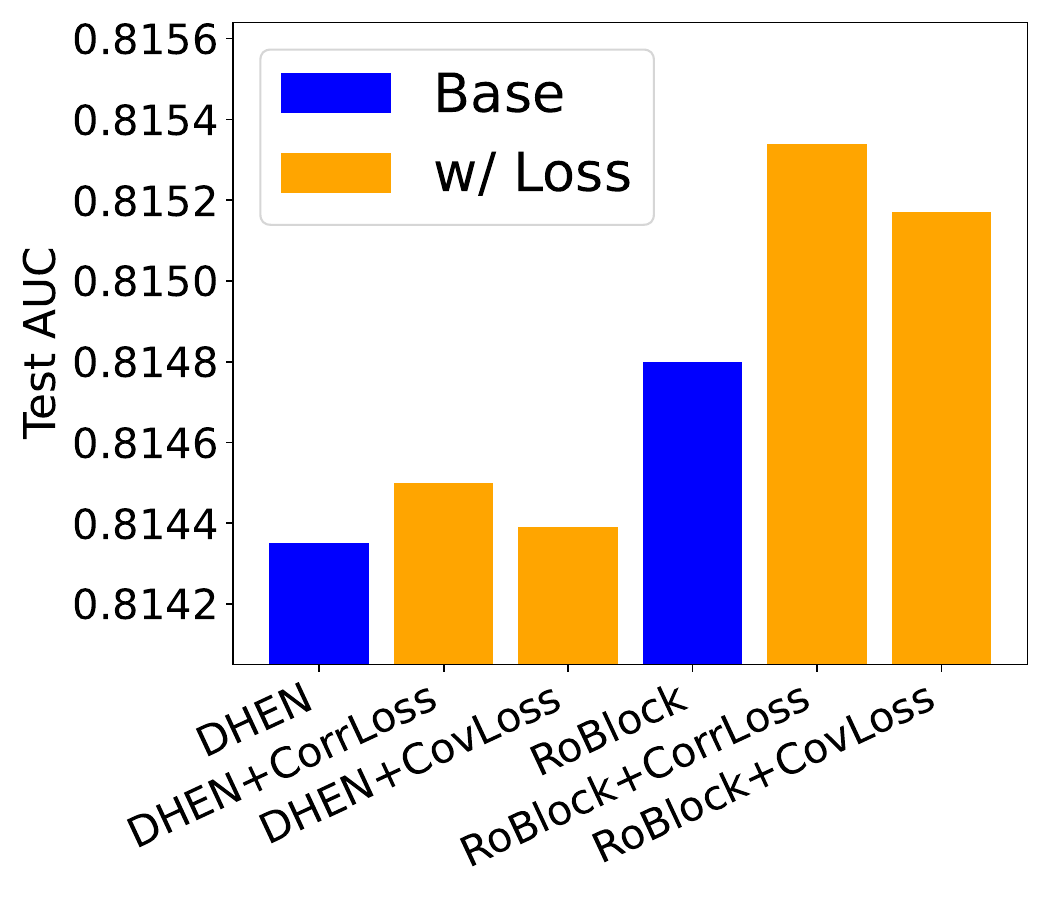}
    }
    \caption{Comparison of prior collapse mitigation methods, with applications on RoBlock. More results are in Appendix~\ref{app:exp-results}.}
    \label{fig:ia-auc-loss-main}
\end{figure}

{\bf Comparison Against Prior Collapse Mitigation.} To validate the need for RoBlock’s composite design, we compare it against two prior methods known for mitigating collapse in \textbf{shallow} recommenders, both with simple designs: CorrLoss~\cite{embedding-collapse-useME-3} and CovLoss~\cite{embedding-collapse-useME-1}. 
We apply them to a 5-layer DHEN with 10× embedding size, checking both IA and test AUC. 
As shown in Figure~\ref{fig:ia-auc-loss-main}, while these methods give small gains, the gains remain well below those of RoBlock. 
More importantly, they only reduce collapse in the first few layers; \textbf{collapse returns in deeper layers}, showing their limits in handling depth-wise collapse.

Moreover, RoBlock is \textbf{orthogonal} and easy to combine with these methods: adding CorrLoss or CovLoss on top of RoBlock further raises both IA and AUC. 
This shows that RoBlock tackles collapse at a distinct level, keeping dimensional strength across depth and outperforming simpler loss- or component-based methods in both effect and cost.

\begin{figure}[!t]
    \centering
    \subfloat[Criteo 5x.]{
        \label{fig:criteo5}
        \includegraphics[width=.46\linewidth]{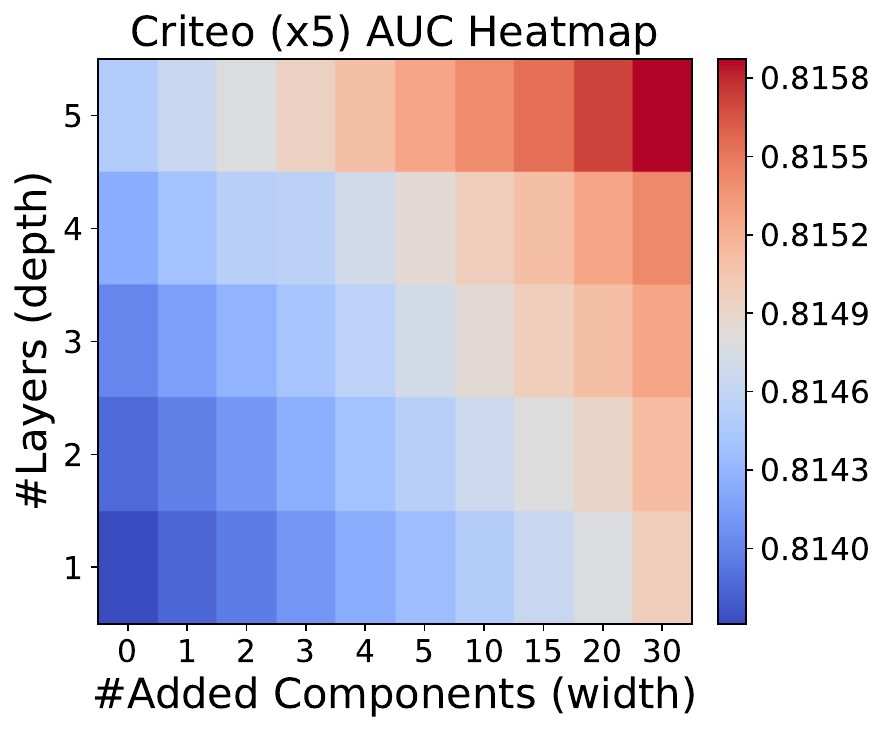}
    }
    \subfloat[Avazu 5x.]{
        \label{fig:avazu5}
        \includegraphics[width=.46\linewidth]{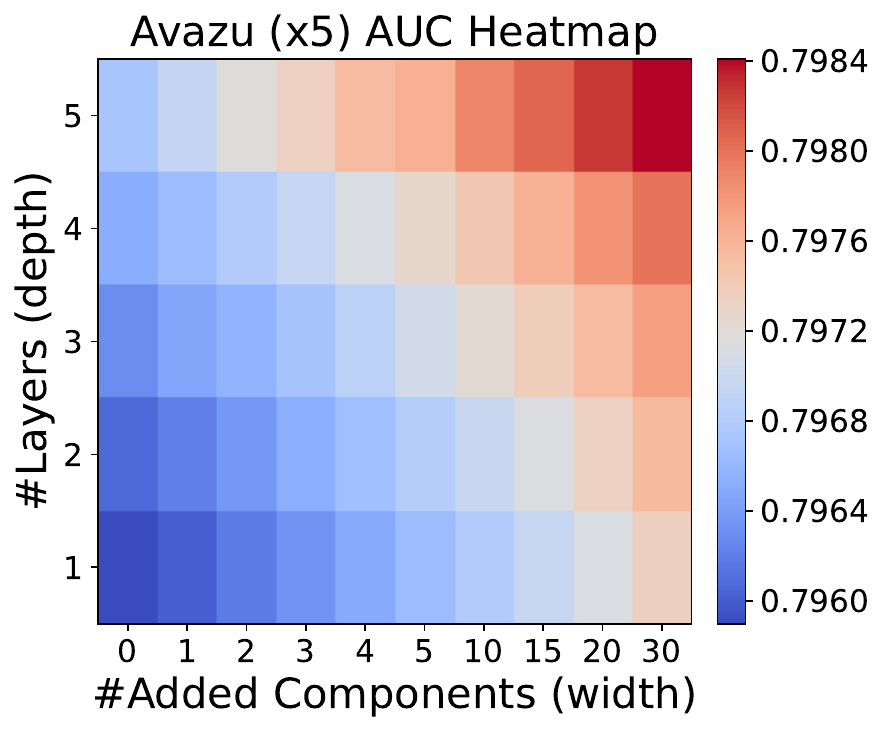}
    }
    \caption{RoBlock test AUC across \#layers and \#components on Criteo and Avazu. More results are presented in Appendix~\ref{app:exp-results}.}
    \label{fig:heatmap-hyperparam-main}
\end{figure}

\subsection{RQ3: Scaling Effects in Depth and Width}\label{sec-exps-hyperparam}

\begin{figure}[!t]
\centering
    \subfloat[Shallow Model Comparison.]{
    \includegraphics[width=.46\linewidth]{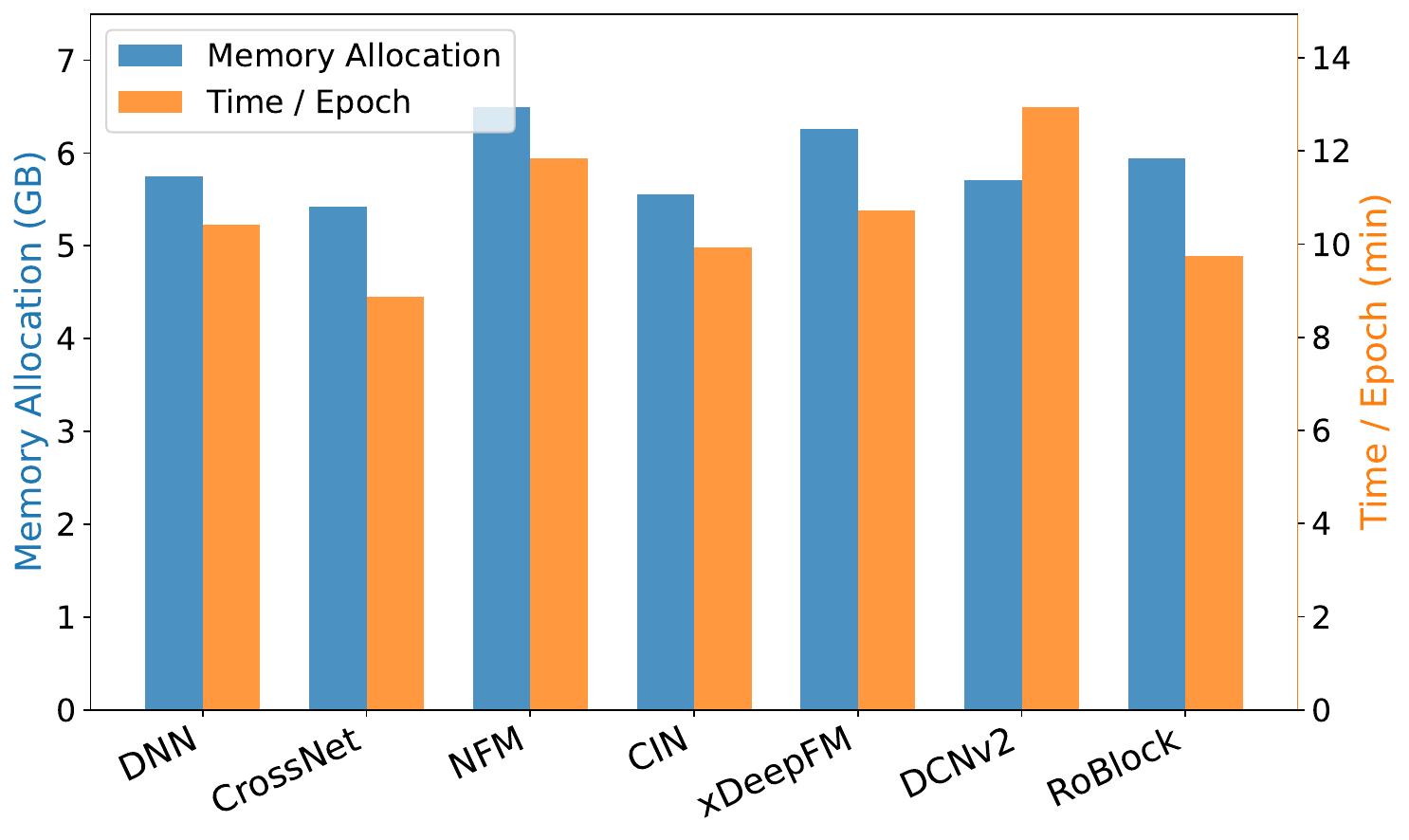}
    }
    \subfloat[Deep Model Comparison.]{
    \includegraphics[width=.46\linewidth]{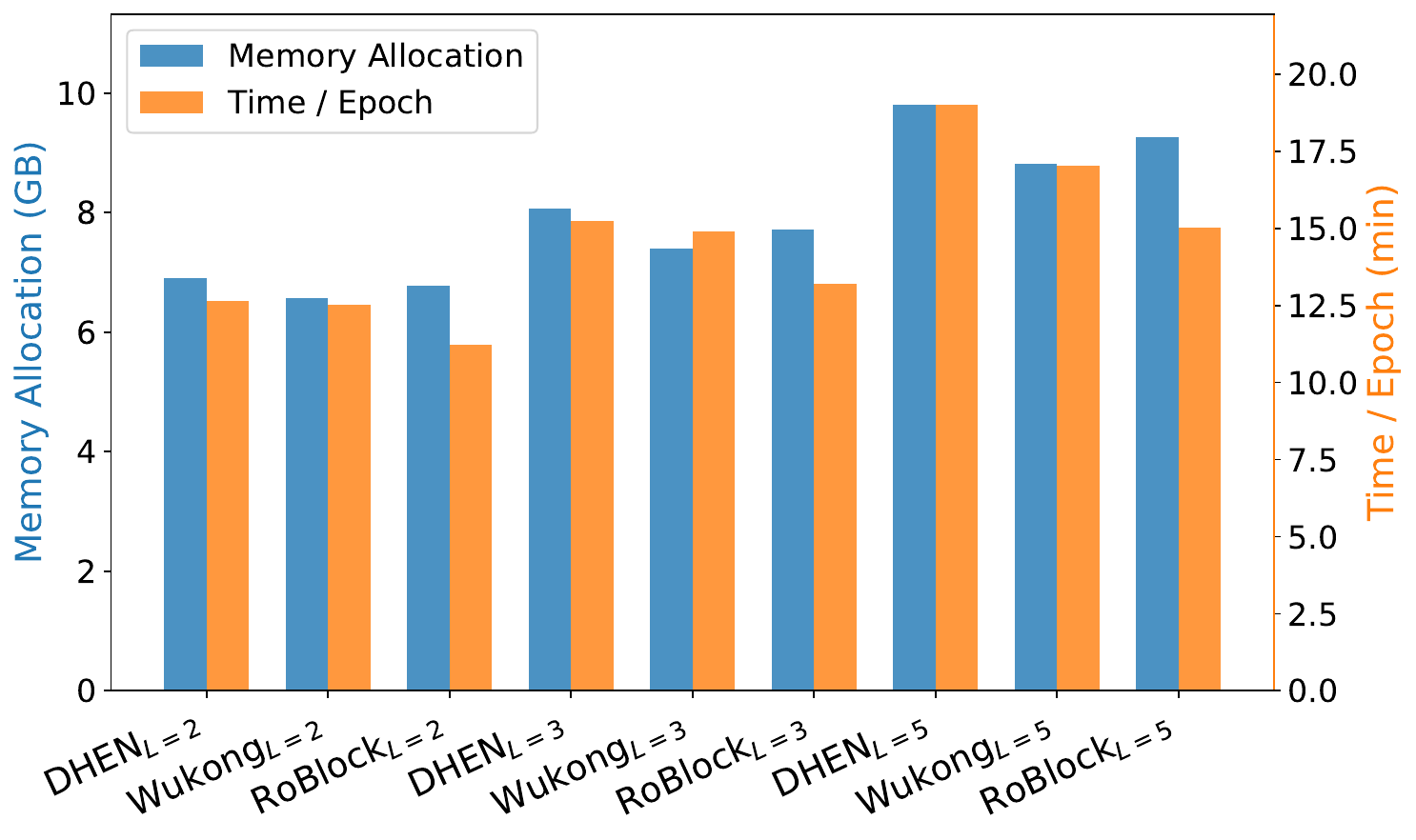}
    }
    \caption{Comparison of memory usage and training time on Criteo. Complete results are presented in Appendix~\ref{app:exp-rebuttal-efficiency}.}
    \label{fig:roblock-eff}
\end{figure}

To assess RoBlock’s scalability, we examine its behavior under different model capacities. 
Figure~\ref{fig:heatmap-hyperparam-main} visualizes heatmaps of Test AUC across different depths (number of layers) and widths (additional components beyond the default \(m = \lceil d/k \rceil \)). 
We observe that RoBlock consistently improves as both depth and width increase across all embedding sizes, indicating effective use of added capacity. 
Notably, scaling only depth or width yields limited gains, whereas scaling both together produces the largest improvements. 
This suggests that their effects are \textbf{complementary rather than additive}, as neither dimension alone fully exploits the model’s capacity. 
Appendix~\ref{app:parame-scaling} further supports this observation via a parameter scaling analysis.

\subsection{RQ4: Computational Efficiency Evaluation}\label{sec-exps-efficiency}

We compare RoBlock with baselines in terms of \textbf{GPU memory usage} and \textbf{training time per epoch} under the most demanding 10× scale-up setting. 
For fairness, RoBlock uses a single layer with shallow baselines and multiple layers with deep models, following prior setups; all baselines adopt their multi-embedding variants. 
As shown in Figure~\ref{fig:roblock-eff} (with additional details in Appendix~\ref{app:exp-rebuttal-efficiency}), RoBlock achieves strong memory efficiency (\textbf{\textcolor{blue}{blue}} bars) and fast per-epoch training (\textbf{\textcolor{orange}{orange}} bars), remaining competitive with both shallow and deep baselines. 
These gains stem from 
\textit{(\romannumeral1)} lightweight MLP-based modules; and
\textit{(\romannumeral2)} low-overhead HSIC and rank-1 updates (see Appendices~\ref{app:complexity-rank1} and~\ref{app:exp-rebuttal-complexity-hsic}). 
Overall, RoBlock delivers competitive memory usage, and efficient training and inference, making it suitable for real-world deployment.

\section{Conclusion}\label{sec-conclusion}

We study embedding collapse in real-world recommender models and reveal a previously overlooked depth-wise collapse in deep architectures, extending prior studies mainly focused on width-wise collapse. 
To address collapse across both width and depth, we propose RoBlock, a novel stackable and scalable block that enhances embedding spectrum, extracts independent components, and regenerates features for robust adaptive interactions. 
Both theoretical analysis and extensive experiments validate its effectiveness in alleviating collapse, improving overall dimensional robustness and information abundance, and consistently achieving superior performance in wider and deeper recommenders.


\section{Acknowledgments}\label{sec-acknowledgments}
This work was supported by the Tencent Rhino-Bird Focused Research Project (Grant No. P00660); the Natural Science Foundation of Guangdong Province (Grant No. 2026A1515012118); and the Guangdong Basic and Applied Basic Research Foundation (Grant No. 2025A1515140110).

\bibliography{aaai2027}

@InProceedings{multi-field-categorical-data,
author="Zhang, Weinan
and Du, Tianming
and Wang, Jun",
editor="Ferro, Nicola
and Crestani, Fabio
and Moens, Marie-Francine
and Mothe, Josiane
and Silvestri, Fabrizio
and Di Nunzio, Giorgio Maria
and Hauff, Claudia
and Silvello, Gianmaria",
title="Deep Learning over Multi-field Categorical Data",
booktitle="Advances in Information Retrieval",
year="2016",
publisher="Springer International Publishing",
address="Cham",
pages="45--57",
isbn="978-3-319-30671-1"
}

@InProceedings{hsic-1,
author="Gretton, Arthur
and Bousquet, Olivier
and Smola, Alex
and Sch{\"o}lkopf, Bernhard",
editor="Jain, Sanjay
and Simon, Hans Ulrich
and Tomita, Etsuji",
title="Measuring Statistical Dependence with Hilbert-Schmidt Norms",
booktitle="Algorithmic Learning Theory",
year="2005",
publisher="Springer Berlin Heidelberg",
address="Berlin, Heidelberg",
pages="63--77",
isbn="978-3-540-31696-1"
}

@inproceedings{hsic-2,
author = {Gretton, Arthur and Fukumizu, Kenji and Teo, Choon and Song, Le and Sch\"{o}lkopf, Bernhard and Smola, Alex},
booktitle = {Advances in Neural Information Processing Systems},
editor = {J. Platt and D. Koller and Y. Singer and S. Roweis},
pages = {},
publisher = {Curran Associates, Inc.},
title = {A Kernel Statistical Test of Independence},
url = {https://proceedings.neurips.cc/paper_files/paper/2007/file/d5cfead94f5350c12c322b5b664544c1-Paper.pdf},
volume = {20},
year = {2007}
}

@misc{adamoptimizer,
title={Adam: A Method for Stochastic Optimization}, 
author={Diederik P. Kingma and Jimmy Ba},
year={2017},
eprint={1412.6980},
archivePrefix={arXiv},
primaryClass={cs.LG},
url={https://arxiv.org/abs/1412.6980}, 
}

@InProceedings{batchnorm,
title = 	 {Batch Normalization: Accelerating Deep Network Training by Reducing Internal Covariate Shift},
author = 	 {Ioffe, Sergey and Szegedy, Christian},
booktitle = 	 {Proceedings of the 32nd International Conference on Machine Learning},
pages = 	 {448--456},
year = 	 {2015},
editor = 	 {Bach, Francis and Blei, David},
volume = 	 {37},
series = 	 {Proceedings of Machine Learning Research},
address = 	 {Lille, France},
month = 	 {07--09 Jul},
publisher =    {PMLR},
url = 	 {https://proceedings.mlr.press/v37/ioffe15.html},
}

@book{linear-algebra,
title={Introduction to linear algebra},
author={Strang, Gilbert},
year={2022},
publisher={SIAM}
}

@book{matrix-theory,
title={A survey of matrix theory and matrix inequalities},
author={Marcus, Marvin and Minc, Henryk},
volume={14},
year={1992},
publisher={Courier Corporation}
}

@book{numerical-analysis,
title={Introduction to numerical analysis},
author={Hildebrand, Francis Begnaud},
year={1987},
publisher={Courier Corporation}
}

@inproceedings{dimension-collapse-svd,
title={Understanding Dimensional Collapse in Contrastive Self-supervised Learning},
author={Li Jing and Pascal Vincent and Yann LeCun and Yuandong Tian},
booktitle={International Conference on Learning Representations},
year={2022},
url={https://openreview.net/forum?id=YevsQ05DEN7}
}

@InProceedings{dimension-collapse,
author    = {Hua, Tianyu and Wang, Wenxiao and Xue, Zihui and Ren, Sucheng and Wang, Yue and Zhao, Hang},
title     = {On Feature Decorrelation in Self-Supervised Learning},
booktitle = {Proceedings of the IEEE/CVF International Conference on Computer Vision (ICCV)},
month     = {October},
year      = {2021},
pages     = {9598-9608}
}

@misc{criteo,
author = {Jean-Baptiste Tien and joycenv and Olivier Chapelle},
title = {Display Advertising Challenge},
year = {2014},
howpublished = {\url{https://kaggle.com/competitions/criteo-display-ad-challenge}},
note = {Kaggle}
}

@misc{avazu,
author = {Steve Wang and Will Cukierski},
title = {Click-Through Rate Prediction},
year = {2014},
howpublished = {\url{https://kaggle.com/competitions/avazu-ctr-prediction}},
note = {Kaggle}
}

@InProceedings{foundation-model-sam,
author    = {Kirillov, Alexander and Mintun, Eric and Ravi, Nikhila and Mao, Hanzi and Rolland, Chloe and Gustafson, Laura and Xiao, Tete and Whitehead, Spencer and Berg, Alexander C. and Lo, Wan-Yen and Dollar, Piotr and Girshick, Ross},
title     = {Segment Anything},
booktitle = {Proceedings of the IEEE/CVF International Conference on Computer Vision (ICCV)},
month     = {October},
year      = {2023},
pages     = {4015-4026}
}

@article{foundation-model-gpt4,
title={Gpt-4 technical report},
author={Achiam, Josh and Adler, Steven and Agarwal, Sandhini and Ahmad, Lama and Akkaya, Ilge and Aleman, Florencia Leoni and Almeida, Diogo and Altenschmidt, Janko and Altman, Sam and Anadkat, Shyamal and others},
journal={arXiv preprint arXiv:2303.08774},
year={2023}
}

@InProceedings{foundation-model-clip,
title = 	 {Learning Transferable Visual Models From Natural Language Supervision},
author =       {Radford, Alec and Kim, Jong Wook and Hallacy, Chris and Ramesh, Aditya and Goh, Gabriel and Agarwal, Sandhini and Sastry, Girish and Askell, Amanda and Mishkin, Pamela and Clark, Jack and Krueger, Gretchen and Sutskever, Ilya},
booktitle = 	 {Proceedings of the 38th International Conference on Machine Learning},
pages = 	 {8748--8763},
year = 	 {2021},
editor = 	 {Meila, Marina and Zhang, Tong},
volume = 	 {139},
series = 	 {Proceedings of Machine Learning Research},
month = 	 {18--24 Jul},
publisher =    {PMLR},
url = 	 {https://proceedings.mlr.press/v139/radford21a.html},
}

@InProceedings{foundation-model-latentdiffusion,
author    = {Rombach, Robin and Blattmann, Andreas and Lorenz, Dominik and Esser, Patrick and Ommer, Bj\"orn},
title     = {High-Resolution Image Synthesis With Latent Diffusion Models},
booktitle = {Proceedings of the IEEE/CVF Conference on Computer Vision and Pattern Recognition (CVPR)},
month     = {June},
year      = {2022},
pages     = {10684-10695}
}

@inproceedings{xdeepfm+cin,
author = {Lian, Jianxun and Zhou, Xiaohuan and Zhang, Fuzheng and Chen, Zhongxia and Xie, Xing and Sun, Guangzhong},
title = {xDeepFM: Combining Explicit and Implicit Feature Interactions for Recommender Systems},
year = {2018},
isbn = {9781450355520},
publisher = {Association for Computing Machinery},
address = {New York, NY, USA},
url = {https://doi.org/10.1145/3219819.3220023},
doi = {10.1145/3219819.3220023},
booktitle = {Proceedings of the 24th ACM SIGKDD International Conference on Knowledge Discovery \& Data Mining},
pages = {1754–1763},
numpages = {10},
location = {London, United Kingdom},
series = {KDD '18}
}

@inproceedings{dcnv2+crossnet,
author = {Wang, Ruoxi and Shivanna, Rakesh and Cheng, Derek and Jain, Sagar and Lin, Dong and Hong, Lichan and Chi, Ed},
title = {DCN V2: Improved Deep \& Cross Network and Practical Lessons for Web-scale Learning to Rank Systems},
year = {2021},
isbn = {9781450383127},
publisher = {Association for Computing Machinery},
address = {New York, NY, USA},
url = {https://doi.org/10.1145/3442381.3450078},
doi = {10.1145/3442381.3450078},
booktitle = {Proceedings of the Web Conference 2021},
pages = {1785–1797},
numpages = {13},
location = {Ljubljana, Slovenia},
series = {WWW '21}
}

@inproceedings{nfm,
author = {He, Xiangnan and Chua, Tat-Seng},
title = {Neural Factorization Machines for Sparse Predictive Analytics},
year = {2017},
isbn = {9781450350228},
publisher = {Association for Computing Machinery},
address = {New York, NY, USA},
url = {https://doi.org/10.1145/3077136.3080777},
doi = {10.1145/3077136.3080777},
booktitle = {Proceedings of the 40th International ACM SIGIR Conference on Research and Development in Information Retrieval},
pages = {355–364},
numpages = {10},
location = {Shinjuku, Tokyo, Japan},
series = {SIGIR '17}
}

@inproceedings{deepfm,
author = {Guo, Huifeng and Tang, Ruiming and Ye, Yunming and Li, Zhenguo and He, Xiuqiang},
title = {DeepFM: a factorization-machine based neural network for CTR prediction},
year = {2017},
isbn = {9780999241103},
publisher = {AAAI Press},
booktitle = {Proceedings of the 26th International Joint Conference on Artificial Intelligence},
pages = {1725–1731},
numpages = {7},
location = {Melbourne, Australia},
series = {IJCAI'17}
}

@INPROCEEDINGS{fm,
author={Rendle, Steffen},
booktitle={2010 IEEE International Conference on Data Mining}, 
title={Factorization Machines}, 
year={2010},
volume={},
number={},
pages={995-1000},
doi={10.1109/ICDM.2010.127}
}

@inproceedings{DIN,
author = {Zhou, Guorui and Zhu, Xiaoqiang and Song, Chenru and Fan, Ying and Zhu, Han and Ma, Xiao and Yan, Yanghui and Jin, Junqi and Li, Han and Gai, Kun},
title = {Deep Interest Network for Click-Through Rate Prediction},
year = {2018},
isbn = {9781450355520},
publisher = {Association for Computing Machinery},
address = {New York, NY, USA},
url = {https://doi.org/10.1145/3219819.3219823},
doi = {10.1145/3219819.3219823},
booktitle = {Proceedings of the 24th ACM SIGKDD International Conference on Knowledge Discovery \& Data Mining},
pages = {1059–1068},
numpages = {10},
location = {London, United Kingdom},
series = {KDD '18}
}

@inproceedings{benchmark-bars,
author = {Zhu, Jieming and Dai, Quanyu and Su, Liangcai and Ma, Rong and Liu, Jinyang and Cai, Guohao and Xiao, Xi and Zhang, Rui},
title = {BARS: Towards Open Benchmarking for Recommender Systems},
year = {2022},
isbn = {9781450387323},
publisher = {Association for Computing Machinery},
address = {New York, NY, USA},
url = {https://doi.org/10.1145/3477495.3531723},
doi = {10.1145/3477495.3531723},
booktitle = {Proceedings of the 45th International ACM SIGIR Conference on Research and Development in Information Retrieval},
pages = {2912–2923},
numpages = {12},
location = {Madrid, Spain},
series = {SIGIR '22}
}

@inproceedings{benchmark-fuxictr,
author = {Zhu, Jieming and Liu, Jinyang and Yang, Shuai and Zhang, Qi and He, Xiuqiang},
title = {Open Benchmarking for Click-Through Rate Prediction},
year = {2021},
isbn = {9781450384469},
publisher = {Association for Computing Machinery},
address = {New York, NY, USA},
url = {https://doi.org/10.1145/3459637.3482486},
doi = {10.1145/3459637.3482486},
booktitle = {Proceedings of the 30th ACM International Conference on Information \& Knowledge Management},
pages = {2759–2769},
numpages = {11},
location = {Virtual Event, Queensland, Australia},
series = {CIKM '21}
}

@inproceedings{embedding-collapse-1-multiembedding,
title={On the Embedding Collapse when Scaling up Recommendation Models},
author={Xingzhuo Guo and Junwei Pan and Ximei Wang and Baixu Chen and Jie Jiang and Mingsheng Long},
booktitle={Forty-first International Conference on Machine Learning},
year={2024},
url={https://openreview.net/forum?id=aPVwOAr1aW}
}

@inproceedings{embedding-collapse-2,
author = {Pan, Junwei and Xue, Wei and Wang, Ximei and Yu, Haibin and Liu, Xun and Quan, Shijie and Qiu, Xueming and Liu, Dapeng and Xiao, Lei and Jiang, Jie},
title = {Ads Recommendation in a Collapsed and Entangled World},
year = {2024},
isbn = {9798400704901},
publisher = {Association for Computing Machinery},
address = {New York, NY, USA},
url = {https://doi.org/10.1145/3637528.3671607},
doi = {10.1145/3637528.3671607},
booktitle = {Proceedings of the 30th ACM SIGKDD Conference on Knowledge Discovery and Data Mining},
pages = {5566–5577},
numpages = {12},
location = {Barcelona, Spain},
series = {KDD '24}
}

@inproceedings{embedding-collapse-3,
author = {Chen, Huiyuan and Lai, Vivian and Jin, Hongye and Jiang, Zhimeng and Das, Mahashweta and Hu, Xia},
title = {Towards Mitigating Dimensional Collapse of Representations in Collaborative Filtering},
year = {2024},
isbn = {9798400703713},
publisher = {Association for Computing Machinery},
address = {New York, NY, USA},
url = {https://doi.org/10.1145/3616855.3635832},
doi = {10.1145/3616855.3635832},
booktitle = {Proceedings of the 17th ACM International Conference on Web Search and Data Mining},
pages = {106–115},
numpages = {10},
location = {Merida, Mexico},
series = {WSDM '24}
}

@misc{embedding-collapse-useME-1,
title={Crocodile: Cross Experts Covariance for Disentangled Learning in Multi-Domain Recommendation}, 
author={Zhutian Lin and Junwei Pan and Haibin Yu and Xi Xiao and Ximei Wang and Zhixiang Feng and Shifeng Wen and Shudong Huang and Dapeng Liu and Lei Xiao},
year={2024},
eprint={2405.12706},
archivePrefix={arXiv},
primaryClass={cs.IR},
url={https://arxiv.org/abs/2405.12706}, 
}

@misc{embedding-collapse-useME-2,
title={A Collaborative Ensemble Framework for CTR Prediction}, 
author={Xiaolong Liu and Zhichen Zeng and Xiaoyi Liu and Siyang Yuan and Weinan Song and Mengyue Hang and Yiqun Liu and Chaofei Yang and Donghyun Kim and Wen-Yen Chen and Jiyan Yang and Yiping Han and Rong Jin and Bo Long and Hanghang Tong and Philip S. Yu},
year={2024},
eprint={2411.13700},
archivePrefix={arXiv},
primaryClass={cs.IR},
url={https://arxiv.org/abs/2411.13700}, 
}

@misc{embedding-collapse-useME-3,
title={Enhancing CTR Prediction with De-correlated Expert Networks}, 
author={Jiancheng Wang and Mingjia Yin and Hao Wang and Enhong Chen},
year={2025},
eprint={2505.17925},
archivePrefix={arXiv},
primaryClass={cs.IR},
url={https://arxiv.org/abs/2505.17925}, 
}

@article{embedding-collapse-useME-4, 
title={STEM: Unleashing the Power of Embeddings for Multi-task Recommendation}, 
author={Liangcai Su and Junwei Pan and Ximei Wang and Xi Xiao and Shijie Quan and Xihua Chen and Jie Jiang},
year={2024},
eprint={2308.13537},
archivePrefix={arXiv},
primaryClass={cs.IR},
url={https://arxiv.org/abs/2308.13537}, 
}

@inproceedings{scaling-law-rec-1-wukong,
title={Wukong: Towards a Scaling Law for Large-Scale Recommendation},
author={Buyun Zhang and Liang Luo and Yuxin Chen and Jade Nie and Xi Liu and Shen Li and Yanli Zhao and Yuchen Hao and Yantao Yao and Ellie Dingqiao Wen and Jongsoo Park and Maxim Naumov and Wenlin Chen},
booktitle={Forty-first International Conference on Machine Learning},
year={2024},
url={https://openreview.net/forum?id=8iUgr2nuwo}
}

@inproceedings{scaling-law-rec-2,
author = {Zhang, Gaowei and Hou, Yupeng and Lu, Hongyu and Chen, Yu and Zhao, Wayne Xin and Wen, Ji-Rong},
title = {Scaling Law of Large Sequential Recommendation Models},
year = {2024},
isbn = {9798400705052},
publisher = {Association for Computing Machinery},
address = {New York, NY, USA},
url = {https://doi.org/10.1145/3640457.3688129},
doi = {10.1145/3640457.3688129},
booktitle = {Proceedings of the 18th ACM Conference on Recommender Systems},
pages = {444–453},
numpages = {10},
location = {Bari, Italy},
series = {RecSys '24}
}

@misc{scaling-law-rec-3,
title={Scaling New Frontiers: Insights into Large Recommendation Models}, 
author={Wei Guo and Hao Wang and Luankang Zhang and Jin Yao Chin and Zhongzhou Liu and Kai Cheng and Qiushi Pan and Yi Quan Lee and Wanqi Xue and Tingjia Shen and Kenan Song and Kefan Wang and Wenjia Xie and Yuyang Ye and Huifeng Guo and Yong Liu and Defu Lian and Ruiming Tang and Enhong Chen},
year={2024},
eprint={2412.00714},
archivePrefix={arXiv},
primaryClass={cs.IR},
url={https://arxiv.org/abs/2412.00714}, 
}

@inproceedings{scaling-law-rec-4,
author = {Wang, Chunqi and Wu, Bingchao and Chen, Zheng and Shen, Lei and Wang, Bing and Zeng, Xiaoyi},
title = {Scaling Transformers for Discriminative Recommendation via Generative Pretraining},
year = {2025},
isbn = {9798400714542},
publisher = {Association for Computing Machinery},
address = {New York, NY, USA},
url = {https://doi.org/10.1145/3711896.3737117},
doi = {10.1145/3711896.3737117},
booktitle = {Proceedings of the 31st ACM SIGKDD Conference on Knowledge Discovery and Data Mining V.2},
pages = {2893–2903},
numpages = {11},
location = {Toronto ON, Canada},
series = {KDD '25}
}

@misc{dhen,
title={DHEN: A Deep and Hierarchical Ensemble Network for Large-Scale Click-Through Rate Prediction}, 
author={Buyun Zhang and Liang Luo and Xi Liu and Jay Li and Zeliang Chen and Weilin Zhang and Xiaohan Wei and Yuchen Hao and Michael Tsang and Wenjun Wang and Yang Liu and Huayu Li and Yasmine Badr and Jongsoo Park and Jiyan Yang and Dheevatsa Mudigere and Ellie Wen},
year={2022},
eprint={2203.11014},
archivePrefix={arXiv},
primaryClass={cs.IR},
url={https://arxiv.org/abs/2203.11014}, 
}

@InProceedings{power-iteration,
author="Yu, Tan
and Cai, Yunfeng
and Li, Ping",
editor="Vedaldi, Andrea
and Bischof, Horst
and Brox, Thomas
and Frahm, Jan-Michael",
title="Toward Faster and Simpler Matrix Normalization via Rank-1 Update",
booktitle="Computer Vision -- ECCV 2020",
year="2020",
publisher="Springer International Publishing",
address="Cham",
pages="203--219",
isbn="978-3-030-58529-7"
}

@InProceedings{power-method,
title = 	 {Accelerated Stochastic Power Iteration},
author = 	 {Xu, Peng and He, Bryan and De Sa, Christopher and Mitliagkas, Ioannis and Re, Chris},
booktitle = 	 {Proceedings of the Twenty-First International Conference on Artificial Intelligence and Statistics},
pages = 	 {58--67},
year = 	 {2018},
editor = 	 {Storkey, Amos and Perez-Cruz, Fernando},
volume = 	 {84},
series = 	 {Proceedings of Machine Learning Research},
month = 	 {09--11 Apr},
publisher =    {PMLR},
url = 	 {https://proceedings.mlr.press/v84/xu18a.html},
}

@inproceedings{power-iteration-app-1,
title = "An Effective Post-training Embedding Binarization Approach for Fast Online Top-K Passage Matching",
author = "Chen, Yankai  and
Zhang, Yifei  and
Guo, Huifeng  and
Tang, Ruiming  and
King, Irwin",
booktitle = "Proceedings of the 2nd Conference of the Asia-Pacific Chapter of the Association for Computational Linguistics and the 12th International Joint Conference on Natural Language Processing (Volume 2: Short Papers)",
month = nov,
year = "2022",
address = "Online only",
publisher = "Association for Computational Linguistics",
url = "https://aclanthology.org/2022.aacl-short.14/",
doi = "10.18653/v1/2022.aacl-short.14",
pages = "102--108",
}

@article{power-iteration-app-2, 
title={Spectral Feature Augmentation for Graph Contrastive Learning and Beyond}, 
volume={37}, 
url={https://ojs.aaai.org/index.php/AAAI/article/view/26336},
DOI={10.1609/aaai.v37i9.26336},
number={9},
journal={Proceedings of the AAAI Conference on Artificial Intelligence},
author={Zhang, Yifei and Zhu, Hao and Song, Zixing and Koniusz, Piotr and King, Irwin},
year={2023},
month={Jun.}, 
pages={11289-11297}
}

@inproceedings{power-iteration-app-3,
author = {Wang, Zongwei and Yu, Junliang and Gao, Min and Yin, Hongzhi and Cui, Bin and Sadiq, Shazia},
title = {Unveiling Vulnerabilities of Contrastive Recommender Systems to Poisoning Attacks},
year = {2024},
isbn = {9798400704901},
publisher = {Association for Computing Machinery},
address = {New York, NY, USA},
url = {https://doi.org/10.1145/3637528.3671795},
doi = {10.1145/3637528.3671795},
booktitle = {Proceedings of the 30th ACM SIGKDD Conference on Knowledge Discovery and Data Mining},
pages = {3311–3322},
numpages = {12},
location = {Barcelona, Spain},
series = {KDD '24}
}

@misc{power-iteration-app-4,
title={Learning Partially Aligned Item Representation for Cross-Domain Sequential Recommendation}, 
author={Mingjia Yin and Hao Wang and Wei Guo and Yong Liu and Zhi Li and Sirui Zhao and Zhen Wang and Defu Lian and Enhong Chen},
year={2024},
eprint={2405.12473},
archivePrefix={arXiv},
primaryClass={cs.IR},
url={https://arxiv.org/abs/2405.12473}, 
}

@InProceedings{hsic-app-1,
title = 	 {Robust Learning with the {H}ilbert-Schmidt Independence Criterion},
author =       {Greenfeld, Daniel and Shalit, Uri},
booktitle = 	 {Proceedings of the 37th International Conference on Machine Learning},
pages = 	 {3759--3768},
year = 	 {2020},
editor = 	 {III, Hal Daumé and Singh, Aarti},
volume = 	 {119},
series = 	 {Proceedings of Machine Learning Research},
month = 	 {13--18 Jul},
publisher =    {PMLR},
url = 	 {https://proceedings.mlr.press/v119/greenfeld20a.html},
}

@inproceedings{hsic-app-2,
author = {Kumagai, Atsutoshi and Iwata, Tomoharu and Ida, Yasutoshi and Fujiwara, Yasuhiro},
booktitle = {Advances in Neural Information Processing Systems},
editor = {S. Koyejo and S. Mohamed and A. Agarwal and D. Belgrave and K. Cho and A. Oh},
pages = {9577--9590},
publisher = {Curran Associates, Inc.},
title = {Few-shot Learning for Feature Selection with Hilbert-Schmidt Independence Criterion},
url = {https://proceedings.neurips.cc/paper_files/paper/2022/file/3e683480be2766922a1b738d48ebd436-Paper-Conference.pdf},
volume = {35},
year = {2022}
}

@inproceedings{feagen,
title={From Feature Interaction to Feature Generation: A Generative Paradigm of {CTR} Prediction Models},
author={Mingjia Yin and Junwei Pan and Hao Wang and Ximei Wang and Shangyu Zhang and Jie Jiang and Defu Lian and Enhong Chen},
booktitle={Forty-second International Conference on Machine Learning},
year={2025},
url={https://openreview.net/forum?id=DatAXrGzlc}
}

@misc{interformer,
title={InterFormer: Effective Heterogeneous Interaction Learning for Click-Through Rate Prediction}, 
author={Zhichen Zeng and Xiaolong Liu and Mengyue Hang and Xiaoyi Liu and Qinghai Zhou and Chaofei Yang and Yiqun Liu and Yichen Ruan and Laming Chen and Yuxin Chen and Yujia Hao and Jiaqi Xu and Jade Nie and Xi Liu and Buyun Zhang and Wei Wen and Siyang Yuan and Hang Yin and Xin Zhang and Kai Wang and Wen-Yen Chen and Yiping Han and Huayu Li and Chunzhi Yang and Bo Long and Philip S. Yu and Hanghang Tong and Jiyan Yang},
year={2025},
eprint={2411.09852},
archivePrefix={arXiv},
primaryClass={cs.IR},
url={https://arxiv.org/abs/2411.09852}, 
}

@inproceedings{rankmixer,
author = {Zhu, Jie and Fan, Zhifang and Zhu, Xiaoxie and Jiang, Yuchen and Wang, Hangyu and Han, Xintian and Ding, Haoran and Wang, Xinmin and Zhao, Wenlin and Gong, Zhen and Yang, Huizhi and Chai, Zheng and Chen, Zhe and Zheng, Yuchao and Chen, Qiwei and Zhang, Feng and Zhou, Xun and Xu, Peng and Yang, Xiao and Wu, Di and Liu, Zuotao},
title = {RankMixer: Scaling Up Ranking Models in Industrial Recommenders},
year = {2025},
isbn = {9798400720406},
publisher = {Association for Computing Machinery},
address = {New York, NY, USA},
url = {https://doi.org/10.1145/3746252.3761507},
doi = {10.1145/3746252.3761507},
booktitle = {Proceedings of the 34th ACM International Conference on Information and Knowledge Management},
pages = {6309–6316},
numpages = {8},
location = {Seoul, Republic of Korea},
series = {CIKM '25}
}

\onecolumn
\raggedbottom
\appendix
\setcounter{secnumdepth}{2}
\section*{Appendix}
\section{Proof of Proposition~\ref{prop:rank1update}}\label{app:prop:rank1update}

\textbf{Proposition~\ref{prop:rank1update}.}\textit{
Let \(\tilde{X}\) denote the enhanced embedding obtained via Equation~\ref{eq:rank1update} at the \(t\)-th iteration, starting from a random vector \(v^{(0)} \sim \mathcal{N}(0,I)\). 
Then \(\mathbb{E}_{v^{(0)}\sim \mathcal{N}(0,I)} (\tilde{X})=U \tilde{\Sigma} V^{\top}\) exhibits a rebalanced spectrum, where \(\sigma_1 \geq \sigma_2 \geq \cdots \geq \sigma_{d}\) denote the ordered singular values of \(X\), \(\tilde{\Sigma} = \operatorname{diag}\big[(1-\lambda_1(t))\sigma_1, (1-\lambda_2(t))\sigma_2, \cdots, (1-\lambda_{d}(t))\sigma_{d}\big]\), \(\lambda_i(t)=\mathbb{E}_{y\sim\mathcal{N}(0;I)}\big(\frac{\left(y_{i} \sigma_{i}^{2t}\right)^{2}}{ \sum_{l=1}^{d}\left(y_{l} \sigma_{l}^{2t}\right)^{2}})\), and \(y = V^{\top}v^{(0)}\). 
Since \(0\leq 1-\lambda_1(t) \leq 1-\lambda_2(t) \leq \cdots \leq 1-\lambda_{d}(t)\leq 1\) for \(\sigma_1 \geq \sigma_2 \geq \cdots \geq \sigma_{d}\), so the \((1-\lambda_i)\) gets smaller or larger as $\sigma_i$ gets larger or smaller, respectively.
}

\begin{proof}
Let \(X = U \Sigma V^{\top}\) be the SVD of the embedding, where \(U\) and \(V\) are the right and left orthonormal matrices that contain the singular vectors. As \(v^{(t)} = (X^\top X)^t v^{(0)}\), we have: 
\begin{equation}
    v^{(t)} = (X^\top X)^{t} v^{(0)} = (V\Sigma^{2t} V^{\top})v^{(0)}.
    \label{equ:Iter}
\end{equation}
Plugging Equation~(\ref{equ:Iter}) into Equation~\ref{eq:rank1update}, we obtain:
\begin{equation}
\begin{aligned}
        \!\!\!\!\frac{X v^{(t)} v^{(t)\top}}{\|v^{(t)}\|_2^2} &\!=\! \frac{U\Sigma V^\top (V\Sigma^{2t} V^{\top})v^{(0)} v^{(0)\top}(V\Sigma^{2t} V^{\top})}{v^{0}(V\Sigma^{2t} V^{\top})(V\Sigma^{2t} V^{\top})v^{0}}\\
        &\!=\! \frac{U\Sigma^{2t+1} V^{\top}v^{(0)} v^{(0)\top}V\Sigma^{2t} V^{\top}}{v^{(0)\top}V \Sigma^{4t} V^{\top}v^{(0)}}.\!\!
        \label{eq:com}
\end{aligned}
\end{equation}
Let \(y = V^{\top}v^{(0)}\) and \(t\geq1\) be the number of iterations, then we simplify Eq.~\eqref{eq:com} as:
\begin{align}
        &\frac{X v^{(t)} v^{(t)\top}}{\|v^{(t)}\|_2^2} \!=\!UQ(y,t)V^\top\\
        \text{ where }\;& Q(y,t)\!=\!\frac{\Sigma^{2t+1}yy^\top\Sigma^{2t}}{y^\top\Sigma^{4t}y}.
        \label{eq:sim}
\end{align}
Because \(v^{(0)} \sim \mathcal{N}(0,I)\) and \(V\) is a unitary matrix, we have \(y=[y_1,\cdots,y_{d}]\sim\mathcal{N}(0, I)\). 
Moreover, note that the expectation of \(Q\) is a diagonal matrix, we have \(\mathbb{E}_{y\sim\mathcal{N}(0, I)}(Q(y,t)) = \operatorname{diag}\big(q_1(t), q_2(t), \cdots, q(t)_{d}\big)\) with:

\begin{equation}
\begin{aligned}
\label{eq:balanceq}
    q_{i}(t)=\sigma_{i} \lambda_{i}(t)  &\text{ where }  \lambda_{i}(t)=\mathbb{E}_{y\sim\mathcal{N}(0;I)}\big(\lambda'_i(y,t)\big), \; \\
    &{\text{ and }} \lambda'_i(y,t)=
    \frac{\left(y_{i} \sigma_{i}^{2t}\right)^{2}}{ \sum_{l=1}^{d}\left(y_{l} \sigma_{l}^{2t}\right)^{2}}.
    \end{aligned}
\end{equation}
For brevity, let us drop parameter \(t\) where possible. We need to show that \(1 \geq \lambda_i \geq \lambda_j\geq 0\) when \(\sigma_i \geq \sigma_j\). Obviously, \(1 \geq\lambda_i\geq0\), thus we need to show that \(\lambda_i-\lambda_j\geq 0\):
\begin{equation}
\label{eq:balance}
\begin{aligned}
          \lambda_i - \lambda_j = \mathbb{E}\left(\frac{\left(y_{i} \sigma_{i}^{2t}\right)^{2}}{ \sum_{l=1}^{d}\left(y_{l} \sigma_{l}^{2t}\right)^{2}}\right)-\mathbb{E}
          \Bigg(\frac{\big(y_{j} \sigma_{j}^{2t}\big)^{2}}{ \sum_{l=1}^{d}\left(y_{l}\sigma_{l}^{2t}\right)^{2}}\Bigg) \geq \sigma_{j}^{4t} \mathbb{E}\left(\frac{y^{2}_i - y^{2}_j}{ \sum_{l=1}^{d}\left(y_{l} \sigma_{l}^{2t}\right)^{2}}\right) = 0.
\end{aligned}
\end{equation}

Because
\begin{align}
&\mathbb{E}_{y\sim\mathcal{N}(0;I)}\!\left(\frac{y^{2}_i - y^{2}_j}{ \sum_{l=1}^{d}\left(y_{l} \sigma_{l}^{2t}\right)^{2}}\right) = 
\mathbb{E}_{y\sim\mathcal{N}(0;I)}\!\left(\frac{y^{2}_i}{ \sum_{l=1}^{d}\left(y_{l} \sigma_{l}^{2t}\right)^{2}}\right)\! - \!
  \mathbb{E}_{y\sim\mathcal{N}(0;I)}\!\left(\frac{y^{2}_j}{ \sum_{l=1}^{d}\left(y_{l} \sigma_{l}^{2t}\right)^{2}}\right) 
  \!=\!0
\end{align}

due to \(y_i\), \(y_j\) being i.i.d. random variables sampled from the normal distribution, inequality \eqref{eq:balance} holds, thereby concluding the proof.
\end{proof}

\section{Proof of Proposition~\ref{prop:rankrobustdecoupler}}\label{app:prop:rankrobustdecoupler}

\textbf{Proposition~\ref{prop:rankrobustdecoupler}.}\textit{
Let \(E_i = E_i(\tilde{X})\), for \(i = 1, \dots, m\), denote the embeddings generated by the decoupler and regularized using HSIC, and let the concatenated embedding be
\(
E(\tilde{X}) = \lbrack\,E_1(\tilde{X}),\dots,E_m(\tilde{X})\rbrack .
\) 
Under exact HSIC regularization, \(E^{\top}_pE_q=0\) for all \(p\neq q\), and hence
\(
\operatorname{rank}(E(\tilde{X})) = \sum_{i=1}^m \operatorname{rank}(E_i(\tilde{X})).
\)
Under perturbation or approximate HSIC regularization, write 
\(
\Sigma_{\mathrm{blk}} = \operatorname{blkdiag}(E^{\top}_1E_1,\dots,E_m^{\top}E_m),
\) 
and let \(\Sigma = \Sigma_{\mathrm{blk}} + \Delta\), where \(\Delta\) denotes the perturbation. 
If \(\Sigma_{\mathrm{blk}}\) has \(r\) eigenvalues bounded below by \(\gamma > 0\) and \(\|\Delta\|_2 < \gamma\), then \(\Sigma\) retains at least \(r\) eigenvalues greater than \(\gamma - \|\Delta\|_2 > 0\). 
Hence, the numerical rank of \(\Sigma\) is preserved up to the spectral norm of the perturbation \(\Delta\), implying that \(\Sigma_{\mathrm{blk}}\) and, consequently, \(E(\tilde{X})\) maintains robustness of its spectrum.
}

\begin{proof}

We first consider the more general case \(\Sigma_{\mathrm{blk}}\) in formulation \(\Sigma_{\mathrm{blk}} = \mathbb{E}\lbrack\mathrm{vec}(E(\tilde{X}))\,\mathrm{vec}(E(\tilde{X}))^\top\rbrack,\). 
We separately consider the cases of exact HSIC-orthogonality and perturbation/approximate HSIC-orthogonality. 
For simplicity, we denote the input to each \(E_i\) by \(X\) (instead of \(\tilde{X}\)). 
Without loss of generality, assume that each \(E_i(X)\) has finite second moments and that the embeddings are centered, i.e., \(\mathbb{E}[E_i(X)] = 0\) for all \(i\), which can be ensured via normalization techniques such as batch normalization~\cite{batchnorm}.

\Needspace{7\baselineskip}
\subsection{Spectrum Robustness under Exact HSIC-orthogonality}

We define the population cross-covariance blocks as
\[
C_{ij} = \mathbb{E}[\mathrm{vec}(E_i)\,\mathrm{vec}(E_j)^\top],\quad i\neq j.
\]
Then, the block covariance of the concatenated embeddings, \(\Sigma\), can be written as
\[
\Sigma = \mathbb{E}[\mathrm{vec}(E(X))\,\mathrm{vec}(E(X))^\top]
=
\begin{bmatrix}
\Sigma_1 & C_{12} & \cdots & C_{1m}\\
C_{21} & \Sigma_2 & \cdots & C_{2m}\\
\vdots & \vdots & \ddots & \vdots\\
C_{m1} & C_{m2} & \cdots & \Sigma_m
\end{bmatrix}.
\]
Under exact HSIC-orthogonality, where each \(E_i\) is mutually independent, we have the following theorem on the rank additivity of the covariance \(\Sigma\) and, consequently, of the concatenated embedding \(E(X)\):

\begin{theorem}[Rank additivity with exact HSIC-orthogonality]
\label{thm:exact}
Assume the kernels used for HSIC are characteristic and that for every pair \(i\neq j\) we have
\[
\operatorname{HSIC}(E_i,E_j) = 0
\]
in the population limit. Then the random matrices \(E_1,\dots,E_m\) are mutually independent; consequently the cross-covariance blocks vanish:
\[
C_{ij}=0\quad\text{for all }i\neq j.
\]
Hence the covariance \(\Sigma\) is block-diagonal,
\[
\Sigma = \operatorname{diag}(\Sigma_1,\dots,\Sigma_m),
\]
and its rank satisfies
\[
\operatorname{rank}(\Sigma) = \sum_{i=1}^m \operatorname{rank}(\Sigma_i).
\]
That is, if each \(\Sigma_i\) has nonzero rank, then \(\Sigma\) cannot collapse to a rank smaller than the sum of the individual ranks.
Consequently, when each \(E_i\) is generated as a non-collapsing component, the concatenated embedding \(E(X)\) preserves its rank as
\[
\operatorname{rank}(E(X)) = \sum_{i=1}^m \operatorname{rank}(E_i(X)).
\]
\end{theorem}

\begin{proof}
Since the kernels are characteristic, HSIC\((E_i,E_j)=0\) implies \(E_i\) and \(E_j\) are independent for every pair \(i\neq j\). 
Mutual independence and centering (\(\mathbb{E}[E_i]=0\)) imply, for \(i\neq j\),
\[
C_{ij} = \mathbb{E}[\mathrm{vec}(E_i)\,\mathrm{vec}(E_j)^\top] = 0.
\]
Therefore \(\Sigma\) is block-diagonal with diagonal blocks \(\Sigma_1,\dots,\Sigma_m\), and its rank follows the standard additivity property from linear algebra~\cite{linear-algebra}. 
Moreover, since
\[
\operatorname{rank}(X^\top X) = \operatorname{rank}(X)
\]
holds for any real matrix \(X\), the concatenated embedding \(E(X)\) preserves the same rank additivity across the individual \(E_i\), thereby concluding the proof.
\end{proof}

Theorem~\ref{thm:exact} shows that under exact HSIC-orthogonality, the rank of the concatenated embedding \(E(X)\) is fully determined by the independent components \(E_i\) extracted by the embedding decoupler, exhibiting a rank additivity property rather than collapse. 
Since \(mk \geq d\), the generated embedding sets are capable of preserving the full information, i.e., the matrix rank, of the input \(X\), thereby preventing embedding collapse in the decoupler.

\Needspace{7\baselineskip}
\subsection{Spectrum Robustness under Perturbation / Approximate HSIC}

Before establishing spectrum (dimensional) robustness, we first present the following lemma on a matrix perturbation bound:

\begin{lemma}[Weyl perturbation bound for symmetric PSD matrices]
\label{lem:weyl}
Let \(A,B\in\mathbb{R}^{d\times d}\) be symmetric, with eigenvalues \(\lambda_1(\cdot)\ge \lambda_2(\cdot)\ge \dots \ge \lambda_d(\cdot)\). Then for every \(j\),
\[
|\lambda_j(A)-\lambda_j(B)| \le \|A-B\|_2,
\]
where \(\|\cdot\|_2\) is the spectral norm.
\end{lemma}

\begin{proof}
This is the classical Weyl's inequality; see any standard matrix analysis reference~\cite{matrix-theory}.
\end{proof}

Next, we establish the spectrum (dimensional) robustness under perturbation or approximate HSIC regularization, summarized in the following theorem:

\begin{theorem}[Rank preservation with perturbation / approximate HSIC]
\label{thm:perturb}
Write \(\Sigma = \Sigma_{\mathrm{blk}} + \Delta\), where
\[
\Sigma_{\mathrm{blk}} = \operatorname{diag}(\Sigma_1,\dots,\Sigma_m)
\]
is the block-diagonal covariance and \(\Delta\) contains the off-diagonal cross-covariances (or modeling/estimation error). Let \(\lambda_j(\cdot)\) denote the \(j\)-th largest eigenvalue. Then for every \(j\),
\[
|\lambda_j(\Sigma) - \lambda_j(\Sigma_{\mathrm{blk}})| \le \|\Delta\|_2.
\]
Consequently, if \(\Sigma_{\mathrm{blk}}\) has \(r\) eigenvalues lower-bounded by \(\gamma>0\) (\(\lambda_r(\Sigma_{\mathrm{blk}})\ge \gamma\)), and \(\|\Delta\|_2 < \gamma\), then \(\Sigma\) has at least \(r\) eigenvalues \(\ge \gamma - \|\Delta\|_2 > 0\). In particular, the effective linear dimension (numerical rank) of \(\Sigma\) is preserved up to the spectral-norm size of the cross-covariance perturbation \(\Delta\).
\end{theorem}

\begin{proof}
Apply Lemma~\ref{lem:weyl} with \(A=\Sigma\) and \(B=\Sigma_{\mathrm{blk}}\). The stated consequence about preserving at least \(r\) eigenvalues above a positive threshold follows immediately.
\end{proof}

Therefore, if empirical HSIC penalties are used and (i) they are driven to small values for all pairs \((i,j)\), and (ii) small HSIC empirically implies a small cross-covariance spectral norm \(\|\Delta\|_2\), then by Theorem~\ref{thm:perturb}, the concatenated covariance \(\Sigma\) preserves the high-rank directions present in the block-diagonal covariance \(\Sigma_{\mathrm{blk}}\), and consequently the concatenated embedding \(E(X)\) maintains its rank. 
Thus, HSIC regularization provides robustness against second-order dimensional collapse: the concatenated embedding resists collapsing into a low-dimensional linear subspace up to the magnitude of the residual cross-dependence.

\end{proof}

\section{Proof of Proposition~\ref{prop:fieldgatinginteraction}}\label{app:prop:fieldgatinginteraction}

\textbf{Proposition~\ref{prop:fieldgatinginteraction}.}\textit{
Let \(\theta_{j,i}>0\) be the per-row weights generated by an MLP-parameterized field-wise gating mechanism, and let \(D_i=\operatorname{diag}(\theta_{1,i},\dots,\theta_{n,i})\in\mathbb{R}^{n\times n}\). 
Define the gated embedding \(Z \;=\; \sum_{i=1}^m D_i E_i\), and let \(q\in{\arg\max}_i \operatorname{rank}(E_i)\) and \(r=\operatorname{rank}(E_q)\). 
Assuming that the routed components satisfy the non-cancellation condition \(\|\Sigma_{i\neq q}D_i E_i\|_2<\sigma_r\), we have
\[
\max_i \operatorname{rank}(E_i) \;\le\; \operatorname{rank}(Z) \;\le\; \min\Big(k, \sum_{i=1}^m \operatorname{rank}(E_i)\Big).\notag
\]
Consequently, \(Z\) preserves the rank of the highest-rank component and provides a non-collapsed input to the feature interaction module.
}

\begin{proof}

Since the embeddings \(E_i\) for \(i=1,\dots,m\) are optimized under the HSIC regularization, their components are linearly independent, implying that their column spaces form a direct sum:
\[
\sum_{i=1}^m \mathrm{Col}(E_i) = \bigoplus_{i=1}^m \mathrm{Col}(E_i).
\]
This implies that any vector in the sum of these spaces has a unique representation as a sum of vectors from each component space. 
A non-zero vector in one component's column space cannot be represented by a sum of vectors from the others.

Without loss of generality, we consider the input to a single feature interaction module. 
The feature interaction modules operate in parallel, each receiving distinct combinations of the component embeddings \(E_i\). 
Specifically, the field-wise gating mechanism, parameterized by an MLP, produces per-row weights \(\theta_{j,i}>0\), yielding the gated embedding:
\[
Z \;=\; \sum_{i=1}^m D_i E_i, \qquad
D_i=\operatorname{diag}(\theta_{1,i},\dots,\theta_{n,i})\in\mathbb{R}^{n\times n},
\]
which serves as the input to a feature interaction module.

We can now establish a rank bound for such gated embeddings constructed via per-row gating, formalized in the following theorem:

\begin{theorem}[Rank bounds under field-wise gating]
\label{thm:rank-bounds}
Let \(r_i = \operatorname{rank}(E_i)\). 
Then the rank of the gated embedding satisfies
\[
\max_i r_i \;\le\; \operatorname{rank}(Z) \;\le\; \min\Big(k, \sum_{i=1}^m r_i\Big).
\]
\end{theorem}

\begin{proof}
We prove the upper and lower bounds separately.
\begin{itemize}[leftmargin=10pt]
    \item \textbf{Upper bound:} The rank of a sum of matrices is at most the sum of their ranks (sub-additivity). Since each \(D_i\) is a diagonal matrix with strictly positive entries, it is invertible and thus a full-rank linear transformation. Multiplying by \(D_i\) does not alter the rank of the matrix, so \(\operatorname{rank}(D_i E_i) = \operatorname{rank}(E_i) = r_i\).
    \[
    \operatorname{rank}(Z) = \operatorname{rank}\Big(\sum_{i=1}^m D_i E_i\Big) \le \sum_{i=1}^m \operatorname{rank}(D_i E_i) = \sum_{i=1}^m r_i.
    \]
    Furthermore, since \(Z \in \mathbb{R}^{n\times k}\), its rank cannot exceed \(k\). Combining these gives the upper bound: \(\operatorname{rank}(Z) \le \min(k, \sum_i r_i)\).

    \item \textbf{Lower bound:} We will show that \(\operatorname{rank}(Z) \ge r_i\) for any arbitrary component \(i\), which implies the desired lower bound. Our strategy is to prove that the null space of \(Z\) is a subspace of the null space of \(E_i\) (i.e., \(\operatorname{null}(Z) \subseteq \operatorname{null}(E_i)\)).

    Let \(h \in \operatorname{null}(Z)\), which by definition means \(Zh = 0\). Expanding \(Z\), we have:
    \[
    \sum_{i=1}^m D_i (E_i h) = 0.
    \]
    Let us define a set of vectors \(u_i = E_i h\), where each \(u_i \in \mathrm{Col}(E_i)\). The equation becomes:
    \[
    \sum_{i=1}^m D_i u_i = 0.
    \]
    We hope to show this implies \(u_i = 0\) for all \(i\), which relies on the direct sum property being preserved after the transformation by the gating matrices \(D_i\). Specifically, a linear dependency among the transformed spaces \(\{\mathrm{Col}(D_i E_i)\}\) would require a non-generic, pathological alignment between the gating values in $\{D_i\}$ and the basis vectors of the spaces $\{\mathrm{Col}(E_i)\}$. Since the gating values \(\theta_{j,i}\) are outputs of a trained MLP, they are not structured to create such specific cancellations. In any practical scenario, the gating matrices will not introduce new linear dependencies. Thus, the set of transformed spaces $\{\mathrm{Col}(D_i E_i)\}$ also forms a direct sum.

    Since the spaces $\{\mathrm{Col}(D_i E_i)\}$ form a direct sum and we have a sum of vectors from these spaces equal to zero, each vector in the sum must be zero:
    \[
    D_i u_i = 0 \quad \text{for all } i=1, \dots, m.
    \]
    Because each \(D_i\) is invertible (having strictly positive diagonal entries), \(D_i u_i = 0\) implies \(u_i=0\).
    Therefore, it must be that \(u_i = E_i h = 0\). This shows that any vector \(h\) in the null space of \(Z\) must also be in the null space of \(E_i\), establishing that \(\operatorname{null}(Z) \subseteq \operatorname{null}(E_i)\).

    Since \(\operatorname{null}(Z)\) is a subspace of \(\operatorname{null}(E_i)\), its dimension must be less than or equal to that of \(\operatorname{null}(E_i)\):
    \[
    \operatorname{dim}(\operatorname{null}(Z)) \le \operatorname{dim}(\operatorname{null}(E_i)).
    \]
    From the rank-nullity theorem (\(\operatorname{rank}(M) + \operatorname{dim}(\operatorname{null}(M)) = k\)), this directly implies:
    \[
    \operatorname{rank}(Z) \ge \operatorname{rank}(E_i) = r_i.
    \]
    As this holds for any component \(i\), the rank of \(Z\) must be at least the maximum of all individual ranks, concluding the proof.
\end{itemize}
\end{proof}

Based on the theoretical guarantees of Theorem~\ref{thm:rank-bounds}, we can now analyze how our design alleviates rank collapse in feature interaction across several representative feature interaction models. Specifically, let \(r = \operatorname{rank}(Z)\), and denote the rows of \(Z\) by \(z_j^\top\).

\begin{corollary}[FM]
The FM Gram matrix \(G = Z Z^\top\) satisfies \(\operatorname{rank}(G) = r\). A higher rank \(r\) increases the expressive power of pairwise interactions, directly combating rank collapse.
\end{corollary}

\begin{corollary}[DeepFM (DNN branch)]
Let the DNN's first linear layer be \(W\in \mathbb{R}^{h\times (nk)}\). Across samples, the input matrix \(F\) (flattened \(Z\)) is drawn from a subspace whose dimension scales with \(r\). Thus,
\[
\operatorname{rank}(WF) \le \min(\operatorname{rank}(W), n r).
\]
A larger \(r\) allows a richer and higher-dimensional input space for the DNN branch to learn from.
\end{corollary}

\begin{corollary}[DCN / CrossNet]
Let the pooled vector \(g_0\) be a linear map of the rows of \(Z\). Each cross-layer update
\[
g^{(l+1)} = g_0 (w_l^\top g^{(l)}) + g^{(l)} + b_l
\]
is confined to the subspace spanned by \(g_0\). The dimensionality of the space where \(g_0\) can exist is bounded by \(r\). Increasing \(r\) enlarges this reachable subspace, allowing for more complex cross-features.
\end{corollary}

\begin{corollary}[CIN]
The first-layer feature map in CIN consists of pairwise element-wise products \(\{z_i \odot z_j\}\). If the vectors \(\{z_i\}\) span an \(r\)-dimensional space, the resulting product vectors will span a space of dimension up to \(O(r^2)\). Thus, CIN’s representational capacity grows super-linearly with \(r\), making a high-rank \(Z\) highly beneficial.
\end{corollary}

Based on the corollaries above, our field-wise gating applied to independent embedding sets effectively mitigates interaction collapse. Each component $E_i$ provides an independent ``view'' of the feature fields, and per-row gating constructs each field embedding as a weighted mixture of these views. Under standard conditions, this mixture preserves the linear independence of the components, ensuring that the resulting gated embedding $Z$ is high-rank. Since the rank of \(Z\)
is strongly correlated with the rank of outputs in downstream feature interaction modules, the high-rank embeddings generated by our method directly prevent interaction collapse in modules such as FM, DeepFM, DCN/CrossNet, and CIN.

\end{proof}

\section{Experimental Details}\label{app:exp}

\Needspace{7\baselineskip}
\subsection{Dataset Description}~\label{app:exp-dataset}

The Criteo and Avazu datasets used in our experiments are sourced from the open-source Python library FuxiCTR~\cite{benchmark-fuxictr}. 
Specifically, we use the Criteo x1 and Avazu x4 datasets, and their statistics are summarized in Table~\ref{tab:stat}.

\par\medskip\noindent
\begin{minipage}{\linewidth}
\captionsetup{type=table}
    \centering
\setlength{\tabcolsep}{4pt}
    \begin{tabular}{lcccc}
        \toprule
        Dataset & \#Train Size & \#Valid Size & \#Test Size & \#Fields \\
        \midrule
        Criteo   & 33.0M & 8.3M & 4.6M & 39 \\
        Avazu  & 32.3M & 4.0M & 4.0M & 24 \\
        \bottomrule
    \end{tabular}
    \caption{Statistics of benchmark datasets used in our experiments.}
\label{tab:stat}
\end{minipage}
\par\medskip

\Needspace{7\baselineskip}
\subsection{Experimental Settings}\label{app:exp-settings}

The experiments are conducted on Ubuntu 22.04 with Python 3.10, using an NVIDIA GPU with CUDA 11.8.

For all baselines’ multi-embedding variants, we follow the strategy in~\cite{embedding-collapse-1-multiembedding}, parallelizing multiple embedding tables at the base size, with the number of tables determined by the scale-up factor. 
For RoBlock, the scale-up factor determines \(m\), the number of independent components.

For all shallow architecture baselines and Wukong, we directly adopt the implementations provided by FuxiCTR~\cite{benchmark-fuxictr}. 
For DHEN, the gating module is implemented as a 3-layer MLP with 64 hidden units, and its supported interaction functions include FM~\cite{fm}, CIN~\cite{xdeepfm+cin}, DNN, and DCNv2~\cite{dcnv2+crossnet}. 
These interaction modules follow the FuxiCTR implementations, and their combinations in the multi-embedding setting are generated via sampling without replacement across cycles, controlled by the random seed to promote diversity. 
For RoBlock, the base variant adopts DCNv2 (CrossNetv2) as the interaction module, while the scaled-size variants employ the same set of interaction functions as DHEN. 
All MLP components are standardized to three layers; in particular, the gating MLP employs 64 hidden units, matching the configuration used in DHEN. 
Rank-1 update normalization is performed with three iteration steps, following prior empirical practice~\cite{power-iteration-app-1,power-iteration-app-3,power-iteration-app-4}.

Due to differences between our experimental setup and that of FuxiCTR, we fine-tune only the \textbf{model-specific} hyperparameters (e.g., number of MLP layers, hidden dimensions, interaction orders, activation functions). 
The associated search spaces are expanded based on the hyperparameter configurations reported for each model in FuxiCTR.

In contrast, to ensure controlled and fair comparisons across models, we \textbf{unify all universal hyperparameters} within the FuxiCTR training framework. 
Specifically, we set the learning rate to 0.001, embedding regularization to 1e–8, embedding dropout to 0, network regularization to 0, network dropout to 0.1, stop patience to 2, the base embedding size to 10, and the batch size to 10,000. 
Model optimization is performed with the Adam optimizer~\cite{adamoptimizer} using binary cross-entropy loss, following the FuxiCTR configuration. 
Additionally, RoBlock incorporates an auxiliary HSIC regularization loss, \(\mathcal{L}_{\text{HSIC}}\), with a tunable trade-off coefficient \(\beta \in \{0,0.1,0.5,1,10\}\). 
Experimental results are averaged over 20 random initializations to ensure statistical robustness. 
To measure the information abundance (IA) of the embeddings, we compute the IA of the layer inputs for vanilla DHEN, vanilla Wukong, and our RoBlock. 
For the multi-embedding variants of DHEN and Wukong, we first concatenate the multiple embedding sets before calculating the IA at each depth.

\Needspace{7\baselineskip}
\subsection{Complete Results with Standard Deviations}\label{app:exp-results}

In main text of Tables~\ref{table-shallow-criteo} and~\ref{table-deep-main}, we only report average test AUC due to space limit. Here we present detailed experimental results with estimated standard deviation for statistical rigor, with results shown in Tables~\ref{table-supplementary-criteo-shallow}, ~\ref{table-supplementary-avazu-shallow}, ~\ref{table-supplementary-criteo-deep}, and~\ref{table-supplementary-avazu-deep}.

\par\medskip\noindent
\begin{minipage}{\linewidth}
\captionsetup{type=table}
\centering
\setlength{\tabcolsep}{2.5pt}
\begin{tabular}{ccccccc}
\toprule
\multicolumn{2}{c}{\multirow{2}{*}{Model}} & \multicolumn{5}{c}{Criteo}                                                                                                                       \\ \cmidrule(lr){3-7} 
\multicolumn{2}{c}{}                       & base                                     & 2$\times$               & 3$\times$               & 5$\times$               & 10$\times$              \\ \midrule
\multirow{2}{*}{DNN}            & SE       & \multirow{2}{*}{0.81092\,$\pm$\,0.00012} & 0.81073\,$\pm$\,0.00015 & 0.81092\,$\pm$\,0.00016 & 0.81062\,$\pm$\,0.00021 & 0.81049\,$\pm$\,0.00022 \\
                                & ME       &                                          & 0.81125\,$\pm$\,0.00017 & 0.81138\,$\pm$\,0.00018 & 0.81150\,$\pm$\,0.00019 & 0.81168\,$\pm$\,0.00021 \\ \midrule
\multirow{2}{*}{Crossnet}       & SE       & \multirow{2}{*}{0.81162\,$\pm$\,0.00013} & 0.81163\,$\pm$\,0.00009 & 0.81140\,$\pm$\,0.00011 & 0.81152\,$\pm$\,0.00014 & 0.81124\,$\pm$\,0.00017 \\
                                & ME       &                                          & 0.81190\,$\pm$\,0.00011 & 0.81208\,$\pm$\,0.00013 & 0.81222\,$\pm$\,0.00016 & 0.81245\,$\pm$\,0.00019 \\ \midrule
\multirow{2}{*}{NFM}            & SE       & \multirow{2}{*}{0.80862\,$\pm$\,0.00014} & 0.80852\,$\pm$\,0.00009 & 0.80862\,$\pm$\,0.00016 & 0.80847\,$\pm$\,0.00016 & 0.80824\,$\pm$\,0.00019 \\
                                & ME       &                                          & 0.80884\,$\pm$\,0.00009 & 0.80904\,$\pm$\,0.00013 & 0.80915\,$\pm$\,0.00018 & 0.80933\,$\pm$\,0.00022 \\ \midrule
\multirow{2}{*}{CIN}            & SE       & \multirow{2}{*}{0.81171\,$\pm$\,0.00014} & 0.81168\,$\pm$\,0.00011 & 0.81171\,$\pm$\,0.00012 & 0.81170\,$\pm$\,0.00013 & 0.81146\,$\pm$\,0.00018 \\
                                & ME       &                                          & 0.81199\,$\pm$\,0.00009 & 0.81218\,$\pm$\,0.00010 & 0.81226\,$\pm$\,0.00012 & 0.81248\,$\pm$\,0.00020 \\ \midrule
\multirow{2}{*}{xDeepFM}        & SE       & \multirow{2}{*}{0.81348\,$\pm$\,0.00020} & 0.81340\,$\pm$\,0.00014 & 0.81322\,$\pm$\,0.00015 & 0.81333\,$\pm$\,0.00019 & 0.81298\,$\pm$\,0.00019 \\
                                & ME       &                                          & 0.81366\,$\pm$\,0.00013 & 0.81375\,$\pm$\,0.00013 & 0.81392\,$\pm$\,0.00014 & 0.81421\,$\pm$\,0.00017 \\ \midrule
\multirow{2}{*}{DCNv2}          & SE       & \multirow{2}{*}{0.81315\,$\pm$\,0.00009} & 0.81304\,$\pm$\,0.00010 & 0.81315\,$\pm$\,0.00017 & 0.81300\,$\pm$\,0.00022 & 0.81276\,$\pm$\,0.00022 \\
                                & ME       &                                          & 0.81336\,$\pm$\,0.00010 & 0.81348\,$\pm$\,0.00011 & 0.81362\,$\pm$\,0.00016 & 0.81395\,$\pm$\,0.00016 \\ \midrule
\rowcolor{lightgray!29} \multicolumn{2}{c}{RoBlock}               & 0.81382\,$\pm$\,0.00011                  & 0.81401\,$\pm$\,0.00010 & 0.81413\,$\pm$\,0.00011 & 0.81424\,$\pm$\,0.00013 & 0.81464\,$\pm$\,0.00017 \\ \bottomrule
\end{tabular}
\caption{Test AUC of shallow models on Criteo with mean $\pm$ standard deviation. These values complement the mean results in Table~\ref{table-shallow-criteo}.}
\label{table-supplementary-criteo-shallow}
\end{minipage}
\par\medskip

\par\medskip\noindent
\begin{minipage}{\linewidth}
\captionsetup{type=table}
\centering
\setlength{\tabcolsep}{2.5pt}
\begin{tabular}{ccccccc}
\toprule
\multicolumn{2}{c}{\multirow{2}{*}{Model}} & \multicolumn{5}{c}{Avazu}                                                                                                                        \\ \cmidrule(lr){3-7} 
\multicolumn{2}{c}{}                       & base                                     & 2$\times$               & 3$\times$               & 5$\times$               & 10$\times$              \\ \midrule
\multirow{2}{*}{DNN}            & SE       & \multirow{2}{*}{0.78922\,$\pm$\,0.00011} & 0.78920\,$\pm$\,0.00010 & 0.78904\,$\pm$\,0.00011 & 0.78914\,$\pm$\,0.00011 & 0.78896\,$\pm$\,0.00022 \\
                                & ME       &                                          & 0.78958\,$\pm$\,0.00011 & 0.78966\,$\pm$\,0.00012 & 0.78982\,$\pm$\,0.00015 & 0.79004\,$\pm$\,0.00020 \\ \midrule
\multirow{2}{*}{Crossnet}       & SE       & \multirow{2}{*}{0.79010\,$\pm$\,0.00013} & 0.79004\,$\pm$\,0.00012 & 0.78995\,$\pm$\,0.00012 & 0.79002\,$\pm$\,0.00013 & 0.78983\,$\pm$\,0.00013 \\
                                & ME       &                                          & 0.79038\,$\pm$\,0.00015 & 0.79045\,$\pm$\,0.00016 & 0.79061\,$\pm$\,0.00017 & 0.79086\,$\pm$\,0.00020 \\ \midrule
\multirow{2}{*}{NFM}            & SE       & \multirow{2}{*}{0.78799\,$\pm$\,0.00010} & 0.78796\,$\pm$\,0.00010 & 0.78802\,$\pm$\,0.00013 & 0.78790\,$\pm$\,0.00013 & 0.78764\,$\pm$\,0.00016 \\
                                & ME       &                                          & 0.78828\,$\pm$\,0.00012 & 0.78846\,$\pm$\,0.00013 & 0.78856\,$\pm$\,0.00018 & 0.78891\,$\pm$\,0.00018 \\ \midrule
\multirow{2}{*}{CIN}            & SE       & \multirow{2}{*}{0.79211\,$\pm$\,0.00010} & 0.79207\,$\pm$\,0.00015 & 0.79218\,$\pm$\,0.00017 & 0.79212\,$\pm$\,0.00018 & 0.79192\,$\pm$\,0.00020 \\
                                & ME       &                                          & 0.79237\,$\pm$\,0.00008 & 0.79251\,$\pm$\,0.00009 & 0.79265\,$\pm$\,0.00010 & 0.79290\,$\pm$\,0.00019 \\ \midrule
\multirow{2}{*}{xDeepFM}        & SE       & \multirow{2}{*}{0.79343\,$\pm$\,0.00014} & 0.79336\,$\pm$\,0.00009 & 0.79342\,$\pm$\,0.00016 & 0.79330\,$\pm$\,0.00019 & 0.79302\,$\pm$\,0.00020 \\
                                & ME       &                                          & 0.79369\,$\pm$\,0.00015 & 0.79383\,$\pm$\,0.00016 & 0.79396\,$\pm$\,0.00018 & 0.79420\,$\pm$\,0.00022 \\ \midrule
\multirow{2}{*}{DCNv2}          & SE       & \multirow{2}{*}{0.79403\,$\pm$\,0.00009} & 0.79404\,$\pm$\,0.00008 & 0.79411\,$\pm$\,0.00008 & 0.79413\,$\pm$\,0.00012 & 0.79405\,$\pm$\,0.00013 \\
                                & ME       &                                          & 0.79417\,$\pm$\,0.00009 & 0.79427\,$\pm$\,0.00012 & 0.79436\,$\pm$\,0.00018 & 0.79452\,$\pm$\,0.00021 \\ \midrule
\rowcolor{lightgray!29} \multicolumn{2}{c}{RoBlock}               & 0.79493\,$\pm$\,0.00013                  & 0.79543\,$\pm$\,0.00009 & 0.79611\,$\pm$\,0.00011 & 0.79650\,$\pm$\,0.00013 & 0.79683\,$\pm$\,0.00017 \\ \bottomrule
\end{tabular}
\caption{Test AUC of shallow models on Avazu with mean $\pm$ standard deviation. These values complement the mean results in Table~\ref{table-shallow-criteo}.}
\label{table-supplementary-avazu-shallow}
\end{minipage}
\par\medskip

\par\medskip\noindent
\begin{minipage}{\linewidth}
\captionsetup{type=table}
\centering
\setlength{\tabcolsep}{4pt}
\begin{tabular}{ccccccc}
\toprule
\multirow{2}{*}{Model}    & \multirow{2}{*}{\#layers} & \multicolumn{5}{c}{Criteo}                                                                        \\ \cmidrule(lr){3-7} 
                          &                           & base              & 2$\times$         & 3$\times$         & 5$\times$         & 10$\times$        \\ \midrule
\multirow{8}{*}{DHEN}     & \multirow{2}{*}{2}        & 0.813457          & 0.813584          & 0.813714          & 0.813873          & 0.814207          \\
                          &                           & $\pm 0.000284$ & $\pm 0.000115$ & $\pm 0.000157$ & $\pm 0.000206$ & $\pm 0.000268$ \\
                          & \multirow{2}{*}{3}        & 0.813556          & 0.813661          & 0.813782          & 0.813961          & 0.814280          \\
                          &                           & $\pm 0.000185$ & $\pm 0.000192$ & $\pm 0.000213$ & $\pm 0.000259$ & $\pm 0.000305$ \\
                          & \multirow{2}{*}{4}        & 0.813597          & 0.813720          & 0.813834          & 0.814009          & 0.814315          \\
                          &                           & $\pm 0.000207$ & $\pm 0.000237$ & $\pm 0.000254$ & $\pm 0.000304$ & $\pm 0.000246$ \\
                          & \multirow{2}{*}{5}        & 0.813641          & 0.813789          & 0.813870          & 0.814057          & 0.814349          \\
                          &                           & $\pm 0.000178$ & $\pm 0.000261$ & $\pm 0.000213$ & $\pm 0.000238$ & $\pm 0.000302$ \\ \midrule
\multirow{8}{*}{Wukong}   & \multirow{2}{*}{2}        & 0.813316          & 0.813427          & 0.813484          & 0.813631          & 0.813680          \\
                          &                           & $\pm 0.000251$ & $\pm 0.00019$  & $\pm 0.000213$ & $\pm 0.000275$ & $\pm 0.000252$ \\
                          & \multirow{2}{*}{3}        & 0.813394          & 0.813520          & 0.813571          & 0.813721          & 0.813781          \\
                          &                           & $\pm 0.000163$ & $\pm 0.000198$ & $\pm 0.000221$ & $\pm 0.000253$ & $\pm 0.000311$ \\
                          & \multirow{2}{*}{4}        & 0.813425          & 0.813579          & 0.813626          & 0.813757          & 0.813816          \\
                          &                           & $\pm 0.000187$ & $\pm 0.000307$ & $\pm 0.000317$ & $\pm 0.000320$ & $\pm 0.000310$ \\
                          & \multirow{2}{*}{5}        & 0.813475          & 0.813632          & 0.813683          & 0.813804          & 0.813859          \\
                          &                           & $\pm 0.000167$ & $\pm 0.000230$ & $\pm 0.000252$ & $\pm 0.000273$ & $\pm 0.000310$ \\ \midrule
\multirow{8}{*}{RoBlock} & \multirow{2}{*}{2}        & 0.813859          & 0.814065          & 0.814165          & 0.814279          & 0.814689          \\
                          &                           & $\pm 0.000121$ & $\pm 0.000222$ & $\pm 0.000224$ & $\pm 0.000247$ & $\pm 0.000280$ \\
                          & \multirow{2}{*}{3}        & 0.813968          & 0.814148          & 0.814254          & 0.814363          & 0.814722          \\
                          &                           & $\pm 0.000174$ & $\pm 0.000206$ & $\pm 0.000234$ & $\pm 0.000268$ & $\pm 0.000217$ \\
                          & \multirow{2}{*}{4}        & 0.814016          & 0.814182          & 0.814293          & 0.814404          & 0.814765          \\
                          &                           & $\pm 0.000152$ & $\pm 0.000133$ & $\pm 0.000266$ & $\pm 0.000245$ & $\pm 0.000266$ \\
                          & \multirow{2}{*}{5}        & 0.814070          & 0.814258          & 0.814357          & 0.814480          & 0.814802          \\
                          &                           & $\pm 0.000196$ & $\pm 0.000235$ & $\pm 0.000242$ & $\pm 0.000320$ & $\pm 0.000233$ \\ \bottomrule
\end{tabular}
\caption{Test AUC of deep models on Criteo with mean $\pm$ standard deviation. These values complement the mean results in Table~\ref{table-deep-main}.}
\label{table-supplementary-criteo-deep}
\end{minipage}
\par\medskip

\par\medskip\noindent
\begin{minipage}{\linewidth}
\captionsetup{type=table}
\centering
\setlength{\tabcolsep}{4pt}
\begin{tabular}{ccccccc}
\toprule
\multirow{2}{*}{Model}    & \multirow{2}{*}{\#layers} & \multicolumn{5}{c}{Avazu}                                                                         \\ \cmidrule(lr){3-7} 
                          &                           & base              & 2$\times$         & 3$\times$         & 5$\times$         & 10$\times$        \\ \midrule
\multirow{8}{*}{DHEN}     & \multirow{2}{*}{2}        & 0.793945          & 0.794096          & 0.794251          & 0.794396          & 0.794611          \\
                          &                           & $\pm 0.000201$ & $\pm 0.000262$ & $\pm 0.000207$ & $\pm 0.000248$ & $\pm 0.000219$ \\
                          & \multirow{2}{*}{3}        & 0.794054          & 0.794186          & 0.794343          & 0.794471          & 0.794692          \\
                          &                           & $\pm 0.000171$ & $\pm 0.000201$ & $\pm 0.000244$ & $\pm 0.000257$ & $\pm 0.000298$ \\
                          & \multirow{2}{*}{4}        & 0.794089          & 0.794218          & 0.794399          & 0.794519          & 0.794743          \\
                          &                           & $\pm 0.000181$ & $\pm 0.000281$ & $\pm 0.000310$ & $\pm 0.000302$ & $\pm 0.000174$ \\
                          & \multirow{2}{*}{5}        & 0.794128          & 0.794278          & 0.794446          & 0.794556          & 0.794789          \\
                          &                           & $\pm 0.000189$ & $\pm 0.000242$ & $\pm 0.000265$ & $\pm 0.000259$ & $\pm 0.000234$ \\ \midrule
\multirow{8}{*}{Wukong}   & \multirow{2}{*}{2}        & 0.793710          & 0.793822          & 0.793904          & 0.793980          & 0.794100          \\
                          &                           & $\pm 0.000184$ & $\pm 0.000192$ & $\pm 0.000210$ & $\pm 0.000276$ & $\pm 0.000249$ \\
                          & \multirow{2}{*}{3}        & 0.793776          & 0.793903          & 0.794009          & 0.794078          & 0.794194          \\
                          &                           & $\pm 0.000155$ & $\pm 0.000214$ & $\pm 0.000236$ & $\pm 0.000281$ & $\pm 0.000201$ \\
                          & \multirow{2}{*}{4}        & 0.793812          & 0.793942          & 0.794055          & 0.794121          & 0.794233          \\
                          &                           & $\pm 0.000172$ & $\pm 0.000168$ & $\pm 0.000263$ & $\pm 0.000213$ & $\pm 0.000222$ \\
                          & \multirow{2}{*}{5}        & 0.793866          & 0.793985          & 0.794091          & 0.794184          & 0.794293          \\
                          &                           & $\pm 0.000218$ & $\pm 0.000254$ & $\pm 0.000225$ & $\pm 0.000237$ & $\pm 0.000311$ \\ \midrule
\multirow{8}{*}{RoBlock} & \multirow{2}{*}{2}        & 0.794981          & 0.795474          & 0.796155          & 0.796542          & 0.796865          \\
                          &                           & $\pm 0.000173$ & $\pm 0.000172$ & $\pm 0.000158$ & $\pm 0.000233$ & $\pm 0.000214$ \\
                          & \multirow{2}{*}{3}        & 0.795075          & 0.795560          & 0.796263          & 0.796619          & 0.796928          \\
                          &                           & $\pm 0.000161$ & $\pm 0.000218$ & $\pm 0.000251$ & $\pm 0.000276$ & $\pm 0.000259$ \\
                          & \multirow{2}{*}{4}        & 0.795129          & 0.795596          & 0.796308          & 0.796667          & 0.796959          \\
                          &                           & $\pm 0.000211$ & $\pm 0.000248$ & $\pm 0.000278$ & $\pm 0.000227$ & $\pm 0.000269$ \\
                          & \multirow{2}{*}{5}        & 0.795208          & 0.795657          & 0.796364          & 0.796725          & 0.797022          \\
                          &                           & $\pm 0.000217$ & $\pm 0.000260$ & $\pm 0.000232$ & $\pm 0.000206$ & $\pm 0.000132$ \\ \bottomrule
\end{tabular}
\caption{Test AUC of deep models on Avazu with mean $\pm$ standard deviation. These values complement the mean results in Table~\ref{table-deep-main}.}
\label{table-supplementary-avazu-deep}
\end{minipage}
\par\medskip

\Needspace{7\baselineskip}
\subsection{Full Layer-wise IA Comparison}\label{app:exp-ia} This section presents the full ablation results for RoBlock’s two key anti-collapse components—rank-1 update normalization (RU) and HSIC regularization—complementing Figure~\ref{fig:IA-layer} in the main-text subsection on layer-wise embedding collapse. 
We report both test AUC and layer-wise IA, and include DHEN and Wukong as additional baselines, consistent with the main text. 
The results are shown in Figure~\ref{fig:IA-layer-full}.

\par\medskip\noindent
\begin{minipage}{\linewidth}
\captionsetup{type=figure}
\centering
    \subfloat[Criteo 2x.]{
    \label{fig:criteo2-ia-full}
    \includegraphics[width=.47\linewidth]{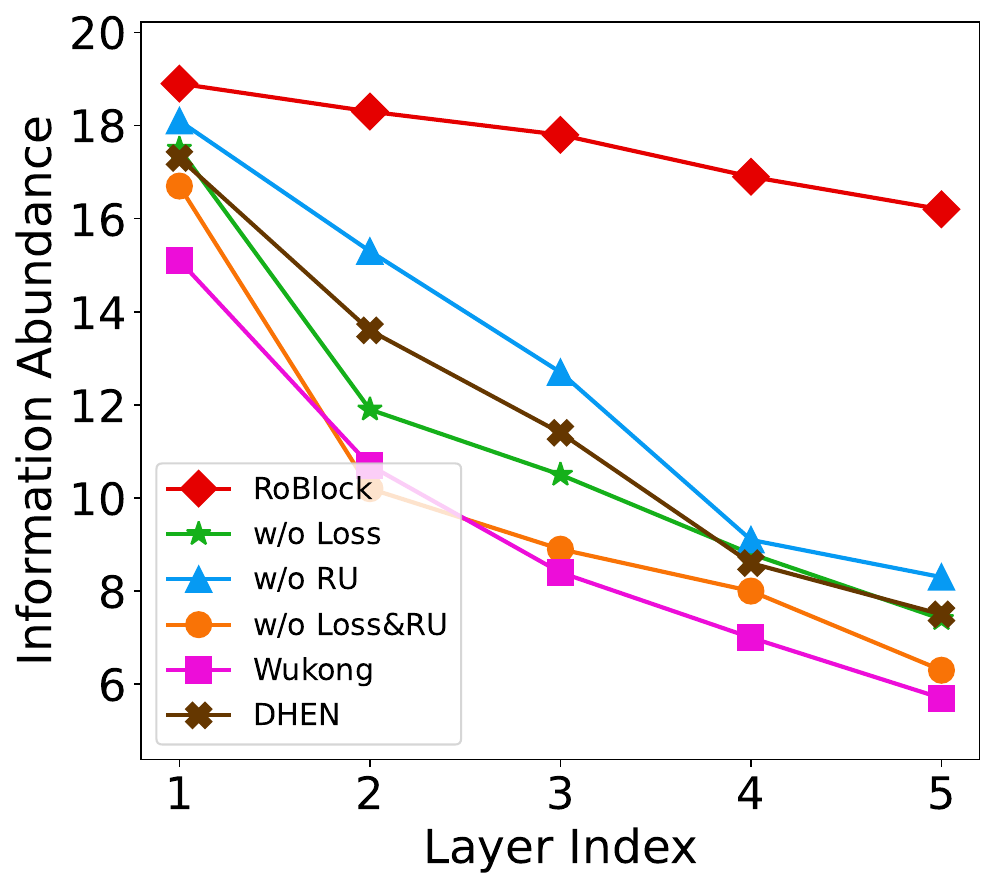}
    }\hfill
\subfloat[Avazu 2x.]{
    \label{fig:avazu2-ia-full}
    \includegraphics[width=.47\linewidth]{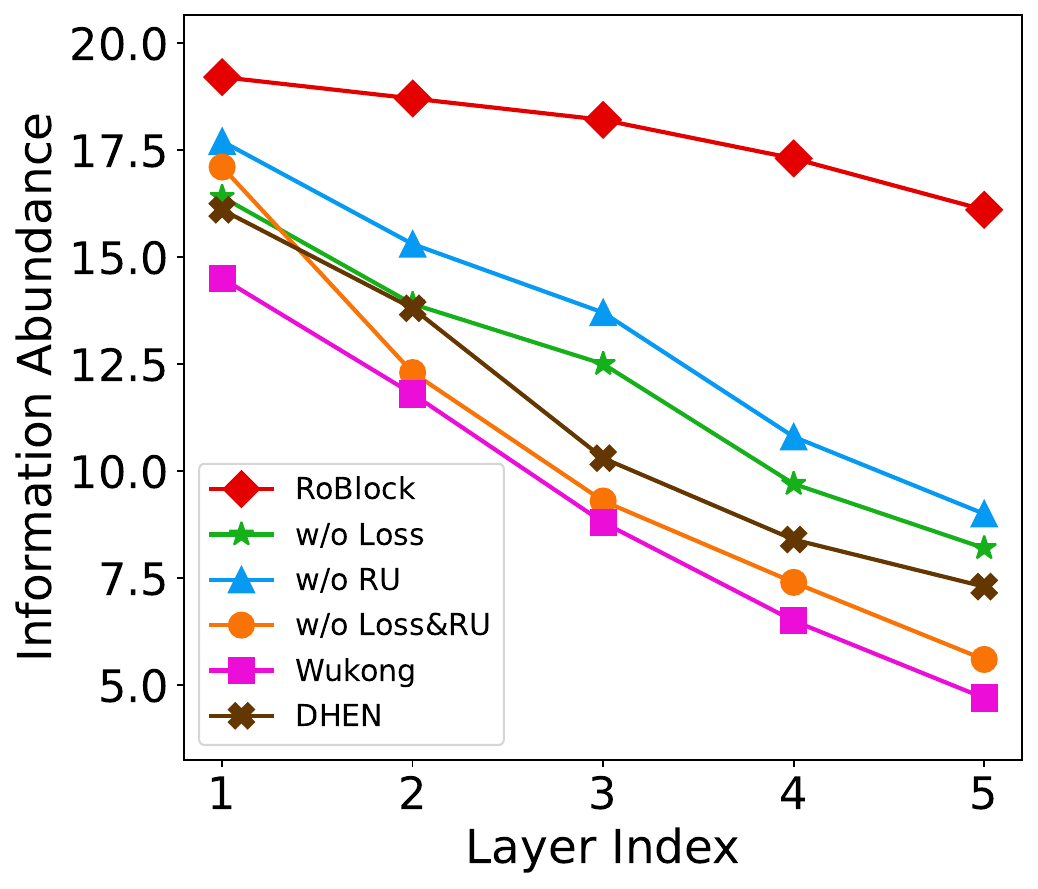}
    }\\
\subfloat[Criteo 5x.]{
    \label{fig:criteo5-ia-full}
    \includegraphics[width=.47\linewidth]{figures/roblock_criteo_5x.pdf}
    }\hfill
\subfloat[Avazu 5x.]{
    \label{fig:avazu5-ia-full}
    \includegraphics[width=.47\linewidth]{figures/roblock_avazu_5x.pdf}
    }
    \caption{Full layer-wise IA comparison between RoBlock variants and depth-wise baselines, complementing Figure~\ref{fig:IA-layer}.}
    \label{fig:IA-layer-full}
\end{minipage}
\par\medskip

\Needspace{7\baselineskip}
\subsection{Scaling RoBlock in Depth and Width}\label{app:exp-depth-width} To comprehensively investigate the scaling behavior of RoBlock under different embedding size settings, we extend the results in Figure~\ref{fig:heatmap-hyperparam-main} by providing additional analyses across a broader range of embedding scale factors, as discussed in the main-text subsection on scaling in depth and width.

As shown in these figures, for each scale factor ranging from a moderate 2x scale-up to a large 10x scale-up, increasing both the model depth and width consistently improves task performance. 
Notably, the combined effect of jointly scaling depth and width yields more substantial gains than scaling either dimension independently. 
More specifically, these results offer a decoupled analysis of the number of components \(m\) and the embedding size \(d\). 
Even when the two are not tied by the default relation \(m = \lceil d/k \rceil \) but are instead flexibly configured, RoBlock continues to deliver consistent performance gains with increased model capacity. 
This highlights the flexible and scalable nature of RoBlock, showcasing its ability to adjust model capacity across multiple dimensions to meet the demands of complex real-world scenarios.

\par\medskip\noindent
\begin{minipage}{\linewidth}
\captionsetup{type=figure}
\centering
\subfloat[Criteo 2x.]{
    \label{fig:criteo2-app}
    \includegraphics[width=.45\linewidth]{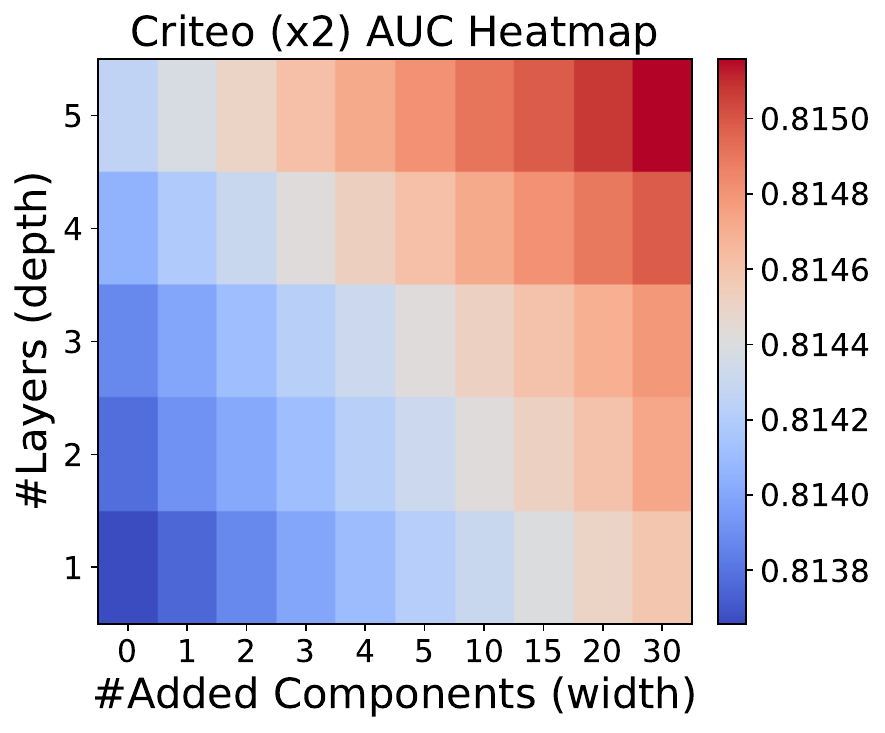}
    }\hfill
\subfloat[Criteo 3x.]{
    \label{fig:criteo3-app}
    \includegraphics[width=.45\linewidth]{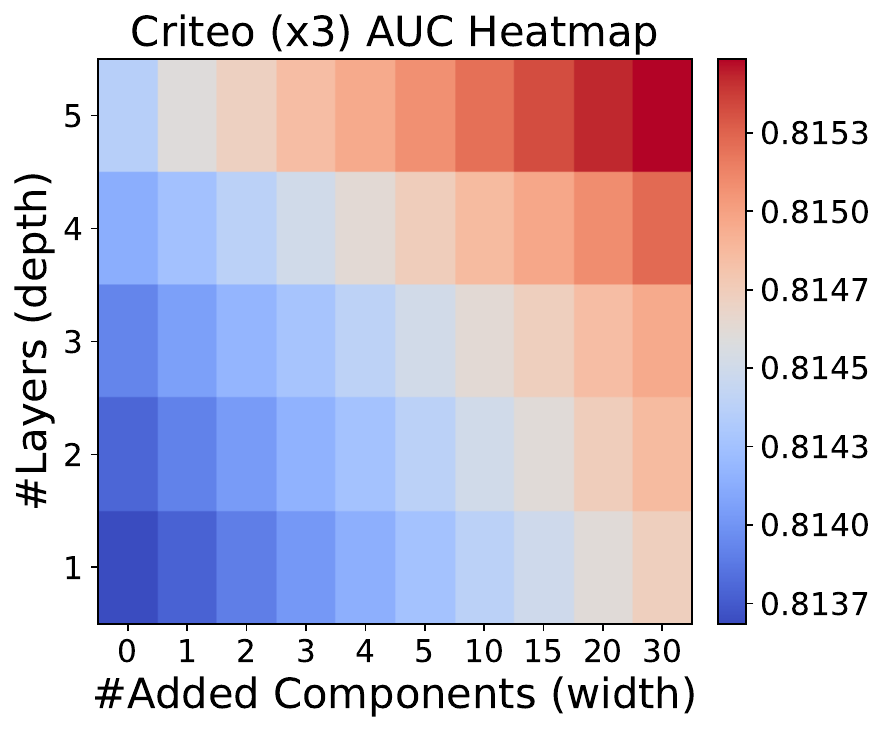}
    }\\
\subfloat[Criteo 5x.]{
    \label{fig:criteo5-app}
    \includegraphics[width=.45\linewidth]{figures/criteo_x5.pdf}
    }\hfill
\subfloat[Criteo 10x.]{
    \label{fig:criteo10-app}
    \includegraphics[width=.45\linewidth]{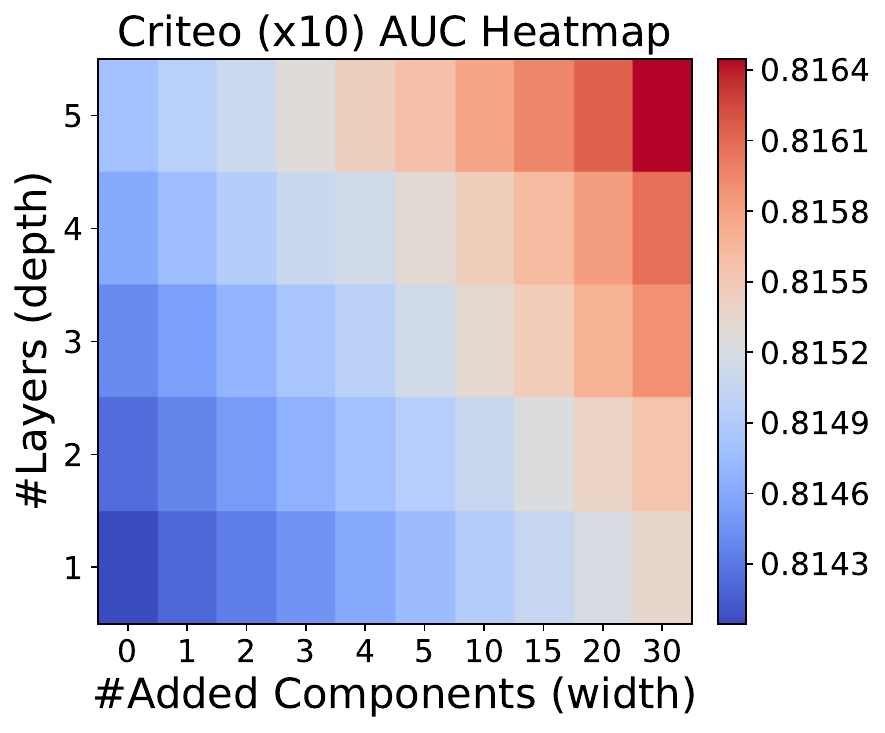}
    }
\caption{Complete RoBlock test AUC across depths and widths on Criteo, from 2$\times$ to 10$\times$ the base embedding size. These results complement Figure~\ref{fig:heatmap-hyperparam-main}.}
\label{fig:heatmap-hyperparam-app}
\end{minipage}
\par\medskip

\par\medskip\noindent
\begin{minipage}{\linewidth}
\captionsetup{type=figure}
\ContinuedFloat
\centering
\subfloat[Avazu 2x.]{
    \label{fig:avazu2-app}
    \includegraphics[width=.45\linewidth]{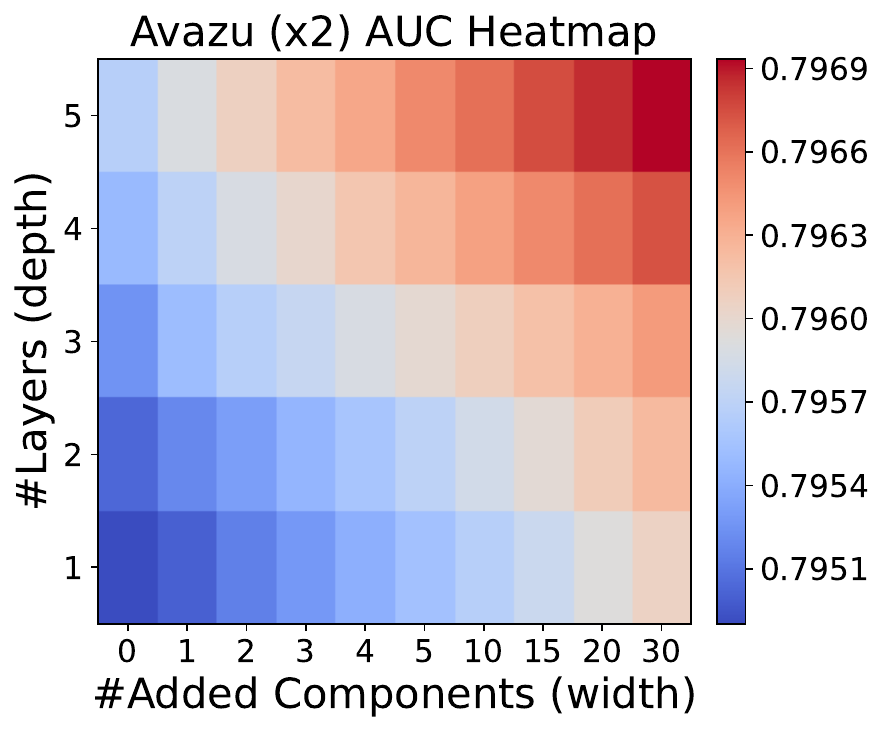}
    }\hfill
\subfloat[Avazu 3x.]{
    \label{fig:avazu3-app}
    \includegraphics[width=.45\linewidth]{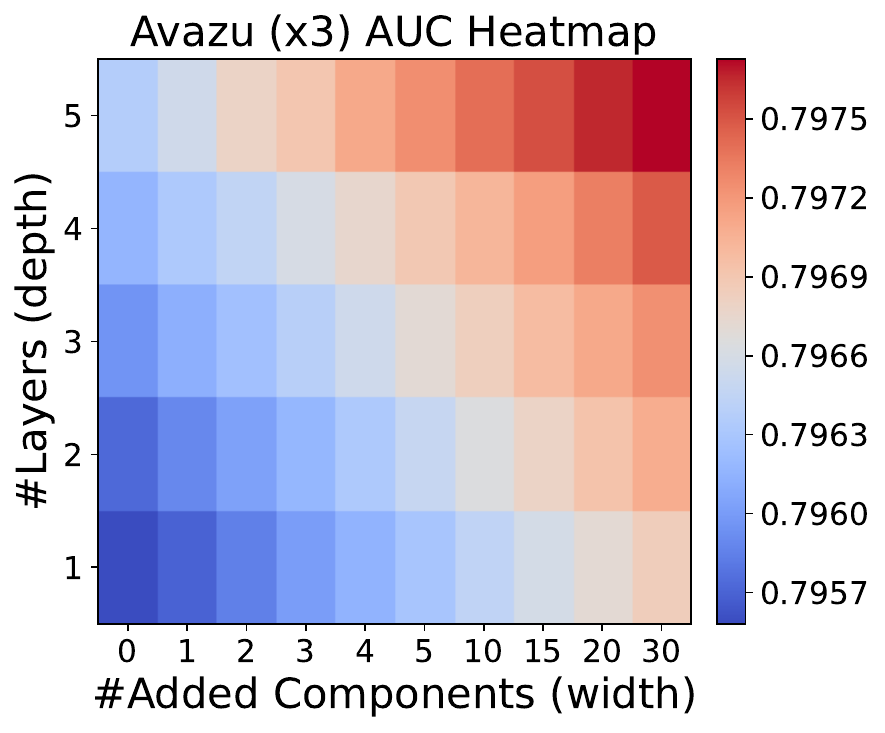}
    }\\
\subfloat[Avazu 5x.]{
    \label{fig:avazu5-app}
    \includegraphics[width=.45\linewidth]{figures/avazu_x5.pdf}
    }\hfill
\subfloat[Avazu 10x.]{
    \label{fig:avazu10-app}
    \includegraphics[width=.45\linewidth]{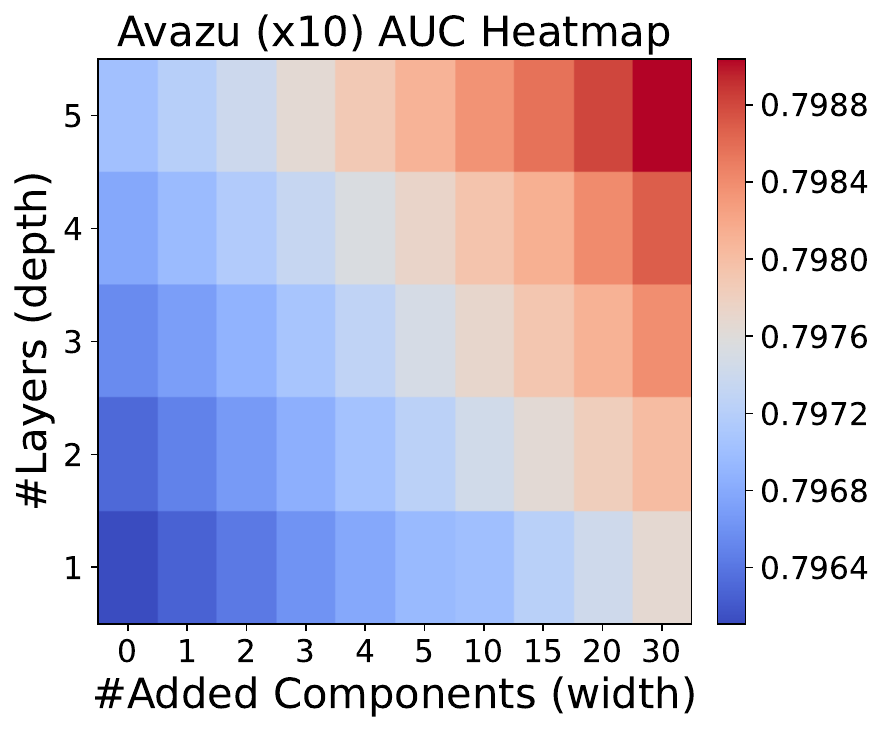}
    }
\caption{Complete RoBlock test AUC across depths and widths on Avazu (continued), from 2$\times$ to 10$\times$ the base embedding size.}
\label{fig:heatmap-hyperparam-app-avazu}
\end{minipage}
\par\medskip

\Needspace{7\baselineskip}
\subsection{Heterogeneous Feature Interaction}\label{app:exp-interaction}
Although the effectiveness of heterogeneous feature interaction modules has been empirically demonstrated~\cite{interformer,dhen,embedding-collapse-useME-3} and is \textbf{not the main focus / contribution of this paper}, we include complementary evaluations to provide additional insights for readers. 
Specifically, we conduct ablation studies comparing heterogeneous and homogeneous feature interaction modules. Using a 5-layer RoBlock as the backbone, we randomly construct 10 different combinations of feature interaction modules. 
In the homogeneous setting, all modules in a combination are of the same type, whereas in the heterogeneous setting, not all modules are identical. 
We report the average test AUC across the 10 combinations; complete results are provided in Table~\ref{table-supplementary-homo-hete}.

As shown, using heterogeneous feature interaction modules leads to statistically stronger performance. 
Moreover, the performance gain from increasing embedding size is slightly higher for heterogeneous modules compared to homogeneous ones. 
This observation aligns with recent findings, indicating that RoBlock can also benefit from heterogeneous feature interactions.

\par\medskip\noindent
\begin{minipage}{\linewidth}
\captionsetup{type=table}
\centering
\setlength{\tabcolsep}{4pt}
\begin{tabular}{cccccc}
\toprule
Model                                     & dataset                 & 2$\times$         & 3$\times$         & 5$\times$         & 10$\times$        \\ \midrule
\multirow{4}{*}{RoBlock$_{\text{Hetero}}$}                 & \multirow{2}{*}{Criteo} & \textbf{0.814258}          & \textbf{0.814357}          & \textbf{0.814480}          & \textbf{0.814802}          \\
                                          &                         & $\pm 0.000235$ & $\pm 0.000242$ & $\pm 0.000320$ & $\pm 0.000233$ \\ \cmidrule(lr){2-6} 
                                          & \multirow{2}{*}{Avazu}  & \textbf{0.795657}          & \textbf{0.796364}          & \textbf{0.796725}          & \textbf{0.797022}          \\
                                          &                         & $\pm 0.000260$ & $\pm 0.000232$ & $\pm 0.000206$ & $\pm 0.000132$ \\ \midrule
\multirow{4}{*}{RoBlock$_{\text{Homo}}$} & \multirow{2}{*}{Criteo} & 0.813831          & 0.813962          & 0.814203          & 0.814492          \\
                                          &                         & $\pm 0.000218$ & $\pm 0.000195$ & $\pm 0.000221$ & $\pm 0.000231$ \\ \cmidrule(lr){2-6} 
                                          & \multirow{2}{*}{Avazu}  & 0.794722          & 0.794911          & 0.795265          & 0.795617          \\
                                          &                         & $\pm 0.000224$ & $\pm 0.000219$ & $\pm 0.000207$ & $\pm 0.000282$ \\ \bottomrule
\end{tabular}
\caption{Ablation study on heterogeneous and homogeneous feature interaction configuration.}
\label{table-supplementary-homo-hete}
\end{minipage}
\par\medskip

\Needspace{7\baselineskip}
\subsection{Ablations on the Trade-off \(\beta\)}\label{app:exp-beta}
To further validate the effectiveness of our HSIC regularization, we provide additional ablation studies on the trade-off coefficient $\beta$. 
Specifically, using a 5-layer RoBlock as the backbone, we evaluate \(\beta\) over a wide range of values \(\{0,0.1,0.5,1,10,100\}\). 
Experiments are conducted on both datasets and across multiple scale-up factors, offering extensive assessment of the impact of \(\beta\).

As shown in Figure~\ref{fig:app-beta-ablation}, when \(\beta = 0\) (i.e., without HSIC regularization), the model exhibits a clear performance drop, confirming the effectiveness of incorporating HSIC regularization. 
The best performance is generally achieved with \(\beta = 1\), and occasionally with 0.5 or 10, while extremely small (0.1) or large (100) values lead to noticeable degradation. 
These results indicate that RoBlock is not overly sensitive to \(\beta\), and that a simple setting of \(\beta = 1\) provides a robust and effective choice in practice.

\par\medskip\noindent
\begin{minipage}{\linewidth}
\captionsetup{type=figure}
\centering
    \subfloat[Base (1x).]{
    \label{fig:beta-1x}
    \includegraphics[width=.30\linewidth]{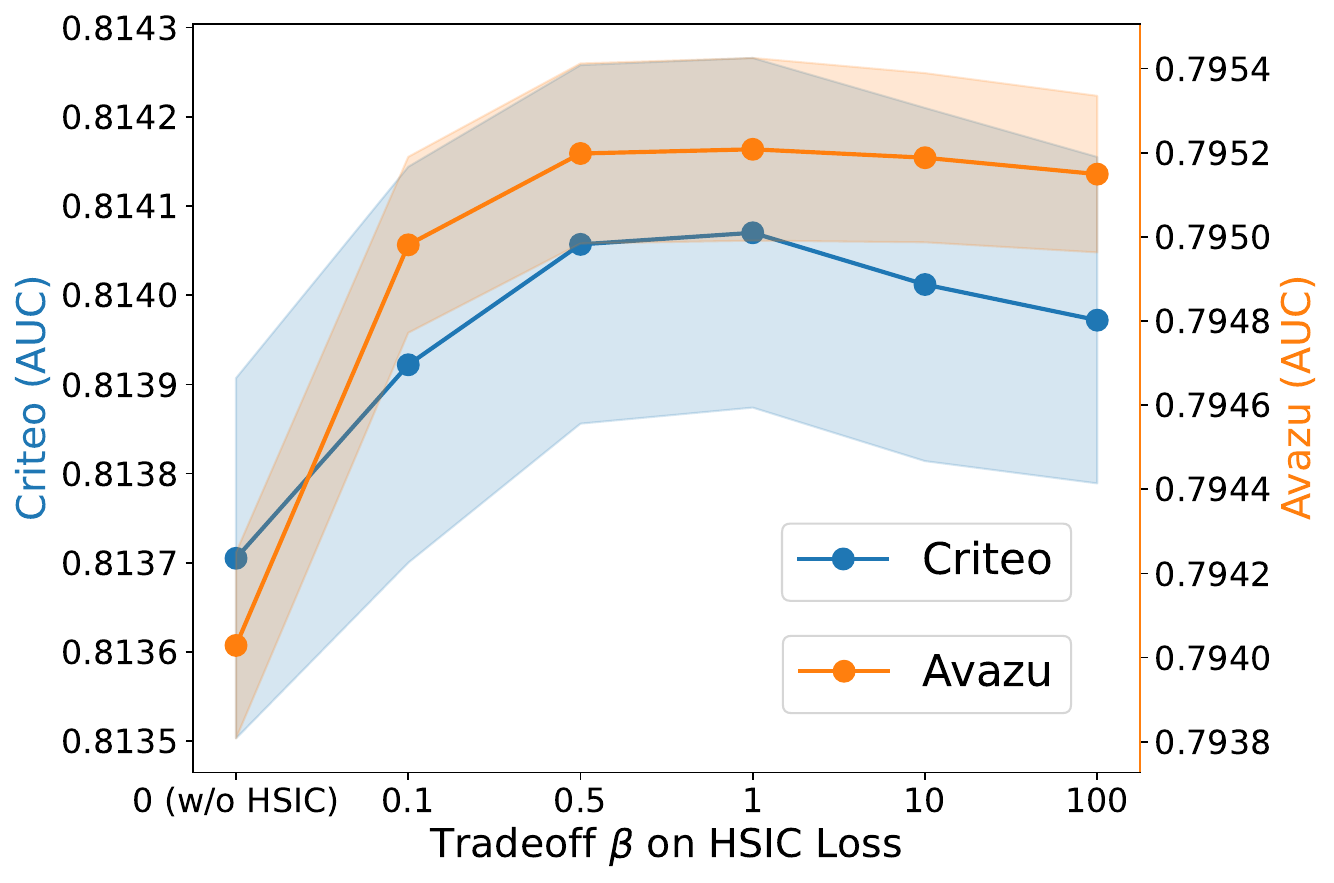}
    }\hfill
\subfloat[2x.]{
    \label{fig:beta-2x}
    \includegraphics[width=.30\linewidth]{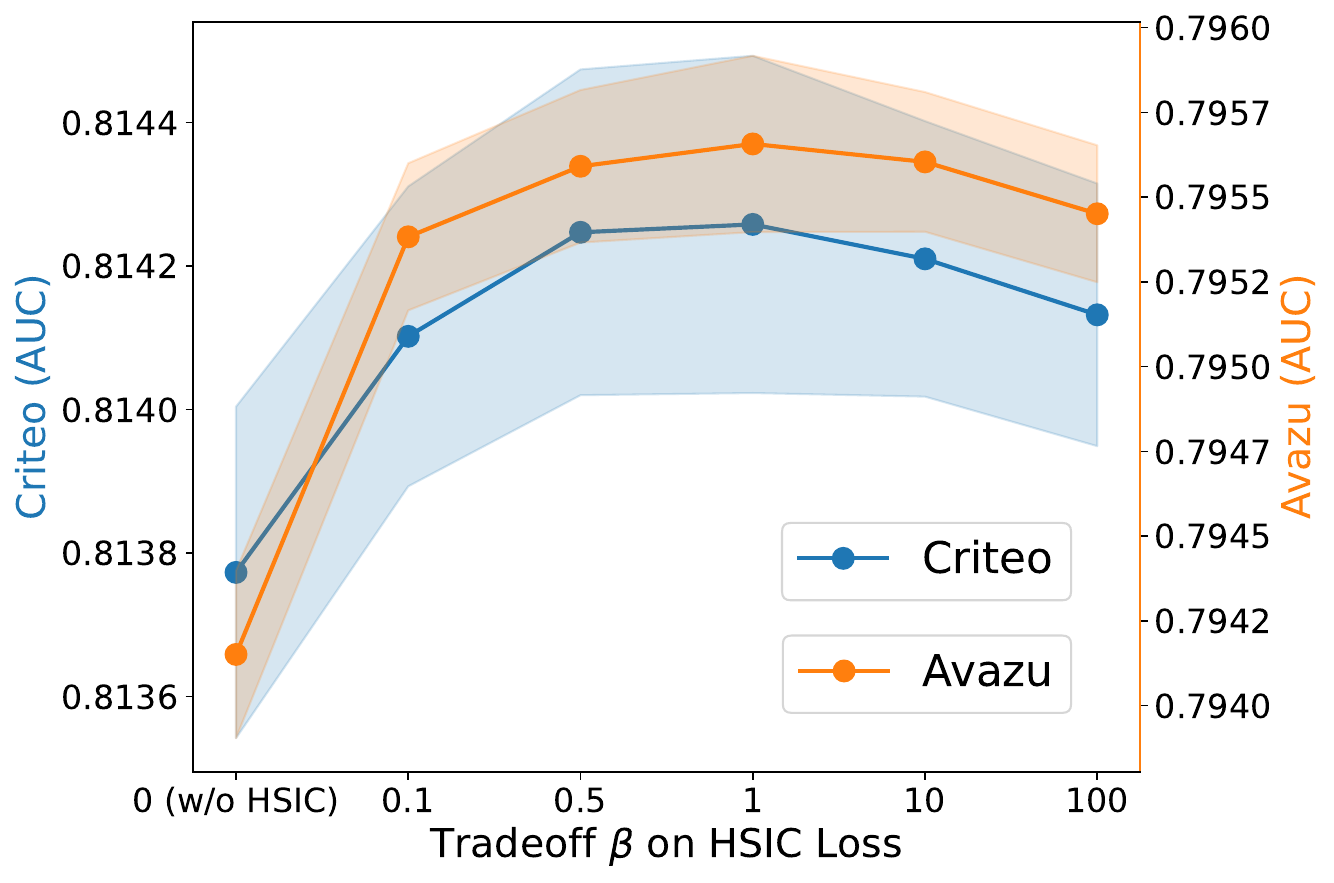}
    }\hfill
\subfloat[3x.]{
    \label{fig:beta-3x}
    \includegraphics[width=.30\linewidth]{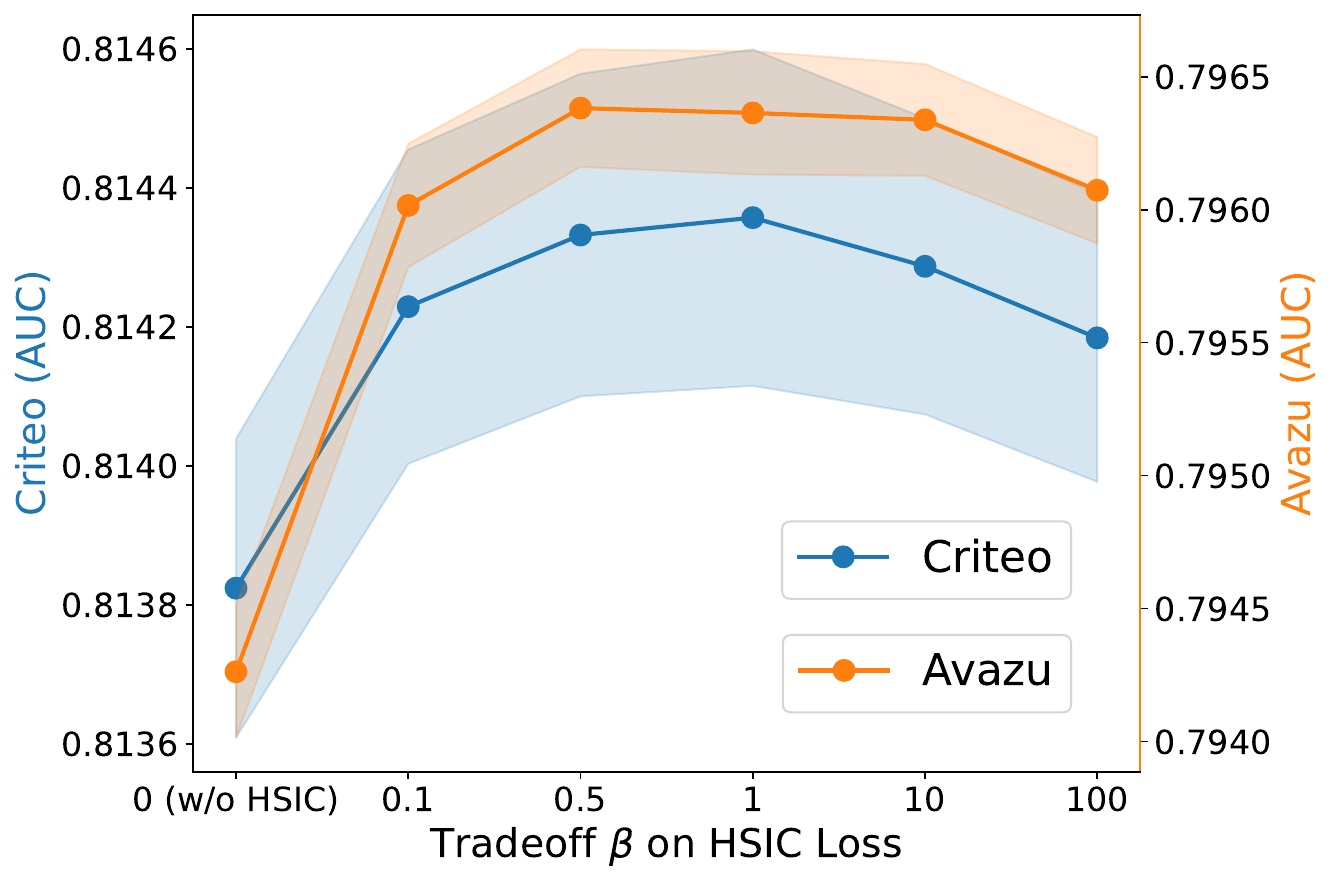}
    }\\
\subfloat[5x.]{
    \label{fig:beta-5x}
    \includegraphics[width=.30\linewidth]{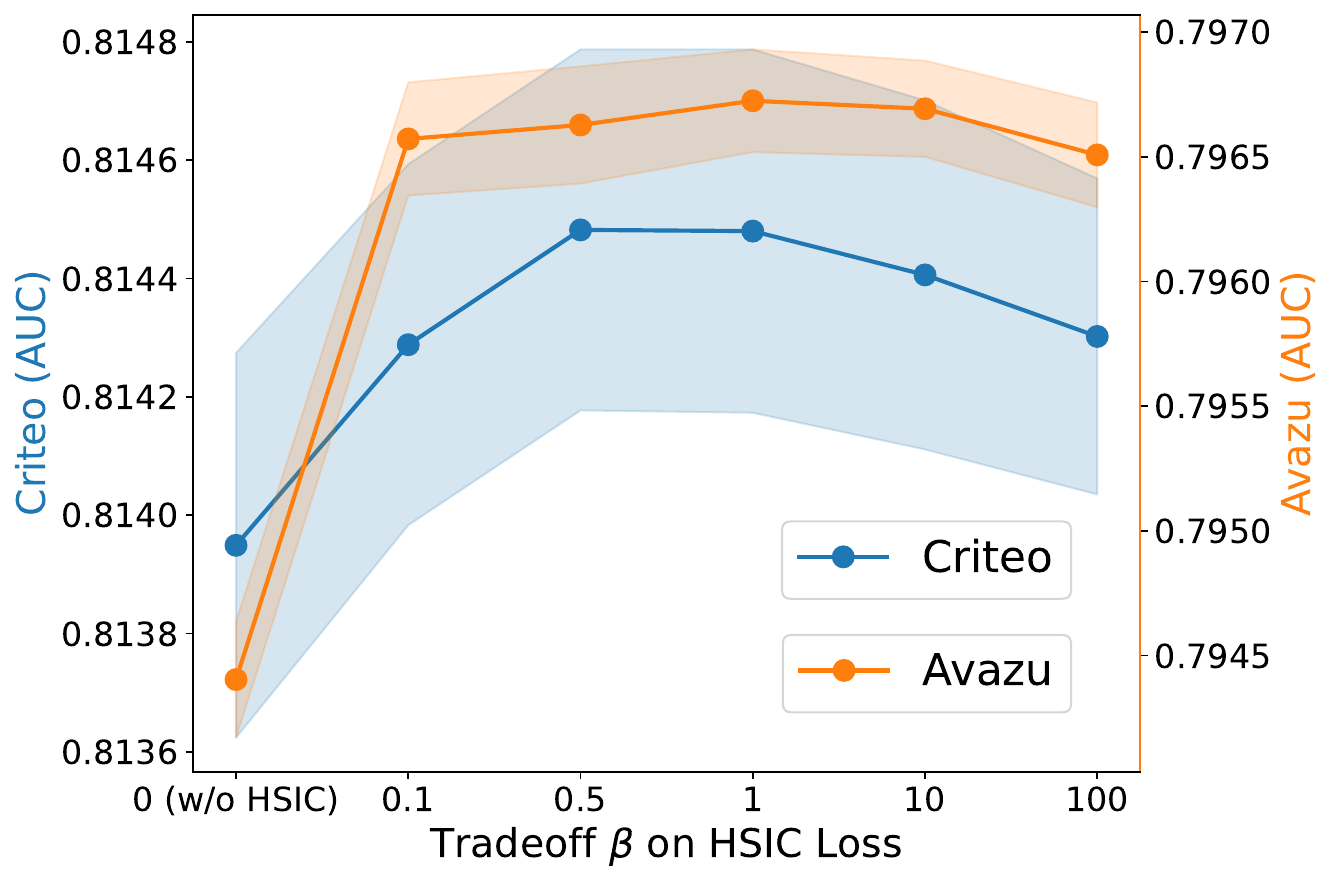}
    }\hfill
\subfloat[10x.]{
    \label{fig:beta-10x}
    \includegraphics[width=.30\linewidth]{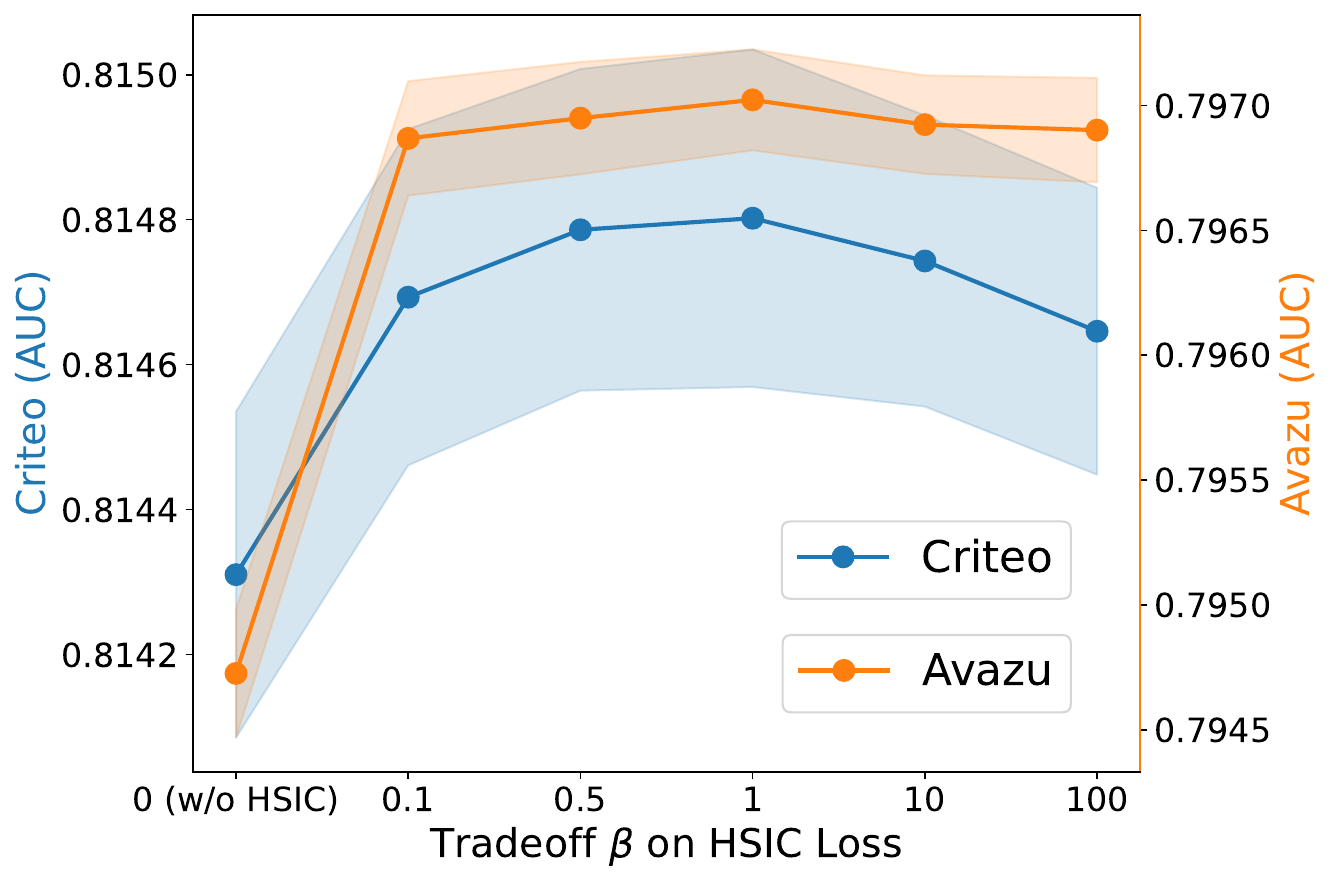}
    }
    \caption{Impact of the trade-off coefficient $\beta$ under different scale-up factors.}
    \label{fig:app-beta-ablation}
\end{minipage}
\par\medskip

\Needspace{7\baselineskip}
\subsection{Comparison with Other Collapse-Mitigation Methods}\label{app:exp-other-losses}
We further compare RoBlock with two representative collapse-mitigation losses—CorrLoss~\cite{embedding-collapse-useME-3} and CovLoss~\cite{embedding-collapse-useME-1}—using DHEN as the backbone and a 10× embedding size. 
As shown in Figure~\ref{fig:ia-auc-loss}, these prior methods modestly improve both IA and test AUC, but the gains remain far below those of vanilla RoBlock. 
Moreover, they only alleviate collapse in the earliest layers; collapse re-emerges in deeper layers, indicating \textbf{their limited ability to address depth-wise collapse in deep recommenders}, despite their success in shallow settings.

Interestingly, \textbf{RoBlock is orthogonal to these methods and composes with them seamlessly}: adding CorrLoss or CovLoss on top of RoBlock further improves both IA and AUC. 
This demonstrates that RoBlock tackles collapse at a fundamentally different level, providing substantially stronger and more comprehensive mitigation than simpler loss-based approaches, while remaining efficient and easily extensible.

\par\medskip\noindent
\begin{minipage}{\linewidth}
\captionsetup{type=figure}
\centering
    \subfloat[IA on Criteo.]{
    \label{fig:ia-criteo-loss}
    \includegraphics[width=.47\linewidth]{figures/w-loss_criteo_10x.pdf}
    }\hfill
\subfloat[IA on Avazu.]{
    \label{fig:ia-avazu-loss}
    \includegraphics[width=.47\linewidth]{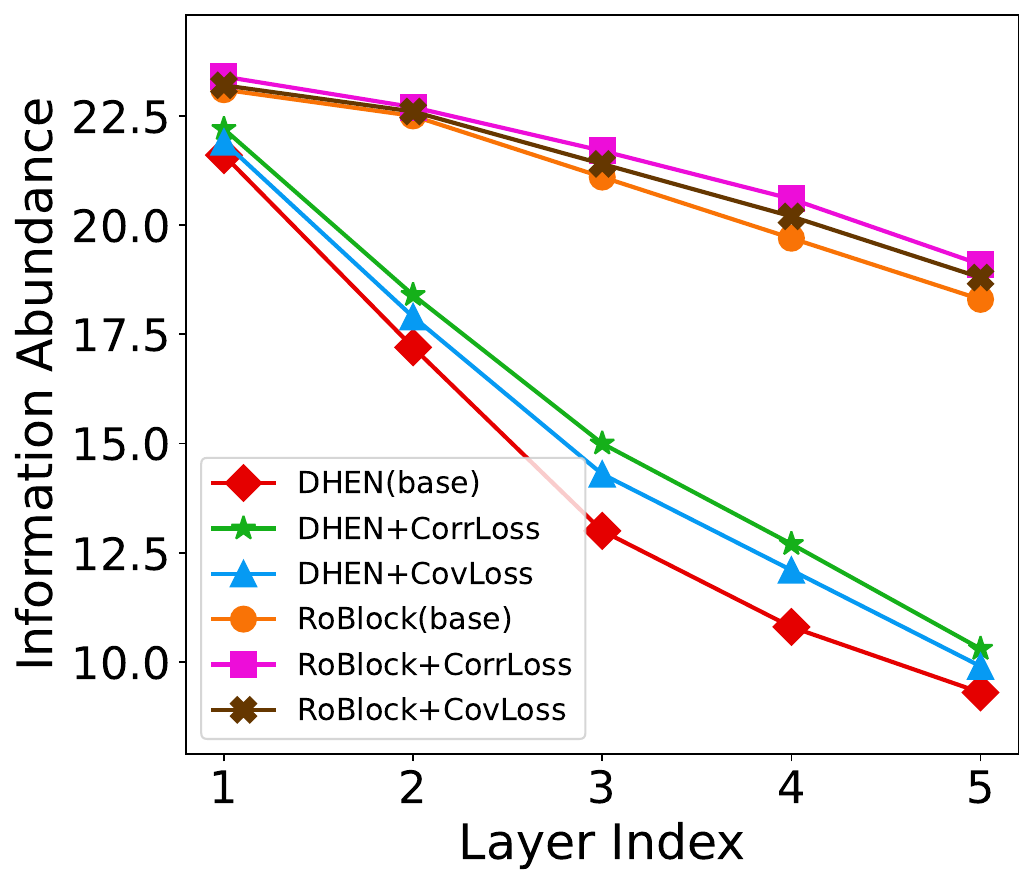}
    }\\
\subfloat[Test AUC on Criteo.]{
    \label{fig:auc-criteo-loss}
    \includegraphics[width=.47\linewidth]{figures/auc_w-loss_criteo.pdf}
    }\hfill
\subfloat[Test AUC on Avazu.]{
    \label{fig:auc-avazu-loss}
    \includegraphics[width=.47\linewidth]{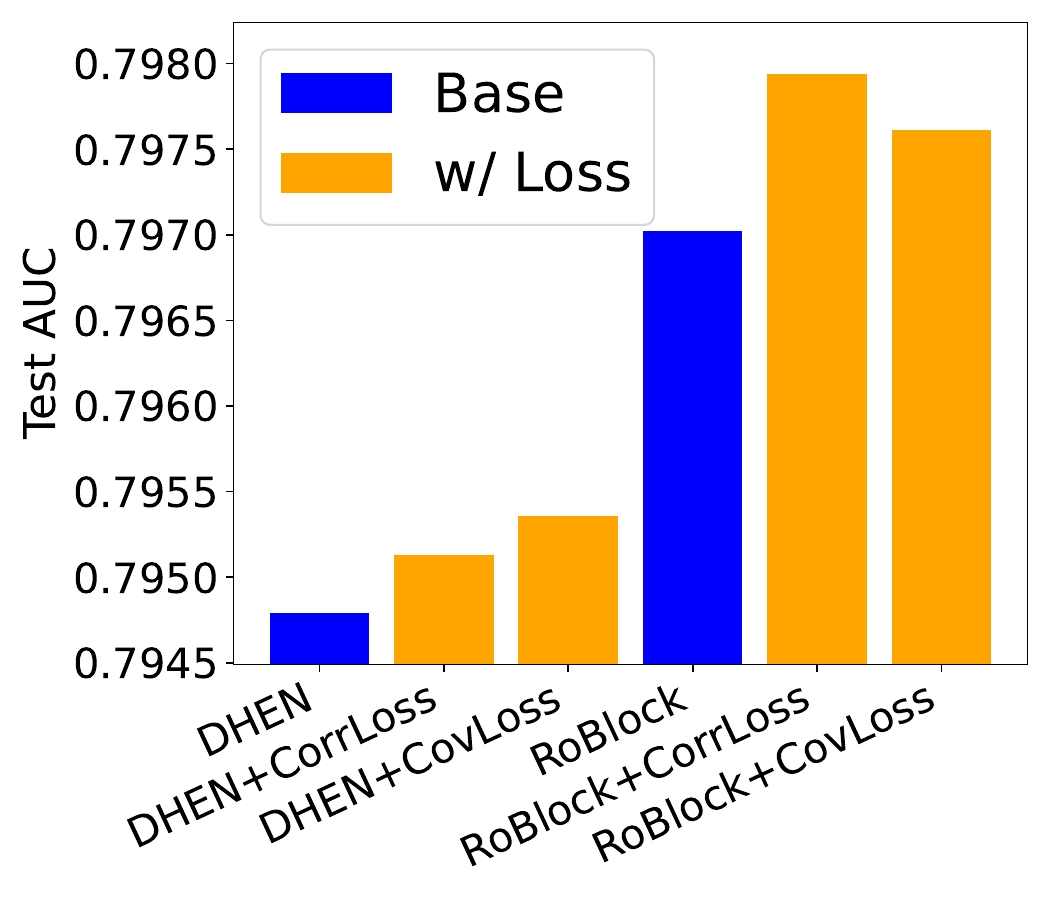}
    }
    \caption{Comparison of prior embedding collapse mitigation methods on DHEN, along with their application on RoBlock.}
    \label{fig:ia-auc-loss}
\end{minipage}
\par\medskip

\Needspace{7\baselineskip}
\subsection{Computational and Memory Complexity Analysis of Rank-1 Updates}~\label{app:complexity-rank1}

Let \(X \in \mathbb{R}^{b \times n \times d}\) be a \textbf{batch} of input embeddings, and \(n\) and \(d\) are the dimensions of each matrix. 
Our rank-1 update normalization performs \(t\) iterations for each batch sample.

\begin{itemize}[leftmargin=20pt,parsep=2pt,itemsep=2pt,topsep=2pt]
    \item {\bf Time Complexity.} Taking out the upper notions for \(v\), each iteration requires computing \(v \gets X^\top (X v)\) for every batch sample. First, we compute \(X v\), which has a cost of \(\mathcal{O}(b n d)\), and then we compute \(X^\top (X v)\), which also costs \(\mathcal{O}(b n d)\). Over \(t\) iterations, the total time complexity is therefore \(\mathcal{O}(t b n d)\). Computing the rank-1 approximation \(X' = \frac{X v v^\top}{\|v\|_2^2}\) also costs \(\mathcal{O}(b n d)\), so the overall time complexity remains \(\boldsymbol{\mathcal{O}(t b n d)}\).
    \item {\bf Space Complexity.} The main memory usage comes from storing the intermediate vectors \(v \in \mathbb{R}^{b \times d}\), the intermediate matrix \(X v \in \mathbb{R}^{b \times n}\), and the rank-1 update \(X' \in \mathbb{R}^{b \times n \times d}\). Therefore, the total space complexity is dominated by \(\boldsymbol{\mathcal{O}(b n d)}\), which scales linearly with the batch size and matrix dimensions.
\end{itemize}

However, note that \(n\), the number of fields, is typically small (see Appendix~\ref{app:exp-dataset}), and \(t\), the number of iterations, is negligible in line with prior rank-1 update practices~\cite{power-iteration-app-1,power-iteration-app-3,power-iteration-app-4}. As a result, the overall complexity depends primarily on \(b \times d\), i.e., the batch size and embedding dimension, which are easily adjustable, allowing the method to remain highly efficient.

\Needspace{7\baselineskip}
\subsection{Computational and Memory Complexity Analysis of HSIC Regularization}~\label{app:exp-rebuttal-complexity-hsic}

In our implementation of HSIC regularization, we adopt an equivalent but more direct and efficient formulation. 
Specifically, leveraging standard results from matrix analysis~\cite{matrix-theory}, we use \(\operatorname{tr}(ABC)=\operatorname{tr}(BCA)\) and \(\operatorname{tr}(AA^\top)=\|A\|_{F}^2\). 
Additionally, the centering matrix \(H = I - \frac{1}{n}\boldsymbol{1}\boldsymbol{1}^\top\) is idempotent, satisfying \(H\cdot H=H\). 
Using these properties, the trace computation of the linear-kernel HSIC (following the notations in Eq.~\ref{eq:HSICloss}) can be rewritten as
\begin{align}\label{eq:hsic-derivation}
\operatorname{tr}\Big(K(E_p^{(l-1)}) H L(E_q^{(l-1)}) H \Big)
& = \operatorname{tr}\Big(E_p^{(l-1)}(E_p^{(l-1)})^\top (H \cdot H) E_q^{(l-1)}(E_q^{(l-1)})^\top (H \cdot H)\Big)\ , \notag\\
& = \operatorname{tr}\Big((H E_p^{(l-1)}(E_p^{(l-1)})^\top H) \cdot (H E_q^{(l-1)}(E_q^{(l-1)})^\top H)\Big)\ , \notag\\
& = \Big\|\Big(H E_p^{(l-1)}\Big)^\top\Big(H E_q^{(l-1)}\Big)\Big\|_F^2\ .
\end{align}
This formulation not only simplifies computation but also significantly improves efficiency. 
The \textbf{memory complexity} of HSIC regularization is \(\boldsymbol{\mathcal{O}(bnk+bk^2m^2)}\). 
Since the field number \(n\), base size \(k\), and number of components \(m\) are typically much smaller than the batch size \(b\), the complexity is completely dominated by the batch. where the practical memory overhead is controllable in a reasonable batch size. 
Similarly, the \textbf{time complexity} is \(\boldsymbol{\mathcal{O}(bnk^2m^2)}\), which also can be controlled in a practically usable training time.

In summary, this efficient implementation of HSIC regularization provides meaningful performance gains for RoBlock while requiring reasonable additional computational resources, making it highly practical for training.

\Needspace{7\baselineskip}
\subsection{Computational Efficiency Evaluations}~\label{app:exp-rebuttal-efficiency}

To evaluate the efficiency of RoBlock, we examine \textit{(\romannumeral1) GPU memory allocation}, \textit{(\romannumeral2) training time per epoch}, and \textit{(\romannumeral3) inference latency per batch}, and provide a comprehensive analysis of the results.

\par\medskip\noindent
\begin{minipage}{\linewidth}
\captionsetup{type=figure}
\centering
    \subfloat[Comparison on Criteo.]{
    \label{fig:roblock-eff-shallow-criteo}
    \includegraphics[width=.47\linewidth]{figures/efficiency_shallow_criteo_10x.pdf}
    }
    \subfloat[Comparison on Avazu.]{
    \label{fig:roblock-eff-shallow-avazu}
    \includegraphics[width=.47\linewidth]{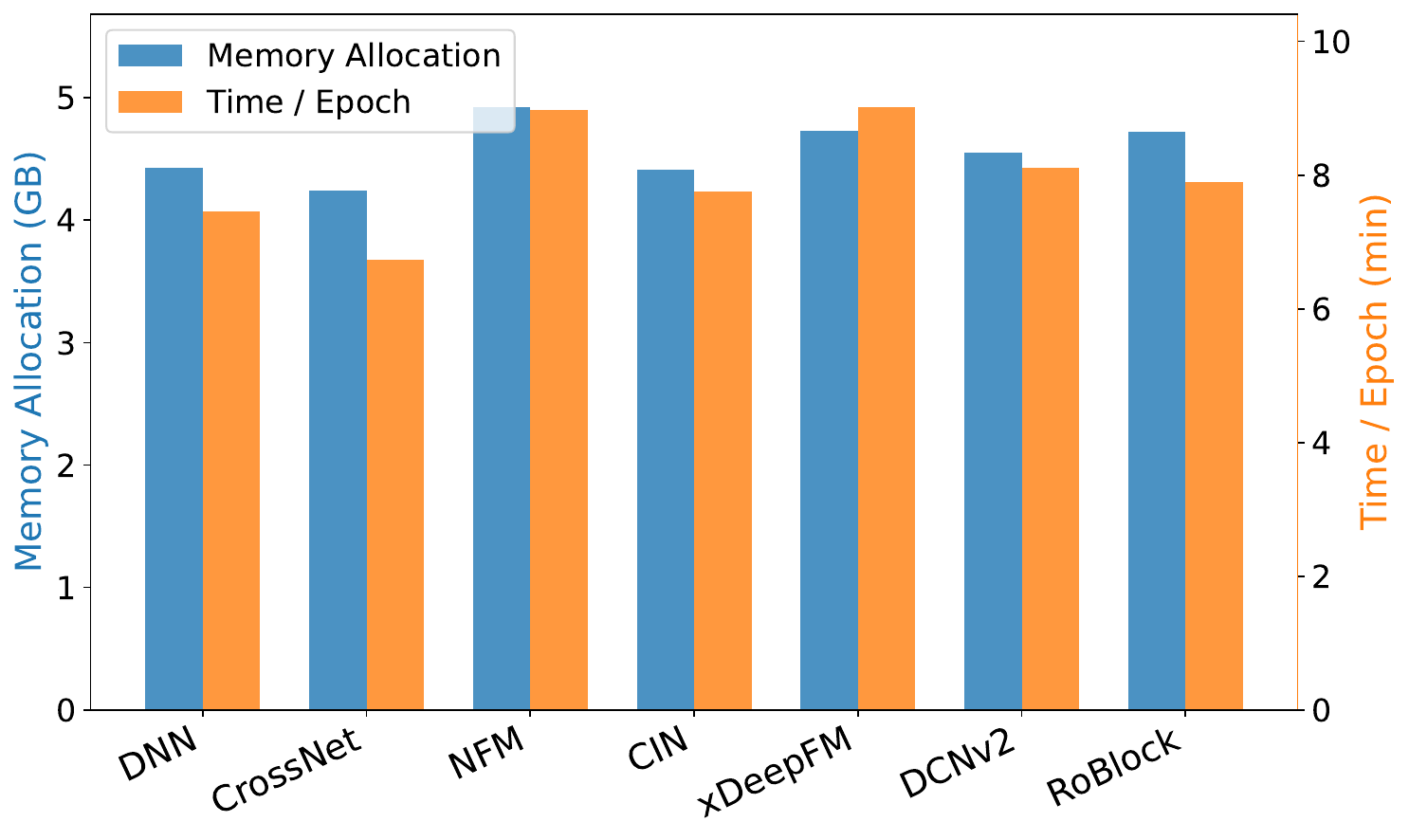}
    }
    \caption{GPU memory allocation and training time of shallow baselines and RoBlock. All models are evaluated under a 10× scale-up.}
    \label{fig:roblock-eff-shallow}
\end{minipage}
\par\medskip

\par\medskip\noindent
\begin{minipage}{\linewidth}
\captionsetup{type=figure}
\centering
    \subfloat[Comparison on Criteo.]{
    \label{fig:roblock-eff-deep-criteo}
    \includegraphics[width=.47\linewidth]{figures/efficiency_deep_criteo_10x.pdf}
    }
    \subfloat[Comparison on Avazu.]{
    \label{fig:roblock-eff-deep-avazu}
    \includegraphics[width=.47\linewidth]{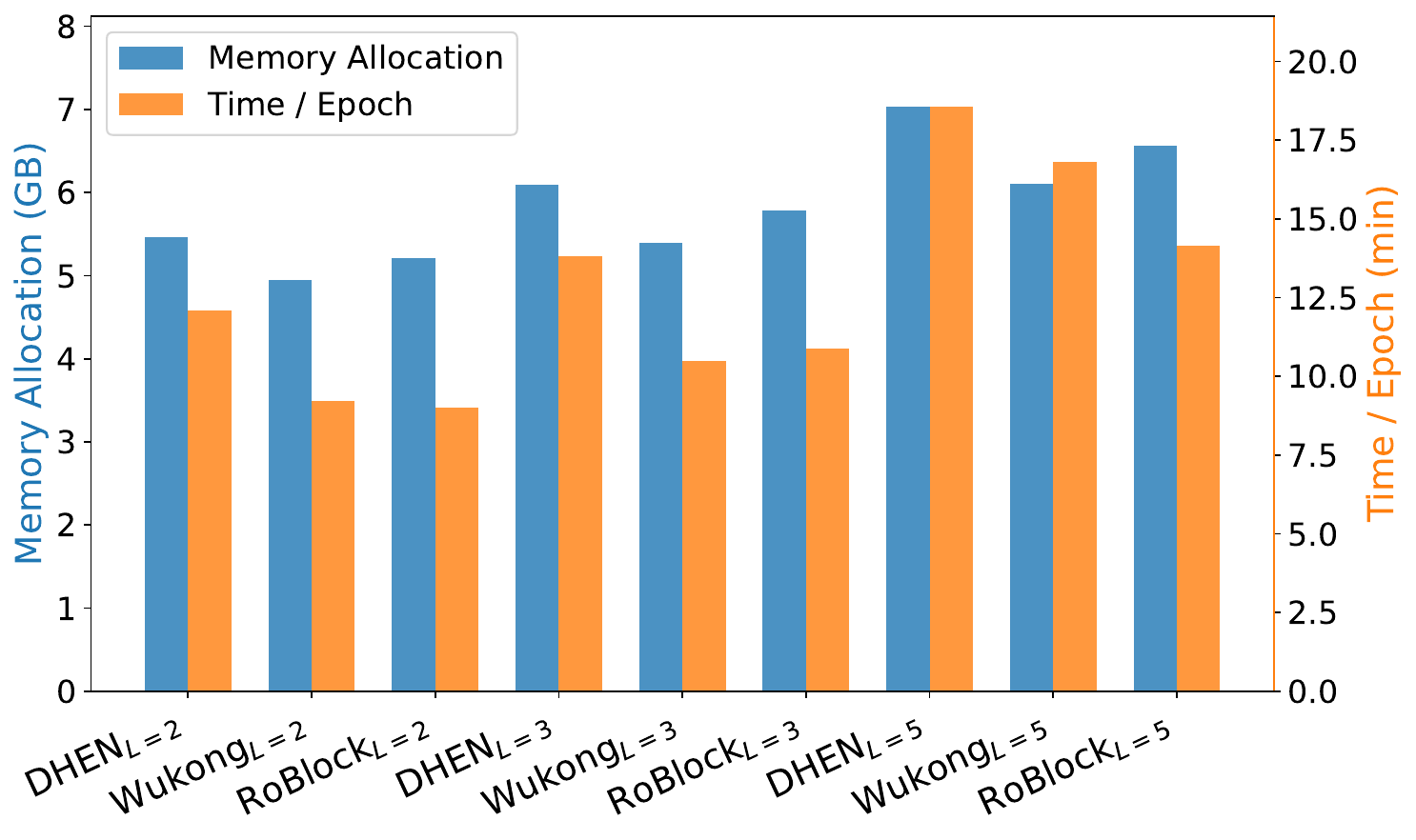}
    }
    \caption{GPU memory allocation and training time of deep baselines and RoBlock. All models are evaluated under a 10× scale-up.}
    \label{fig:roblock-eff-deep}
\end{minipage}
\par\medskip

\paragraph{Comparison on GPU Memory Allocation.} To facilitate an intuitive efficiency comparison, we evaluate all models using the largest 10× scale-up (i.e., embedding dimension of 100). 
For fairness, when comparing with shallow baselines, we evaluate RoBlock in its 1-layer configuration as used in the main text; similarly, when comparing with deep architectures, we benchmark baselines and our RoBlock across multiple layers to ensure comprehensive assessments. 
All baselines adopt the multi-embedding variants to remain consistent with the experimental setup in the main text.

As shown in the \textbf{\textcolor{blue}{blue}} segments of Figures~\ref{fig:roblock-eff-shallow} and ~\ref{fig:roblock-eff-deep}, RoBlock demonstrates \textbf{leading GPU memory efficiency} relative to the baselines, remaining comparable to both shallow and deep counterparts. 
This efficiency indicates that neither the rank-1 update nor the HSIC regularization introduces disproportionate overhead during training, consistent with the analysis in Appendix~\ref{app:complexity-rank1} and ~\ref{app:exp-rebuttal-complexity-hsic}.  

Quantitatively, the 1-layer RoBlock ranks \textit{fourth lowest} among shallow baselines on both datasets, reducing GPU memory usage by up to \(5\%\) compared with the strongest AUC baseline, xDeepFM, while incurring less than a \(4\%\) increase relative to DCNv2. 
Multi-layer variants further rank \textit{second lowest} among deep baselines, achieving up to a \(6\%\) reduction compared with the strongest deep baseline, DHEN. 
These results reinforce that RoBlock provides enhanced modeling capacity without sacrificing practical efficiency.

\paragraph{Comparison on Training Time Complexity.} We further evaluate training efficiency under the same settings as the memory comparison, reporting the average training time per epoch in Figures~\ref{fig:roblock-eff-shallow} and ~\ref{fig:roblock-eff-deep}. 
We adopt per-epoch timing instead of total training time because the latter is highly sensitive to random initialization: different seeds may lead to substantially different numbers of training epochs, resulting in unstable and ambiguous comparisons. 
In contrast, the average time per epoch is more stable and therefore more informative.

As shown by the \textbf{\textcolor{orange}{orange}} segments of Figures~\ref{fig:roblock-eff-shallow} and ~\ref{fig:roblock-eff-deep}, in line with the GPU memory results, RoBlock achieves \textbf{leading training time efficiency}, matching or exceeding the performance of the baseline models. 
This efficiency primarily arises from the predominance of lightweight MLP modules, the low computational cost of both the HSIC loss and the rank-1 update, and the simplicity of RoBlock’s interaction functions, which directly inherit efficient components from prior work, such as using only the CrossNetv2 module from DCNv2.

Specifically, the 1-layer RoBlock ranks as the \textit{second fastest} on Criteo and \textit{third fastest} on Avazu, achieving up to a \(24\%\) speedup over DCNv2 on Criteo and up to a \(13\%\) speedup over xDeepFM on Avazu. 
The multi-layer variants achieve the \textit{fastest training speed} among deep baselines, reducing training time by up to \(20\%\) compared with DHEN. 
These results confirm that RoBlock combines strong modeling capacity with top-tier training efficiency.

\par\medskip\noindent
\begin{minipage}{\linewidth}
\captionsetup{type=figure}
\centering
    \subfloat[Comparison with shallow baselines.]{
    \label{fig:inference-latency-shallow}
    \includegraphics[width=.47\linewidth]{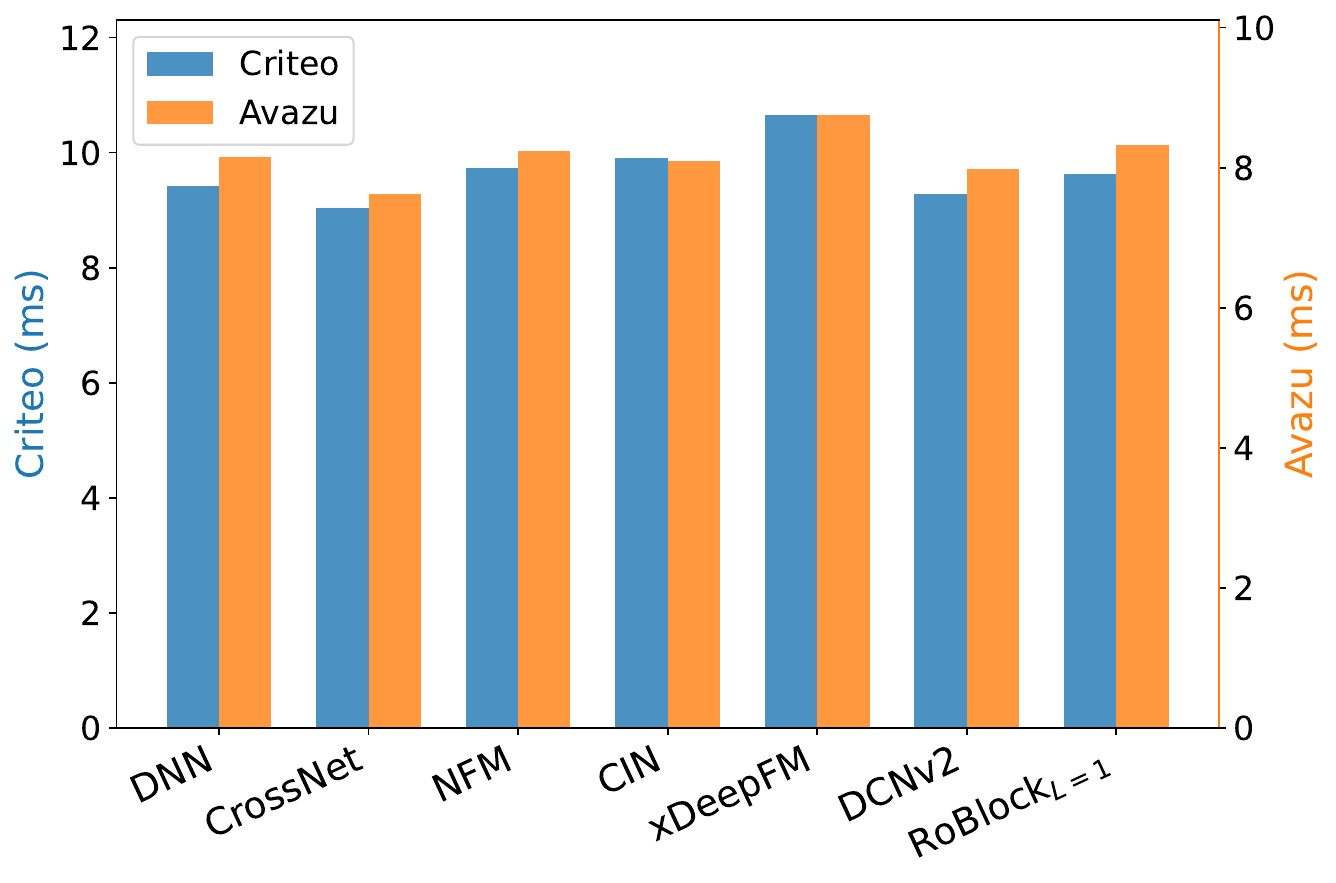}
    }
    \subfloat[Comparison with deep baselines.]{
    \label{fig:inference-latency-deep}
    \includegraphics[width=.47\linewidth]{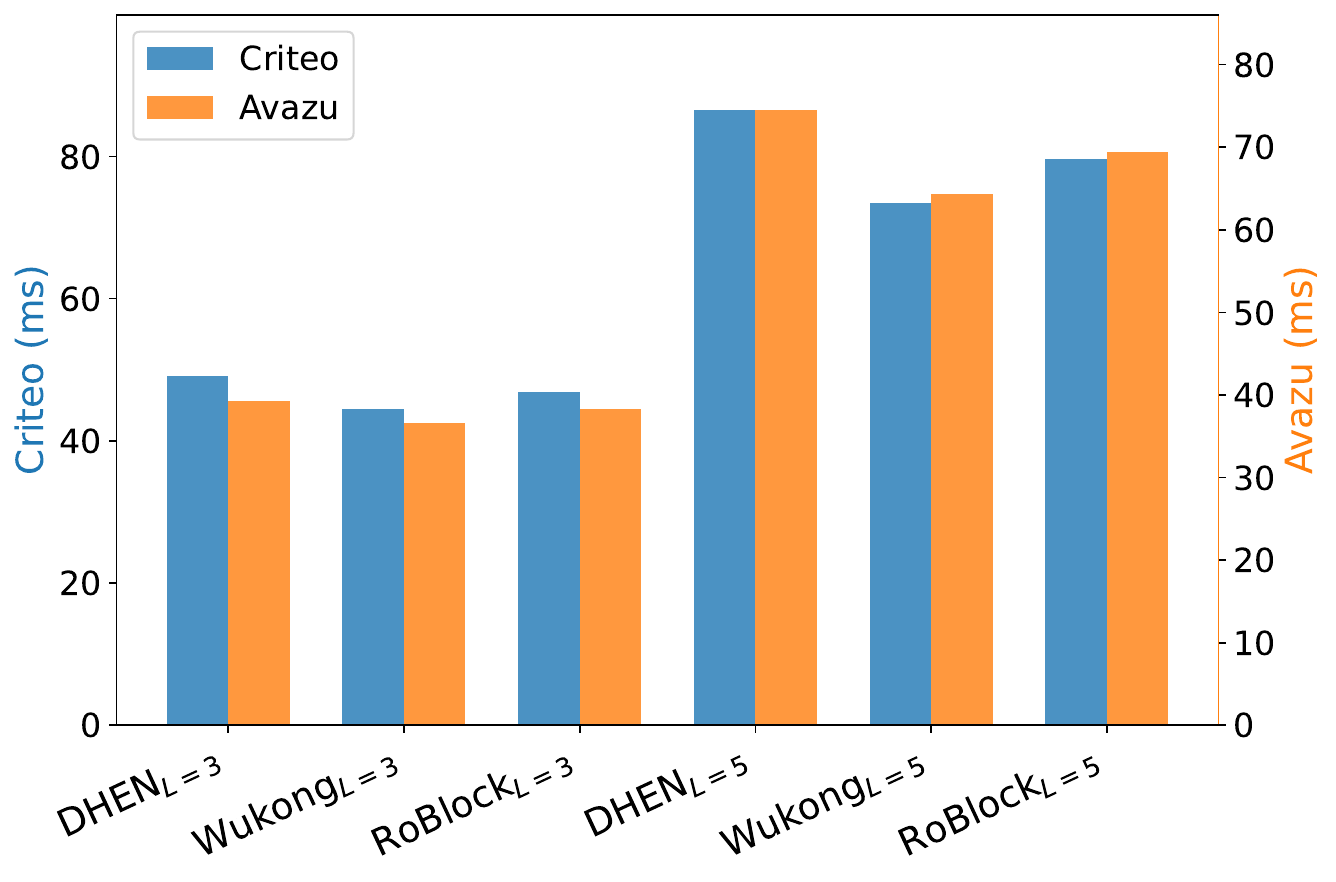}
    }
    \caption{Inference latency per batch of baselines and RoBlock. All models are evaluated under a 10× scale-up.}
    \label{fig:inference-latency}
\end{minipage}
\par\medskip

\paragraph{Comparison on Inference Latency.} We also compare inference efficiency by measuring per-batch inference latency, using the same batch size of 10,000 as in training. 
The average latency per batch is reported in Figure~\ref{fig:inference-latency}.

We observe that inference latency patterns remain consistent within both shallow and deep model families, with RoBlock variants exhibiting latency comparable to their respective baselines. 
Since the HSIC regularization and rank-1 update are applied only during training and omitted at inference, RoBlock introduces no additional overhead. 
As a result, it maintains \textbf{competitive inference efficiency}, with latency staying within \(2\%\) of the fastest baselines across both shallow and deep model groups, while delivering stronger predictive performance.

\Needspace{7\baselineskip}
\subsection{Parameter-wise Scaling Demonstration}\label{app:parame-scaling}

Recently, the recommender architecture \textbf{RankMixer}~\cite{rankmixer} has attracted considerable attention due to its strong \textit{parameter scaling} behavior and competitive benchmark performance. 
In this context, we compare RoBlock with RankMixer, DHEN, and Wukong under a unified parameter budget, using a base size of 5M and scaling to 20M, 50M, 100M, 200M, and 500M. 
For fair comparison, all baselines adopt their multi-embedding variants. 
Results are reported in Figure~\ref{fig:params-scaling}, and Table~\ref{table-param-scaling-avazu} and~\ref{table-param-scaling-criteo}.

As shown, while RankMixer exhibits stronger scaling trends than DHEN and Wukong, it is consistently outperformed by RoBlock across all scales, indicating superior scaling efficiency. 
We attribute this advantage to RoBlock’s ability to mitigate embedding collapse. 
As illustrated in Figure~\ref{fig:collapse-rankmixer}, although RankMixer demonstrates improved embedding rank dynamics compared to DHEN and Wukong (cf. Figure~\ref{fig:dhen-wukong-collapse}), it still lags behind RoBlock, particularly in deeper layers. 

These results highlight a strong connection between mitigating embedding collapse and improved scaling performance, and further validate the effectiveness of RoBlock over existing baselines.

\par\medskip\noindent
\begin{minipage}{\linewidth}
\captionsetup{type=figure}
    \centering
    \subfloat[On Avazu.]{
        \label{fig:params-scaling-avazu}
        \includegraphics[width=.47\linewidth]{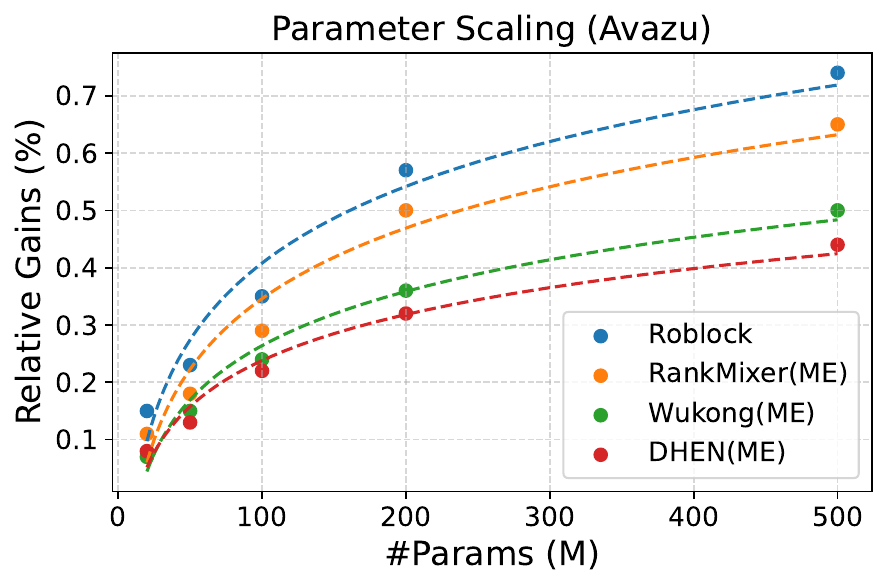}
    }
    \subfloat[On Criteo.]{
        \label{fig:params-scaling-criteo}
        \includegraphics[width=.47\linewidth]{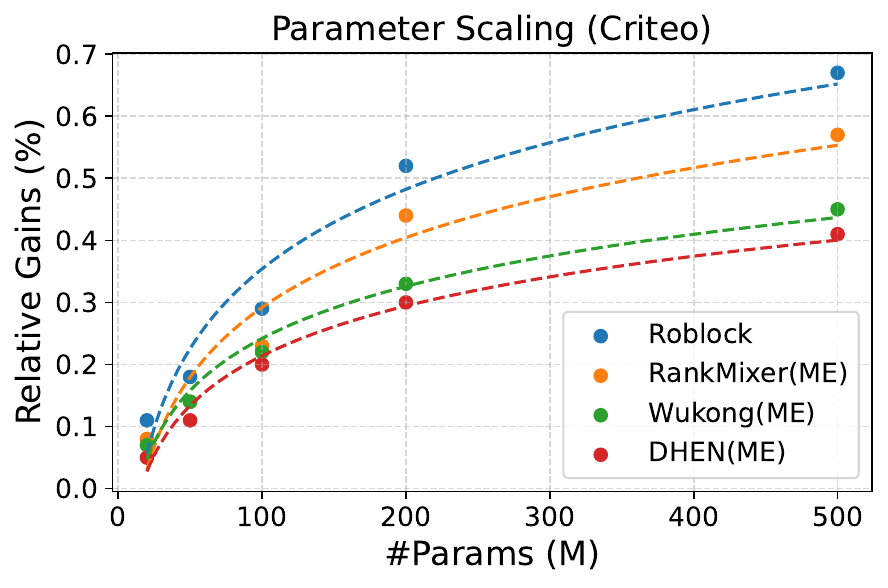}
    }
    \caption{Comparison of parameter scaling curves on Avazu and Criteo, showing the scaling behavior of relative performance gains.}
    \label{fig:params-scaling}
\end{minipage}
\par\medskip

\par\medskip\noindent
\begin{minipage}{\linewidth}
\captionsetup{type=table}
\centering
\setlength{\tabcolsep}{4pt}
\begin{tabular}{c|cccccc}
\toprule
Model & (base=5M) & 20M & 50M & 100M & 200M & 500M \\ \midrule
RankMixer(ME) & 0.79424 & 0.79511 & 0.79567 & 0.79655 & 0.79821 & 0.79941 \\
Wukong(ME)    & 0.79392 & 0.79448 & 0.79511 & 0.79582 & 0.79678 & 0.79789 \\
DHEN(ME)      & 0.79403 & 0.79466 & 0.79506 & 0.79577 & 0.79657 & 0.79752 \\ \midrule
RoBlock       & 0.79441 & 0.79560 & 0.79624 & 0.79719 & 0.79893 & 0.80029 \\ 
\bottomrule
\end{tabular}
\caption{Parameter scaling comparison on Avazu.}
\label{table-param-scaling-avazu}
\end{minipage}
\par\medskip

\par\medskip\noindent
\begin{minipage}{\linewidth}
\captionsetup{type=table}
\centering
\setlength{\tabcolsep}{4pt}
\begin{tabular}{c|cccccc}
\toprule
Model & (base=5M) & 20M & 50M & 100M & 200M & 500M \\ \midrule
RankMixer(ME) & 0.81392 & 0.81457 & 0.81506 & 0.81579 & 0.81750 & 0.81856 \\
Wukong(ME)    & 0.81372 & 0.81429 & 0.81486 & 0.81551 & 0.81640 & 0.81738 \\
DHEN(ME)      & 0.81380 & 0.81421 & 0.81470 & 0.81543 & 0.81624 & 0.81714 \\ \midrule
RoBlock       & 0.81406 & 0.81496 & 0.81553 & 0.81642 & 0.81830 & 0.81952 \\ 
\bottomrule
\end{tabular}
\caption{Parameter scaling comparison on Criteo.}
\label{table-param-scaling-criteo}
\end{minipage}
\par\medskip

\par\medskip\noindent
\begin{minipage}{\linewidth}
\captionsetup{type=figure}
    \centering
    \centering
    \subfloat[IA on Avazu.]{
        \label{fig:collapse-rankmixer-avazu}
        \includegraphics[width=.47\linewidth]{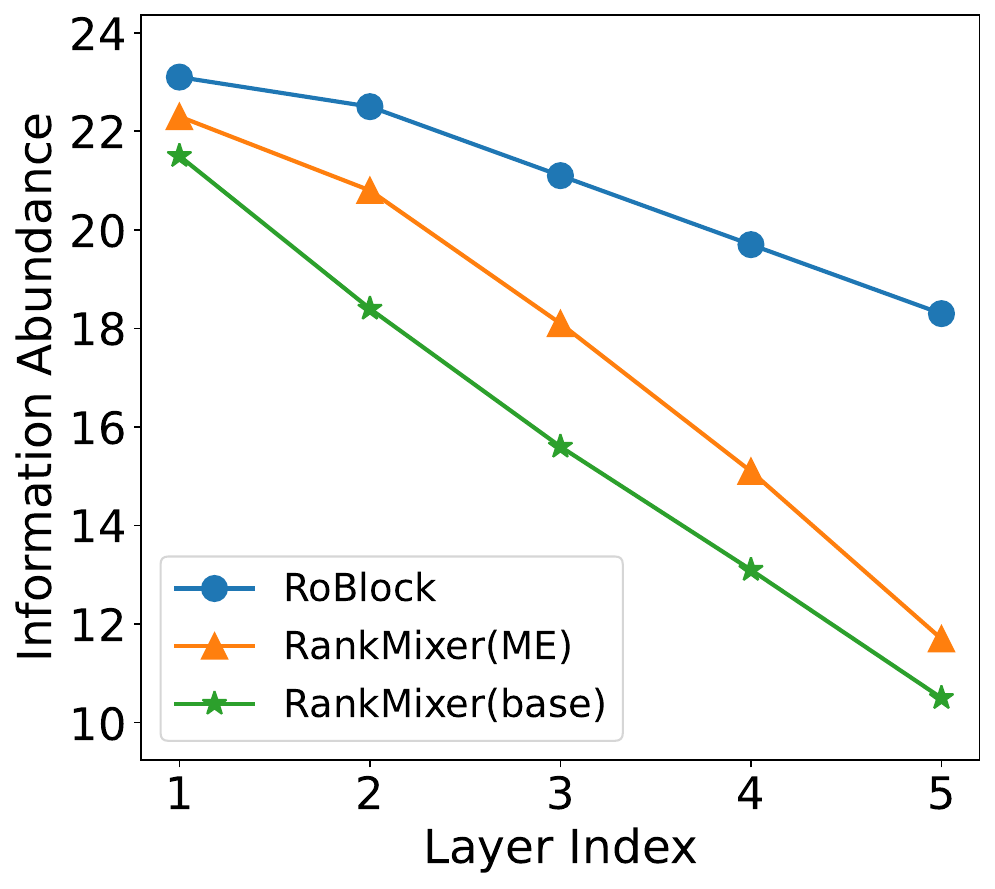}
    }
    \subfloat[IA on Criteo.]{
        \label{fig:collapse-rankmixer-criteo}
        \includegraphics[width=.47\linewidth]{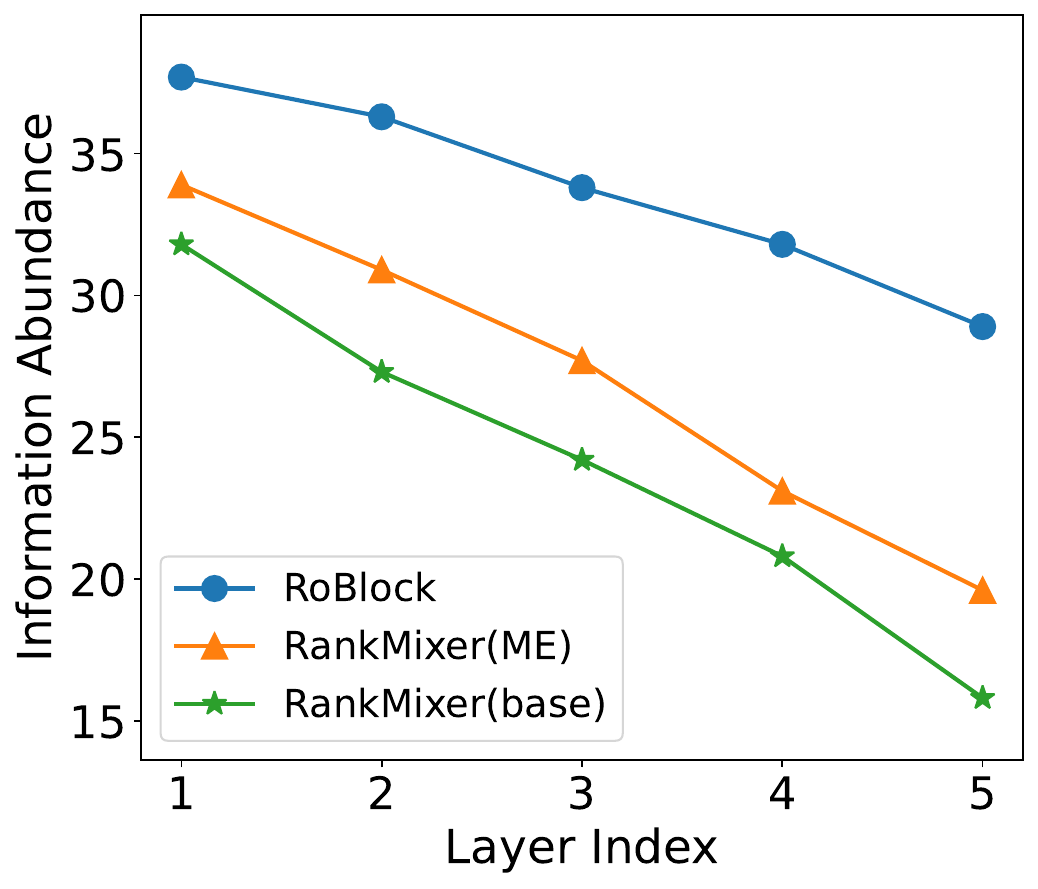}
    }
    \caption{Comparison of depth-wise embedding collapse between RoBlock and RankMixer, including both vanilla and multi-embedding variants.}
    \label{fig:collapse-rankmixer}
\end{minipage}
\par\medskip

\section{Limitations}\label{app:limitations}
Our work focuses on a specific application domain—recommender systems—so both the theoretical analysis and empirical findings may not directly generalize to other domains, where data distributions and modeling paradigms can differ substantially. In addition, we restrict our study to deterministic recommender models, which remain the dominant paradigm in industrial practice, and do not consider the emerging class of generative recommenders. Extending our analysis and methodology to these broader settings constitutes an interesting direction for future work.

\end{document}